\documentclass{article}

\usepackage{iclr2027_conference,times}
\iclrfinalcopy

\usepackage[utf8]{inputenc}
\usepackage[T1]{fontenc}
\usepackage{microtype}

\usepackage{amsmath}
\usepackage{amssymb}
\usepackage{amsfonts}
\usepackage{mathtools}
\usepackage{amsthm}
\usepackage{nicefrac}

\usepackage{graphicx}
\usepackage{booktabs}      %
\usepackage{array}
\usepackage{multirow}
\usepackage{subcaption}
\usepackage{float}        %
\usepackage{etoolbox}      %
\usepackage{placeins}     %
\usepackage{longtable}     %
\usepackage{xcolor}
\definecolor{pwb}{HTML}{A51C30}  %

\usepackage{enumitem}
\usepackage{url}
\usepackage[draft]{hyperref}
\usepackage[capitalize,noabbrev]{cleveref}

\usepackage{amsmath,amsfonts,bm}

\def\eqref#1{equation~\ref{#1}}

\def\1{\bm{1}}

\DeclareMathAlphabet{\mathsfit}{\encodingdefault}{\sfdefault}{m}{sl}
\SetMathAlphabet{\mathsfit}{bold}{\encodingdefault}{\sfdefault}{bx}{n}

\theoremstyle{plain}
\newtheorem{theorem}{Theorem}[section]

\newtheorem{lemma}[theorem]{Lemma}
\newtheorem{corollary}[theorem]{Corollary}
\theoremstyle{definition}

\theoremstyle{remark}
\newtheorem{remark}[theorem]{Remark}

\newcommand{\PBN}{\textsc{PBN}}                %
\newcommand{\PBNz}{\PBN{}\,($K{=}0$)}          %
\newcommand{\PBNk}{\PBN{}\,($K{\geq}1$)}       %
\newcommand{\PBNkb}{\PBN{}\,($K{\to}\bar{K}$)}  %
\newcommand{\BerLU}{\textsc{BerLU}}
\newcommand{\GRKAN}{\textsc{GR-KAN}}

\begin{document}

\title{Piecewise Bernstein Networks:\\
       Scalable, Compatible and Universal\\
       Learnable Activations}

\author{Ibrahim Albool, Siqi Li \& Yasser Shoukry\\
University of California, Irvine}
 
\maketitle

\begin{abstract}
Learnable activation functions (like Kolmogorov-Arnold networks KAN, Polynomials, and Rational) increase model expressivity by enabling individual neurons to adapt their non-linear shapes to data. However, three critical obstacles prevent them from replacing fixed activations: a lack of scalability to large, complex architectures such as Vision Transformers, a lack of architectural compatibility, and limited expressivity in existing flexible formulations.
We introduce piecewise
Bernstein networks (PBN), a family of learnable activations formed by $K{+}1$
Bernstein polynomials of degree $n$ joined continuously at $K$ interior knots.
We prove that PBN neurons can exactly reproduce foundational activations like ReLU, LeakyReLU, and PReLU as special cases and can approximate any other continuous activation function, rendering them into universal neurons.
Against ten other
activations on 13 benchmarks and in six settings, spanning function fitting,
tabular MLPs, ResNets on CIFAR and ImageNet, an FT-Transformer and a vision
transformer, PBN ranks first on nine benchmarks and second on the other four,
and it is never behind the best fixed activation beyond seed noise. It raises
ImageNet top-1 over ReLU by 1.00 points with ResNet-34 and 0.61 with ResNet-50,
and the accuracy of a vision transformer by 1.5 and 2.0 points on CIFAR-10 and
CIFAR-100, at 1.4 to 3.1 times ReLU's epoch time. On 12 of the 13 benchmarks, its
validation-selected configuration reaches ReLU's final validation value in
fewer epochs than ReLU.
\end{abstract}

{\setlength{\intextsep}{6pt}%
\begin{figure}[H]
  \centering
  \captionsetup[subfigure]{skip=0pt}%
  \begin{minipage}[c]{0.545\linewidth}
    \begin{subfigure}{\linewidth}
      \includegraphics[width=\linewidth]{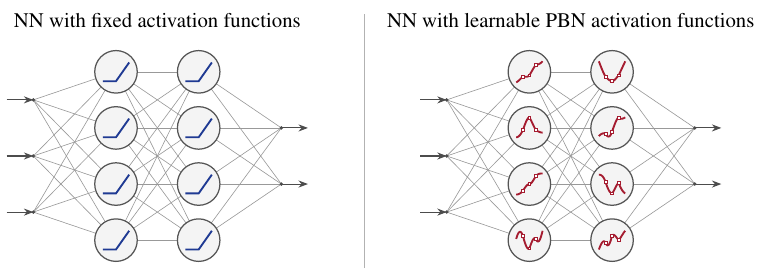}
      \caption{}\label{fig:pwbern-arch}
    \end{subfigure}\\[1pt]
    \begin{subfigure}{\linewidth}
      \includegraphics[width=\linewidth]{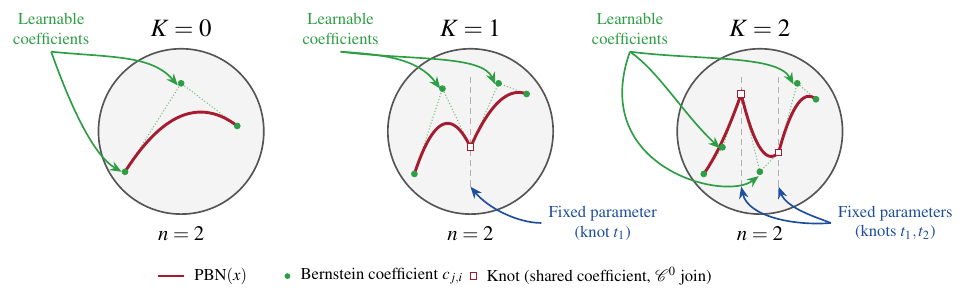}
      \caption{}\label{fig:pwbern-knots}
    \end{subfigure}
  \end{minipage}\hfill
  \begin{minipage}[c]{0.37\linewidth}
    \begin{subfigure}{\linewidth}
      \includegraphics[width=\linewidth]{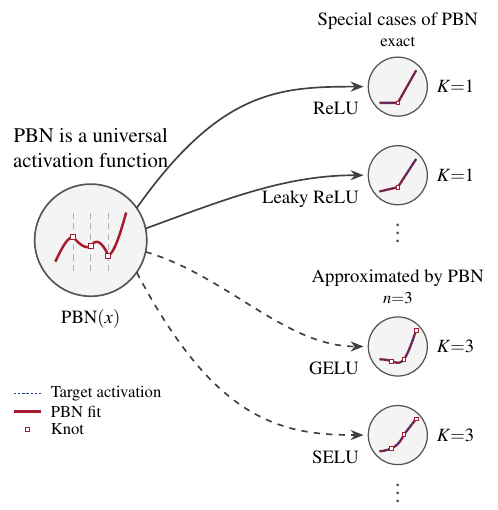}
      \caption{}\label{fig:pwbern-fits}
    \end{subfigure}
  \end{minipage}
  \vspace{-4pt}
  \caption{\textbf{PBN provides a scalable, compatible, and universal framework for learnable activation functions in deep learning.} \textbf{(a)} A \PBN{} unit replaces a
    fixed activation in any network and learns its own shape
    (\cref{sec:pwbern}). 
    \textbf{(b)} Each neuron joins $K{+}1$ Bernstein polynomials of
    degree $n$ at $K$ fixed knots and learns only their coefficients; $K=0$
    recovers DeepBern-Nets. 
    \textbf{(c)} \textbf{Universal Expressivity:} By joining $K+1$ local Bernstein polynomials continuously across $K$ interior knots, PBN learns adaptive non-linear shapes while exactly recovering foundational activations (ReLU, LeakyReLU, PReLU) as special cases while able to approximate any other continuous activation (e.g., GELU and SELU) with an approximation error that shrinks as the number of knots $K$ increases (\cref{sec:theory}).
    \PBN{} ranks
    first on nine of 13 benchmarks and second on the rest (\cref{sec:results}).}
  \label{fig:pwbern}
\end{figure}}
 \addtocontents{toc}{\protect\setcounter{tocdepth}{-1}}%

\section{Introduction}
\label{sec:intro}

Networks usually fix their nonlinearity in advance and devote their capacity to
the weights. A learnable activation moves part of that capacity into the
nonlinearity. Each unit carries a few parameters, trained alongside the weights,
and learns the shape of its own curve \citep{apicella2021survey}. Shape is then
added where the network needs shape rather than width, and a unit can start as a
standard activation and leave it only where the data require. Such units
have repeatedly improved on fixed ones, from a learnable negative slope
\citep{he2015delving} and adaptive piecewise-linear units
\citep{agostinelli2015learning,zhou2021pwlu,bohra2020learning} to a learnable convex-concave transition
\citep{khan2026cap} and searched forms such as Swish
\citep{ramachandran2017searching}.

Learnable units now take several forms. Rational activations, ratios
of learnable polynomials, train in deep image networks
\citep{molina2020pau,boulle2020rational} and in transformers
\citep{fang2023transformers}. Kolmogorov-Arnold networks (KANs) go further and
place a learnable univariate B-spline on every edge \citep{liu2024kan}, and a
line of variants keeps that structure while replacing the basis with Chebyshev
polynomials \citep{ss2024chebyshev}, Fourier series \citep{fourierkan}, radial
basis functions \citep{li2024fastkan} or rational functions \citep{yang2024kat}. Polynomial networks raise
the degree of the map itself \citep{chrysos2021deep}, and Bernstein polynomials
give both learnable units \citep{khedr2024deepbern} and smooth approximations of
fixed ones \citep{berlu2026}.

Three obstacles keep learnable activations from replacing fixed ones. The first
is \textbf{scalability bottlenecks}. 
Most parameterized or adaptive activations fail to scale effectively when integrated into large, complex architectures like Transformers, Vision Transformers (ViTs), or deep tabular networks, often destabilizing optimization or causing prohibitive training slowdowns.
The second is \textbf{compatibility}. A KAN (for example), as introduced, is
a whole model, with its own optimiser and adaptive grid refinement
\citep{liu2024kan}, neither of which survives reduction to an activation slot.
Each new backbone has required its own redesign, since the convolutional
\citep{bodner2024convkan} and transformer \citep{yang2024kat} versions
restructure their layers around the unit. Nor does the spline edge itself carry
over to transformer scale: KAT reports a spline ViT-T at $64.9$ ImageNet
top-1 against the plain ViT-Ti's $72.7$ \citep{yang2024kat}.
The third is \textbf{expressivity}. KAN, Polynomial and rational units are smooth, so
a kink (continuous non-smooth point), such as the one $\mathrm{ReLU}$ has at the origin or the many that
piecewise-linear networks compose \citep{arora2016understanding}, can be
approached but never reproduced, and a single global polynomial must raise its
degree over the whole interval to sharpen its curve at any one point. At fixed depth, a network whose
units are polynomials of a fixed degree computes a polynomial of bounded degree
and is not a universal approximator \citep{leshno1993multilayer}. Learning the
coefficients adds degree only through depth \citep{kileel2019expressive}, a
restriction that matters most for targets with discontinuities or sharp local features.

We introduce \emph{piecewise Bernstein networks} (\PBN), a family of learnable
activations indexed by the number of interior knots $K$: on a bounded interval,
$K{+}1$ Bernstein polynomials of degree $n$, joined continuously at uniform
knots, with $(K{+}1)n + 1$ learnable coefficients per unit. With $K = 0$ the
family is exactly the global Bernstein activation of DeepBern-Nets
\citep{khedr2024deepbern}. \PBN{} extends the baseline activation by introducing the number of interior knots, $K$, as a structural hyperparameter alongside the polynomial degree, $n$. However, $K$ does not require an exhaustive grid search. Instead, we introduce \PBN{} with dynamic $K$ (denoted as \PBNkb{}), which only requires the user to specify an upper bound, $\bar{K}$. By leveraging the mathematical properties of the Bernstein polynomial basis, we can progressively increase $K$ during training. When a new knot is inserted, the network computes the exact same mathematical function immediately before and after the increase, allowing the model to seamlessly resume training with newly added expressivity. Coupled with our recommended default values for both $\bar{K}$ and $n$ (Appendix~\ref{app:when}), this dynamic mechanism allows \PBN{} to function as a convenient, drop-in activation without a search over $K$ or $n$.
Against ten other activations on 13 benchmarks in six settings
(\Cref{sec:setup}), \PBN{} is first or second on every benchmark and never falls
behind the best fixed activation beyond seed noise (\Cref{sec:results}). The
family addresses the three obstacles:
\begin{itemize}[leftmargin=1.2em, itemsep=1pt, topsep=2pt, parsep=0pt]
  \item \textbf{Universal.} By leveraging continuous knot partitions, a degree-1 PBN unit with a single interior knot exactly recovers ReLU, LeakyReLU, and PReLU. 
  PBN inherits proven universal approximation capabilities: any continuous activation can be approximated to arbitrary precision, with an error bound that shrinks as the number of knots $K$ grows (\Cref{cor:eps-approx,fig:pwbern-fits}).

  \item \textbf{Compatible.} A \PBN{} unit is a pointwise scalar map. One module
  takes an existing activation slot while topology, parameter shapes, optimiser
  and schedule stay as they were (\Cref{fig:pwbern-arch}), unchanged across MLPs,
  CIFAR and ImageNet ResNets \citep{he2016deep}, an FT-Transformer
  \citep{gorishniy2021ftt} and a vision transformer \citep{dosovitskiy2021vit}.
  \item \textbf{Scalable.} We implement custom fused Triton GPU kernels \citep{tillet2019triton} that compute the evaluation recurrence directly within registers. This avoids materializing intermediate basis tensors in memory, enabling PBN to train complex models like Vision Transformers and FT-Transformers while keeping epoch times within $1.4\times$ to $3.1\times$ of standard ReLU training. On the HIGGS MLP, the kernels make an epoch 5.8 times faster and halve the peak memory (\cref{tab:triton}).

\end{itemize}

\section{Bernstein-basis activations}
\label{sec:bernstein}

\subsection{Bernstein polynomials}
\label{sec:bern-basis}

A polynomial of degree $n$ admits a representation in the \emph{Bernstein basis}
on an interval $[l,u]$,
\begin{equation}
\label{eq:bern-poly}
  P_n^{[l,u]}(x) \;=\; \sum_{k=0}^{n} c_k\, b_{n,k}^{[l,u]}(x),
  \qquad
  b_{n,k}^{[l,u]}(x) \;=\; \frac{\binom{n}{k}}{(u-l)^{n}}\,(x-l)^{k}\,(u-x)^{n-k},
\end{equation}
where the $c_k \in \mathbb{R}$ are \emph{control coefficients}. Unlike the power
basis, this representation is intrinsic to $[l,u]$. The coefficients control the
geometry of the curve directly.

A Bernstein network~\citep{khedr2024deepbern} replaces every fixed
activation in a feed-forward network with a learnable polynomial of the form~\eqref{eq:bern-poly}.
Writing $y^{(0)} = x$ and $y^{(\ell)}$ for the output of layer $\ell$,
\begin{equation}
\label{eq:dbn-layer}
  y^{(\ell)} \;=\; \sigma\!\left( W^{(\ell)} y^{(\ell-1)} + b^{(\ell)} ;\, c^{(\ell)} \right),
  \qquad
  \sigma(x;\, c^{(\ell)}) \;=\; \sum_{k=0}^{n} c^{(\ell)}_{k}\, b_{n,k}^{[l,u]}(x),
\end{equation}
with $\sigma$ applied element-wise and the control coefficients
$c^{(\ell)} = \{c^{(\ell)}_k\}_{k=0}^{n}$ learned by backpropagation alongside
$W^{(\ell)}$ and $b^{(\ell)}$. The degree $n$ is a hyperparameter.

Three properties of Bernstein polynomials matter. The basis forms a \emph{partition of
unity}, $\sum_k b_{n,k}^{[l,u]}(x) = 1$ on $[l,u]$, so the output is a weighted
average of the control coefficients. The \emph{convex-hull} property then bounds
the polynomial by $\min_k c_k \le P_n^{[l,u]}(x) \le \max_k c_k$. And the basis
is \emph{variation diminishing}: the curve crosses any line no more often than
its control polygon does, so it cannot introduce oscillations that the
coefficients do not already contain.

These three properties make the activation unit stable in training~\citep{khedr2024deepbern}. Its output is bounded by
its coefficients and oscillates no more than they do. Nevertheless, the same averaging is the
source of its limitation, \emph{global coupling}. Every basis function
in~\eqref{eq:bern-poly} is nonzero on the interior of $[l,u]$, so every control
coefficient influences the output at almost every input, and the classical
approximation rate is correspondingly slow.

\subsection{Piecewise Bernstein networks (\PBN)}
\label{sec:pwbern}

\PBN{} generalizes this activation by partitioning the domain $[l,u]$ of each activation neuron  as
$l = t_0 < t_1 < \cdots < t_{K} < t_{K+1} = u$ by placing $K$ \emph{interior knots} and
splitting $[l,u]$ into $K+1$ segments (\cref{fig:pwbern-knots}). On segment $j$ the activation is a degree-$n$
Bernstein polynomial in its own local coordinates:
\begin{equation}
\label{eq:pwbern}
  \sigma(x) \;=\; \sum_{k=0}^{n} c_{j,k}\, b_{n,k}^{[t_j,\,t_{j+1}]}(x),
  \qquad x \in [t_j,\, t_{j+1}].
\end{equation}

\paragraph{Continuity.}
The segments are tied together at the knots. Because a Bernstein polynomial
evaluates to its endpoint coefficient at an endpoint, continuity at $t_{j+1}$
is the single linear constraint $c_{j,n} = c_{j+1,0}$: the last coefficient of
one segment and the first of the next are one shared value. Segment $0$
therefore contributes $n{+}1$ free coefficients and each later segment $n$,
giving $(K{+}1)n + 1$ free coefficients in place of $(K{+}1)(n{+}1)$.
Unlike the cubic B-splines of KAN~\citep{liu2024kan}, which are $C^{2}$ at simple
knots and therefore cannot represent a kink, a \PBN{} unit is only $C^{0}$. Hence, a knot
can hold a kink (\Cref{thm:relu-exact}), and continuity costs a single shared
coefficient per knot. %

With $K = 0$ there is a single segment and a \PBN{} unit represents the special case of Bernstein network~\citep{khedr2024deepbern}. We write \PBNz{} for it and \PBNk{} for neurons with
interior knots, where each coefficient acts on its own segment. $K$ is a
hyperparameter of the family alongside the degree $n$.

\paragraph{Knot placement.}
Uniform knots place $t_j$ at $\mathrm{linspace}(l,u,K{+}2)$, so the parity of $K$
decides whether a kink falls on the origin. An odd $K$ places one there,
and an even $K$ leaves the origin in the interior of a segment. This matters because
exact representation of activations with a kink at zero requires a knot there.

\section{Universality of approximation}
\label{sec:theory}
This section details the representation capacity of a single \PBN{} activation function unit. All proofs (shown in Appendix\ref{app:proofs}) construct the control coefficients explicitly, ensuring that our analysis holds independently of network depth, width, or optimization dynamics.

Before stating the main universality result, we establish that the representation capability of a PBN unit stems directly from the completeness of its underlying spline basis. Theorem 3.1 shows that \PBN{} can exactly represent ReLU, LeakyReLU and PReLU, while
Corollary 3.2 shows that any continuous function can be uniformly approximated to arbitrary precision by a single PBN unit, provided the polynomial degree $n$ is sufficiently large. Crucially, this density guarantee requires no deep composition or wide parallel layers. The capacity is native to a single univariate mapping.

\begin{theorem}[Exact piecewise-linear activations]
\label{thm:relu-exact}
Let $l < 0 < u$ and place one interior knot at $t_1 = 0$. A \PBN{} unit of degree $n = 1$ with coefficients
\begin{equation}
\label{eq:relu-coeffs}
  c_{0,0} = \alpha l, \qquad c_{0,1} = c_{1,0} = 0, \qquad c_{1,1} = u
\end{equation}
equals $\mathrm{ReLU}$ for $\alpha = 0$, $\mathrm{LeakyReLU}_\alpha$ for a
fixed $\alpha \in (0,1)$, and $\mathrm{PReLU}$ for a learnable $\alpha$, for every input in $[l,u]$. If the unit is extended linearly outside $[l,u]$, the equality holds for every real input.
\end{theorem}

\begin{corollary}[Every continuous activation is reachable]
\label{cor:eps-approx}
Let $\sigma$ be continuous on $[l,u]$, and give a \PBN{} unit with $K$ uniform
interior knots and degree $n$ the coefficients
\begin{equation}
\label{eq:init}
  c_{j,k} \;=\; \sigma\!\left(t_j + \tfrac{k}{n}\,(t_{j+1}-t_j)\right),
  \qquad j = 0,\dots,K,\;\; k = 0,\dots,n,
\end{equation}
which satisfy the continuity constraint of \Cref{sec:pwbern} by construction.
Then $\|\sigma - \sigma_{\mathrm{PBN}}\|_\infty \le \tfrac{3}{2}\,
\omega\bigl(\sigma;\,(u-l)/((K{+}1)\sqrt{n})\bigr)$, where $\omega$ is the
modulus of continuity, so every $\varepsilon > 0$ is met by some $K$ and $n$.
This covers $\mathrm{GELU}$, $\mathrm{SiLU}$, $\mathrm{SELU}$, $\tanh$ and the
logistic sigmoid.
\end{corollary}

A few remarks follow directly. First, setting $K = 0$
gives the classical rate of a single Bernstein polynomial, with argument
$(u-l)/\sqrt{n}$. That is, each added knot divides that argument, so accuracy can be
bought by refining the mesh instead of raising the degree. Second, because a \PBNk{} unit with a knot at the origin exactly recovers a $\mathrm{ReLU}$ (\Cref{thm:relu-exact}), networks composed of these units with linear extension subsume standard ReLU networks and are universal approximators. By contrast, networks of degree-$n$ \PBNz{} units without interior knots can only represent fixed-degree polynomials on $[l,u]$ at a given depth, failing the universality property~\citep{leshno1993multilayer}. Finally, since a degree-$n$ Bernstein segment can express any polynomial of degree $n$, the best \PBN{} approximation for a $C^{n+1}$ function $\sigma$ inherits the $O(h^{n+1})$ rate of piecewise degree-n interpolation ~\citep{deboor2001practical}, since each segment contains all degree-n polynomials and the interpolant is continuous.

In practice, the formula in~\eqref{eq:init} serves as our initialization strategy. Specifically, setting $\sigma = \mathrm{GELU}$ initializes all \PBNk{} units in our scaled experiments (\Cref{app:setup-common}). Indeed, training is not restricted to these sampled values, as the optimizer might find better shape for the activation function. Nonetheless, they provide initial shape for the activation function, from which gradient descent can keep adapting.

\paragraph{Scope.}
It is crucial to note that the theoretical statements above are unit-level and constructive. They give no network-level
approximation rate, and we claim none. They describe what an activation function can represent,
not what training reaches. \Cref{sec:results} measures how much of this
capacity gradient descent finds. And they count cost in coefficients, not in
time. Wall-clock is reported separately in \Cref{sec:results}, and the two need
not agree.

\section{Experimental setup}
\label{sec:setup}

Our empirical comparison spans six distinct architectural configurations. These include two parameter-matched MLP baselines and four scale settings designed to isolate the impact of the activation function by keeping the host network static. Table~\ref{tab:arenas} summarizes the experimental design, while Appendix~\ref{app:setup} details the full setup.

\begin{table}[t]
\centering
\footnotesize
\setlength{\tabcolsep}{4pt}
\caption{%
\textbf{Summary of experimental settings and compute footprint.} Overview of the six evaluation settings. Total runs represent the product of hyperparameter configurations and random seeds evaluated per setting. Function-fitting results are aggregated over the 52 targets that every architecture has at every parameter tier. The 53rd target is reported in the per-target comparison of \cref{fig:reg-pertarget}.
}
\vspace{-3mm}
\label{tab:arenas}
\begin{tabular}{@{}llllll@{}}
\toprule
Setting & Host network & Data & Metric & Seeds & Runs \\
\midrule
Function fitting & MLP, $10^3$ to $10^5$ params & 53 analytic targets & test MSE & 42, 123, 456 & 60{,}054 \\
Tabular MLP & MLP, $10^3$ to $10^5$ params & HIGGS & test AUC & 42, 123, 456 & 798 \\
CIFAR & ResNet-18 & CIFAR-10/100 & test top-1 & 42, 123, 456 & 144 \\
ImageNet & ResNet-34/50 & ImageNet-1k & val.\ top-1 & 42, 43, 44 & 44 \\
FT-Transformer & FT-Transformer & HIGGS & test AUC & 42, 123, 456 & 72 \\
ViT & ViT-T/4 & CIFAR-10/100 & test top-1 & 42, 123, 456 & 126 \\
\bottomrule
\end{tabular}
\vspace{-7mm}
\end{table}

\paragraph{Activations comparison.}

We evaluate three forms of \PBN{}. These are \PBNz{}, \PBNk{} and \PBN{} with dynamic $K$, written \PBNkb{}. In the last, the number of interior knots increases during training up to $\bar{K}$. The function computed by the network is unchanged at each increase~(\cref{par:dynamic-k}). For all three, we fix the domain for all neurons as $[-5,5]$ and outputs are clamped by default outside the $[-5,5]$ except for the FT-Transformer where units extend linearly according to their boundary slopes. This boundary treatment accommodates distinct input distributions: with batch normalization placed directly prior to the activation---as in our MLP and ResNet architectures—only 0.23\% of inputs fall outside $[-5,5]$. Conversely, in the FT-Transformer where a linear layer follows LayerNorm, 3\% to 11\% of inputs fall outside this domain~(\cref{app:setup-ftt}). For settings lacking prior normalization where out-of-domain inputs are frequent, we recommend this linear tail extension to preserve non-zero gradients.
Our evaluation compares these variants against two primary baseline categories:
\begin{itemize}[nosep, leftmargin=*]
    \item \textbf{Learnable-Basis Baselines:} Edge-based networks including KAN~\citep{liu2024kan}, Chebyshev~\citep{ss2024chebyshev}, and Fourier~\citep{fourierkan} representations, as well as Pi-Net~\citep{chrysos2021deep}, \GRKAN{}~\citep{yang2024kat} (our rational baseline), and \BerLU{}~\citep{berlu2026}. \BerLU{}—a learnable-slope leaky ReLU variant—serves as our PReLU-style baseline.

    \item \textbf{Fixed Activations:} Standard non-linearities including ReLU, GELU~\citep{hendrycks2016gaussian}, tanh, and ReGLU~\citep{shazeer2020glu} (the default gated block for the FT-Transformer).
\end{itemize}
Formal definitions for all activations appear in \cref{tab:families}, and task-specific hyperparameter sweep details are provided in Appendix~\ref{app:setup}.

\paragraph{Parameter-matched protocol (MLP settings).}
To ensure fair comparison, all networks are constructed across three distinct capacity regimes: $10^3$, $10^4$, and $10^5$ trainable parameters, inclusive of activation function coefficients. Architecturally, the \PBN{}, ReLU, and tanh networks share a residual scaffold consisting of $D \in \{2, 4, 8\}$ hidden layers with batch normalization. The remaining baseline architectures maintain their native network structures across three corresponding shapes. For each model, layer widths are solved analytically to match the target parameter count precisely at each tier~(Appendix~\ref{app:setup-common}-\ref{app:params}). All models are trained using AdamW~\citep{loshchilov2019adamw} with a weight decay of $10^{-4}$ evaluated across two base learning rates; the Bernstein coefficients are updated at the base learning rate with weight decay excluded. Of the 53 function-fitting targets, the 100-dimensional one cannot be built within $10^3$ parameters by KAN and Fourier. Every aggregate therefore uses the 52 targets common to all architectures and tiers (\cref{app:full-regression}).

\paragraph{Substitution protocol (scale settings).}
In the scale settings, each host network operates under a fixed architecture, training recipe, and learning-rate grid. Rather than parameter-matching, activation coefficients are added directly to the host network, introducing marginal parameter overhead (at most $1.5\%$ on CIFAR, $2.4\%$ on ImageNet, $0.02\%$ for the ViT, and $10.4\%$ for the FT-Transformer; \cref{app:params}). For transformer architectures, activation substitutions are restricted exclusively to the feed-forward blocks. In ResNet architectures, both \PBN{} variants and GELU replace the internal non-linearities within each residual block, while maintaining the standard post-addition ReLU; this placement strategy is applied uniformly across all ImageNet experiments. Bernstein coefficients are updated at the base learning rate without weight decay. Finally, to stabilize training across ImageNet runs, control-point gradients for each \PBNk{} piece are rescaled linearly based on distance from the domain center $[-5,5]$, scaling smoothly from $0.5$ at the origin to $1.5$ at the outermost boundaries.

\paragraph{Reporting.}
For all experimental settings (Appendices~\ref{app:full-regression} to~\ref{app:full-vit}), we report performance using the median and range across random seeds, evaluated on the test set using the checkpoint selected via validation. Because hyperparameter grid sizes vary across activations—ranging from 6 configurations per parameter tier for standard baselines up to 36 for \PBNk{} in function-fitting tasks—activations are evaluated configuration by configuration. Any single representative metric per activation is selected strictly based on validation performance to prevent test-set contamination. For ImageNet, which lacks public test labels, we report the peak top-1 validation accuracy observed during training. Precision and hardware configurations follow standard training practices: MLP experiments execute in single precision (fp32), whereas scale settings utilize mixed precision (bfloat16 for ImageNet and float16 across all other benchmarks), with each individual run mapped to a single GPU.

\section{Results}
\label{sec:results}
\begin{figure}[t]
  \centering
  \includegraphics[width=0.8\textwidth]{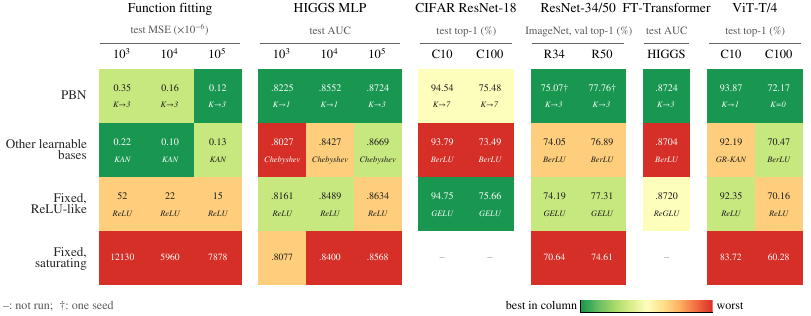}
  \caption{
  Each cell displays the top-performing configuration selected via validation from the group's pooled hyperparameter grid, alongside its reported test metric (or peak top-1 validation accuracy for ImageNet, which also serves as the selection criterion) and the specific activation that produced it. Cell color indicates the group's rank within each benchmark column. The \PBN{} group pools \PBNz{}, \PBNk{} and \PBNkb{}. A cell names the form that supplied it ($K{=}0$, $K{\geq}1$ or $K{\to}\bar{K}$ with its upper $K$). Learnable bases include KAN, Chebyshev, Fourier, Pi-Net, \GRKAN{}, and \BerLU{}. Fixed ReLU-like activations comprise ReLU, GELU, and ReGLU. Function-fitting tasks report test MSE ($\times 10^{-6}$) across three parameter tiers ($10^3$, $10^4$, and $10^5$), with dashes denoting unevaluated groups. $\dagger$ marks a single seed. Individual activation results are detailed in \Cref{fig:cross-arena-grouped}.
  }
  \label{fig:cross-arena}
\end{figure}

Figure~\ref{fig:cross-arena} summarizes performance across the 13 benchmark columns spanning our six architectural settings. To enable direct comparison, activations are categorized into four distinct groups. Within each benchmark column, validation performance determines the optimal configuration from each group's pooled hyperparameter grid according to the setting-specific selection criteria (\cref{sec:setup}). Pooling standardizes comparisons across groups with differing grid sizes and treats knot count as a standard hyperparameter by evaluating \PBNz{}, \PBNk{} and \PBNkb{} within a unified \PBN{} group.

\PBN{} achieves top rank in 9 of the 13 benchmark columns. These are all three HIGGS parameter tiers, function fitting at $10^5$, both ImageNet model depths, the FT-Transformer and both ViT datasets. In the remaining 4 columns, \PBN{} ranks second. It is behind the other learnable bases in function fitting at $10^3$ and $10^4$, where KAN supplies most targets. It is behind GELU on ResNet-18 (94.54 vs.\ 94.75 on CIFAR-10 and 75.48 vs.\ 75.66 on CIFAR-100). Notably, \PBN{} is the only group to rank among the top two across all 13 settings. Other learnable-basis baselines perform best solely in function fitting while placing last on CIFAR and the FT-Transformer; fixed ReLU-like non-linearities exhibit $127\times$ to $148\times$ higher error than \PBN{} in function fitting; and tanh ranks last across all evaluated configurations.

The values reported in each cell of \cref{fig:cross-arena} are determined by selecting the best-performing configuration on the validation set. For any given group of activations, we pool all of its available configurations into a single search grid. For each column, we select the optimal configuration from this grid based on its validation performance and report its corresponding test metric.

For the \PBN{} group, this search space includes all three variants: fixed $K=0$, fixed $K\ge1$, and dynamic $K$ ($K\rightarrow\bar{K}$). Across the ten columns outside of function fitting, the dynamic $K$ variant emerges as the best configuration in nine, while $K=0$ is selected in the remaining one (ViT CIFAR-100).

For the function-fitting benchmark, this validation selection is performed independently for each of the 52 target functions. The reported cell value is then calculated as the geometric mean of the test errors across all targets. Within this setting, dynamic $K$ proves to be the optimal choice for 50, 47, and 32 of the 52 targets across the three respective parameter tiers.

Importantly, \PBN{}'s strong overall ranking does not rely on aggregating its three variants. Taken as single activations, \PBN{} with dynamic $K$ is the most accurate in 10 of the 13 columns and \PBN{} with $K=0$ in two more. GELU is the most accurate in the remaining one (\cref{fig:cross-arena-grouped}).

\subsection{Predictive performance}
\label{sec:res-accuracy}
\begin{figure}[t]
  \centering
  \includegraphics[width=0.8\textwidth]{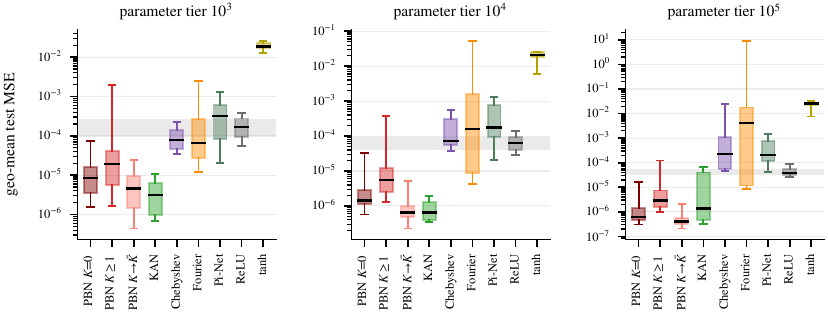}\\[3pt]
  \includegraphics[width=0.8\textwidth]{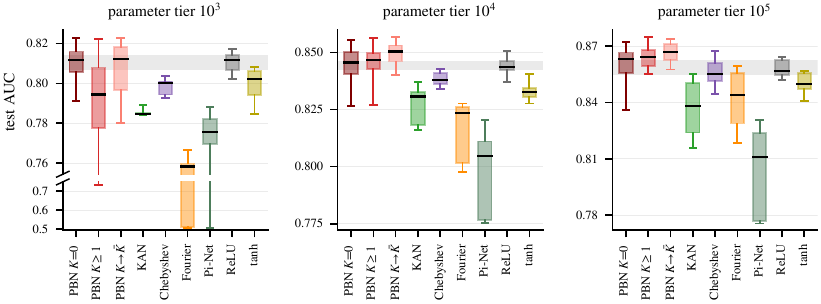}
  \vspace{-4mm}
  \caption{The two MLP settings over every configuration and seed: function
  fitting, test MSE averaged geometrically over the 52 targets (top, log scale,
  lower is better), and HIGGS, test AUC (bottom, higher is better). Each box
  pools an activation's runs at a parameter tier; it covers the middle half, the
  line is the median, the whiskers reach the best and the worst run, and the grey
  band spans ReLU's box. The individual configurations are shown per tier in
  \cref{fig:reg-configs-1e3,fig:tab-configs-1e3} and the figures that follow them.}
  \label{fig:mlp-box}
  \vspace{-7mm}
\end{figure}

\begin{figure}[t]
  \centering
  \includegraphics[width=0.8\textwidth]{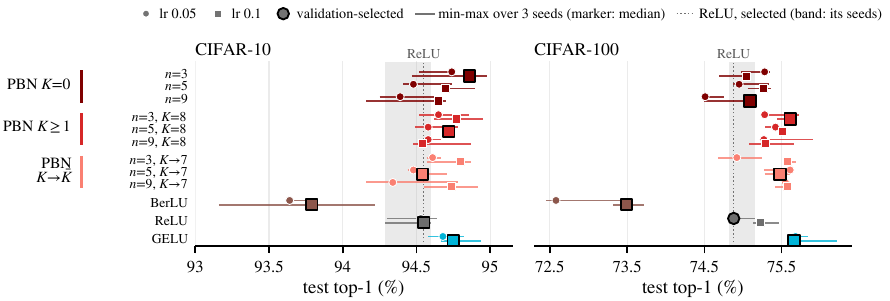}
  \\[4pt]
  \includegraphics[width=0.8\textwidth]{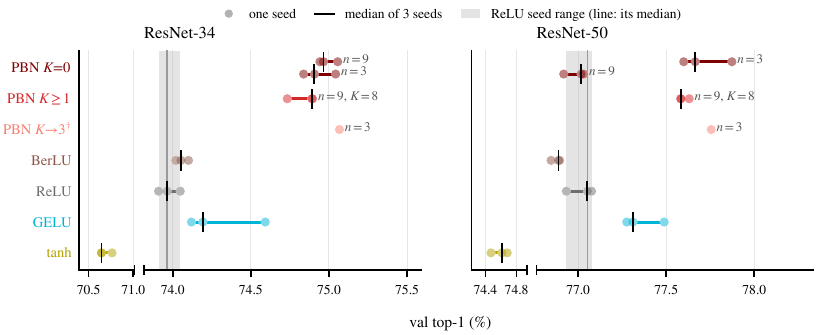}
  \vspace{-3mm}
  \caption{Convolutional networks. Top: every configuration of ResNet-18 on
  CIFAR-10 and CIFAR-100, test top-1. The marker is the median of three seeds
  and the bar their range, circles and squares are the two base learning rates,
  the ringed marker is the validation-selected configuration, and the dotted line
  and the grey band are ReLU's selected configuration and its seed range. Bottom: ImageNet validation top-1 of ResNet-34 and ResNet-50. The
  dots are the three seeds, drawn semi-transparent so that seeds that coincide appear darker. The bar is their range and the tick their median. The grey
  band is ReLU's seed range, and for \PBNz{} the configuration selected at each
  depth is drawn above the other one. $\dagger$ marks a single seed. tanh lies beyond a break in the axis.}
  \label{fig:conv-configs}
  \vspace{-5mm}
\end{figure}

\paragraph{Grid-level results and sensitivity analysis.}
To account for differences in hyperparameter grid sizes across methods (\cref{sec:setup}), the figures~\ref{fig:mlp-box}-\ref{fig:conv-configs} depict all evaluated configurations, displaying the median and range across random seeds, highlighting the validation-selected configuration with a ring, and marking ReLU's selected baseline as a horizontal reference line. Corresponding plots evaluated on validation data are provided in Appendices~\ref{app:full-regression} to~\ref{app:full-vit}. Furthermore, to control for search space volume, we conduct a control experiment where every activation is restricted to the same number of randomly sampled configurations as ReLU's grid (Appendices~\ref{app:full-regression} to~\ref{app:full-vit}). Under this equalized budget, \PBN{} consistently outperforms ReLU across all settings, and retains its top rank on HIGGS and ViT architectures. GELU achieves higher accuracy on CIFAR, and ReGLU is level with \PBN{} on the FT-Transformer.

\paragraph{MLP settings.}
In function fitting (\cref{fig:mlp-box}, top), all 18 \PBNz{} configurations
have a lower error than ReLU's selected configuration at $10^3$ and $10^5$
parameters and 17 at $10^4$, as do 32 or 33 of the 36 \PBNk{} configurations,
against at most half of the Chebyshev, Fourier and Pi-Net configurations. Over
every configuration and seed, KAN has the lowest median error at $10^3$ ($3.1\times10^{-6}$,
against $4.6$ for \PBNkb{}). \PBNkb{} has the lowest at $10^4$ and $10^5$ ($0.64$ and $0.41\times10^{-6}$,
against $0.65$ and $1.4$ for KAN and $39$ for ReLU at $10^5$). On HIGGS (\cref{fig:mlp-box},
bottom), the three \PBN{} forms have the highest median AUC at $10^4$ and $10^5$
(0.845, 0.847 and 0.850, then 0.863, 0.864 and 0.867, against 0.843 and 0.857 for ReLU) and
hold the two best runs at every tier, up to 0.875 for \PBNk{} at $10^5$. At
$10^3$, \PBNz{} and \PBNkb{} match ReLU (median 0.812), while the depth-8 configurations
of \PBNk{} reach only 0.74 to 0.78. As the tier grows, the runs of \PBNk{}
concentrate. From $10^3$ to $10^5$ parameters their range narrows from three
orders of magnitude of error to two in function fitting and from 0.090 to 0.020
AUC on HIGGS, where it is then narrower than for \PBNz{} (0.036) and KAN
(0.040).
On HIGGS at $10^5$, half of each \PBNz{} and \PBNk{} grid exceeds ReLU's selected
configuration, against one of six Chebyshev configurations and none of KAN,
Fourier or Pi-Net.

\vspace{-2mm}
\paragraph{Convolutional networks.}
On CIFAR (\cref{fig:conv-configs}, top), four of the six \PBNz{} and five of
the six \PBNk{} configurations exceed ReLU's selected configuration on
CIFAR-10, and five and six on CIFAR-100, as do both GELU configurations and
neither \BerLU{} configuration. The selected \PBNz{} is the most accurate network
on CIFAR-10 (94.86, against 94.75 for GELU and 94.55 for ReLU), and on CIFAR-100
the selected \PBNk{} (75.61) is level with GELU (75.66) and 0.73 above ReLU. On
ImageNet (\cref{fig:conv-configs}, bottom), the three \PBN{} forms are the three
most accurate networks at both depths. \PBNkb{} has one seed, with 75.07 and 77.76 at the two depths. At ResNet-34, \PBNz{} ($n{=}9$) is 1.00
points above ReLU and \PBNk{} ($n{=}9$, $K{=}8$) 0.93, with every one of their
seeds at least 0.68 above ReLU's best seed. GELU is 0.23 points above ReLU,
\BerLU{} 0.09 above and tanh 3.3 below. At ResNet-50, \PBNz{} with $n{=}3$ is
0.61 points above ReLU and \PBNk{} 0.53, against 0.26 for GELU and $-0.16$ for
\BerLU{}, while \PBNz{} with $n{=}9$ remains at ReLU's level ($-0.04$). These
gains do not come from added parameters: \PBNz{} adds $0.18\%$ to ResNet-34 and
$0.12\%$ to ResNet-50 (Appendix \ref{app:params}). They also hold against GELU, which uses
the same ResNet implementation as \PBN{}: \PBN{} leads it by 0.77 and 0.35
points at the two depths.

\paragraph{Transformers.}
In the ViT (\cref{fig:vit-configs}, Appendix~\ref{app:full-vit}), each \PBN{} block learns one curve shared
by its 768 channels, so a \PBN{} network has at most 876 more parameters ($0.02\%$)
than the ReLU one. Every \PBNz{} configuration and 16 of the 18 \PBNk{}
configurations exceed ReLU's, while among the other activations only \BerLU{}
does, on CIFAR-100. With their selected configurations, \PBNkb{} (93.87) and \PBNz{} (93.86) are the most
accurate activations on CIFAR-10. On CIFAR-100 \PBNz{} (72.17) is the most accurate activation. ReLU reaches 92.35 and 70.16
on the two datasets. In the FT-Transformer (\cref{fig:ftt-configs}), all eight
\PBNk{} and all four \PBNkb{} configurations exceed ReLU's selected configuration (medians 0.8714 to
0.8718 for \PBNk{} and 0.8717 to 0.8724 for \PBNkb{}, against 0.8704 for ReLU). Over every configuration and seed \PBNkb{} has the
highest median AUC (0.8721, against 0.8717 for \PBNk{} and 0.8712 for ReGLU). With each activation's
selected configuration, \PBNkb{} is first (0.8724), ReGLU second (0.8720) and \PBNk{} third (0.8717). All
configurations lie within 0.003 AUC of one another, so the choice of activation
has little effect in this setting, and \PBNk{} has the best AUC of any run (0.8737, against 0.8729 for ReGLU).

\subsection{Convergence}
\label{sec:res-convergence}

\begin{figure}[t]
  \centering
  \includegraphics[width=0.8\textwidth]{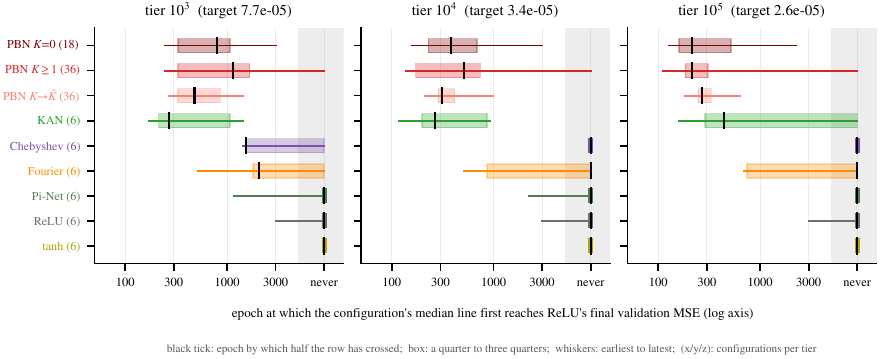}
  \vspace{-3mm}
  \caption{Function fitting: the epoch at which each configuration first
  reaches ReLU's final validation error (geometric mean over the 52 targets;
  log axis), per parameter tier. A box summarises an activation's configurations
  (their number in parentheses): the middle half, the median (black tick) and
  the earliest to latest crossing. Configurations that never reach the target
  are collected at the right.}
  \label{fig:crossings}
  \vspace{-7mm}
\end{figure}

To compare how quickly the activations learn, we take ReLU's final validation
value as a common target. A configuration's curve is the median over seeds of
the best validation value reached so far; the target is the end of the curve
of ReLU's selected configuration, and a configuration's \emph{crossing} is the
first epoch at which its curve reaches the target. \Cref{fig:crossings} shows
the crossings of every configuration in function fitting, and Appendices~\ref{app:full-regression} to~\ref{app:full-vit}
give the curves behind them and the other five settings.

In function fitting the comparison turns in favor of \PBN{} as the parameter
tier grows (\cref{fig:crossings}). ReLU improves until the cap of 3{,}000
epochs, while every \PBNz{} configuration, 33 to 35 of the 36 \PBNk{}
configurations and all 36 \PBNkb{} configurations reach its final error much earlier. At $10^3$ parameters \PBNkb{}
crosses first (median 537 epochs), then KAN (596), \PBNk{} (800) and \PBNz{} (863). At $10^4$ the four are close (308, 340, 384 and 436 for \PBNkb{}, KAN, \PBNz{} and \PBNk{}). At $10^5$ \PBNk{} and \PBNz{}
cross at a median of 213 to 221 epochs and \PBNkb{} at 266, ahead of KAN (365), of
which only four of six configurations still cross. In the ViT
(\cref{fig:vit-crossing-box}), every \PBNz{} configuration reaches ReLU's final
accuracy, at a median of epoch 203 on CIFAR-10 and 197 on CIFAR-100, \PBNk{}
at 218 (nine of nine configurations) and 248 (six of nine), and \PBNkb{} (four of four) at 205.5 and 203, against 284 and 288
for ReLU. GELU, \GRKAN{} and tanh never reach it, and \BerLU{} does only on
CIFAR-100 (245). The other settings show the same ordering. In 12 of
the 13 columns the configuration that validation selects for \PBN{} crosses
before ReLU's (Appendices~\ref{app:full-regression} to~\ref{app:full-vit}). In the FT-Transformer it crosses at epoch 25, the same as ReLU. On
CIFAR-10, five of the six configurations of \PBNz{} and of \PBNk{} and all six of \PBNkb{} cross, at median
epochs 169, 175 and 177 against 192 for ReLU. On CIFAR-100, four \PBNk{} and five \PBNkb{}
configurations do, at medians of 166.5 and 175 against 181. On ImageNet the selected
configurations of the three forms cross at epochs 84 to 86 of 90, and in the
FT-Transformer all eight \PBNk{} configurations cross at a median of 19 epochs and all four \PBNkb{} configurations at 26.5,
against 25. On HIGGS the effect grows with the tier: at $10^5$ half of the \PBNk{}
configurations cross, at a median of 18.5 epochs against 75. Nine of 12 \PBNkb{} configurations cross, at a median of 51 epochs.

\vspace{-2mm}
\paragraph{Cost per epoch.}
With each run alone on one GPU, an epoch with \PBNz{} costs 1.4 to 2.2 times
one with ReLU, and with \PBNk{} 1.5 to 3.1 times, except in function fitting
(5.6 to 7.9 times). KAN costs 4.3 to 43 times ReLU in the MLP settings and
\GRKAN{} 2.7 to 2.8 times in the ViT (Appendices~\ref{app:full-regression} to~\ref{app:full-vit}). An earlier crossing
therefore saves training time only where the lead is large: at $10^5$
parameters, \PBNz{} reaches ReLU's final error in function fitting in about a
seventh of ReLU's training time, and \PBNk{} reaches ReLU's AUC on HIGGS in
about half.
Appendix \ref{app:cost-benefit} relates each activation's accuracy to its cost and memory, and
Appendix \ref{app:when} turns the results into guidance on when \PBN{} is worth it.

\section{Conclusions and Limitations}
\label{sec:limitations}
We introduced Polynomial Bernstein Networks (\PBN{}), demonstrating that parameterized piecewise-Bernstein activation functions offer strong expressive capacity and competitive performance across diverse architectures. Empirically, \PBN{} achieves top-tier performance in 9 of 13 benchmark columns and ranks among the top two across all evaluated settings, proving to be a versatile alternative to both fixed non-linearities and existing learnable-basis baselines.

Four primary limitations qualify these findings. First, in scale settings, a training epoch with \PBN{} incurs a 1.4x to 3.1x wall-clock overhead relative to ReLU (benchmarked on A30 and A100 GPUs). Thus, while \PBN{} reaches target validation accuracy in fewer epochs, it does not reduce overall wall-clock training time. The best fixed activation changes with the setting, whereas \PBN{} is first or second in every benchmark column. With dynamic $K$ and the recommended defaults (Appendix~\ref{app:when}), \PBN{} can be used without a search over $K$ or $n$.

Second, with three random seeds per configuration (one for \PBNkb{} on ImageNet), our reported medians and ranges demonstrate clear trends without asserting formal statistical significance, and ImageNet evaluations for \PBNk{} relied on a single configuration (n=9, K=8) selected and reported on the validation split. Third, \PBNz{} and \PBNk{} differ beyond knot count K. \PBNz{} uses random coefficient initialization while \PBNk{} uses random walks or GELU-shaped sampling curves, per-piece gradient scaling was applied only to \PBNk{} on ImageNet, and ViT training hyperparameters were selected during early pilots on \PBN{} variants. The comparison between \PBNkb{} and \PBNk{} is likewise not controlled for initialization. Fourth, the domain and uniform knot placements were fixed for computational efficiency without explicit ablation,  boundary extension rules were compared only within the FT-Transformer,  learnable-basis baselines (KAN variants and Pi-Net) were restricted to MLP settings, and host network scales were capped at ResNet-50. For a fair comparison, every network in a setting is trained with the same recipe. KAN therefore ran with AdamW on a fixed grid, and not with its own LBFGS procedure and grid updates.

\section*{AI use statement}
We used generative AI tools (Claude models by Anthropic, through Claude Code) in
this work. Among the tasks that require disclosure, they helped implement the
experiment code (training scripts, job generation and result extraction), gave
feedback on the experimental methodology and on the selection and reporting
protocol, helped interpret results, and helped state and write up the lemma,
theorems and proofs of \cref{sec:theory} and \cref{app:proofs} from the authors'
derivations. They were not used to generate data sets, to translate, or for
qualitative or thematic data analysis, and every reported number comes from our
own training runs. Among the tasks with recommended disclosure, they wrote and
edited analysis and plotting code, created the figures from our results, edited 
parts of the paper, and helped identify and format references. We reviewed all 
AI-assisted work, checked the reported numbers against the run data, and take 
responsibility for the final content of this work, including text, claims or 
artifacts produced with the aid of generative AI.

\section*{Ethics statement}
This work studies activation functions for neural networks. Its experiments use
analytic functions generated by code and public benchmark datasets (HIGGS,
CIFAR-10, CIFAR-100 and ImageNet-1k), used under their terms of use; it involves
no human subjects and collects no personal data. We are not aware of a use of
this method that raises ethical concerns beyond those of neural networks in
general. Its computational cost is reported in \cref{sec:res-convergence} and
Appendices~\ref{app:full} to~\ref{app:full-vit}.

\section*{Reproducibility statement}
\Cref{app:setup} gives every setting behind the reported numbers: data and splits,
host networks, recipes, sweeps, parameter counts and the rule that selects each
reported configuration. \Cref{app:proofs} gives complete proofs of the statements
of \cref{sec:theory}, and Appendices~\ref{app:full-regression} to~\ref{app:full-vit} report every configuration and seed
rather than a single selected number, so each result can be checked against its
full grid. We will release the code, including the Triton kernels, the training
scripts and the scripts that produce every figure and table.
 
\bibliography{iclr2027_conference}
\bibliographystyle{iclr2027_conference}

\appendix
\clearpage
\raggedbottom
\renewcommand{\topfraction}{0.95}
\renewcommand{\bottomfraction}{0.8}
\renewcommand{\textfraction}{0.05}
\renewcommand{\floatpagefraction}{0.75}
\setcounter{topnumber}{4}
\setcounter{bottomnumber}{3}
\setcounter{totalnumber}{6}
\makeatletter%
\setlength{\@fptop}{0pt}%
\setlength{\@fpsep}{8pt plus 2pt}%
\setlength{\@fpbot}{0pt plus 1fil}%
\makeatother
\addtocontents{toc}{\protect\setcounter{tocdepth}{2}}
\renewcommand{\contentsname}{Contents of the appendix}
\begingroup
\makeatletter
\patchcmd{\l@section}{1.0em}{0.35em}{}{}%
\makeatother
\small
\setlength{\parskip}{0pt}%
\hypersetup{pdfborder={0 0 0}}%
\tableofcontents
\endgroup
\clearpage
\section{Approximation results and proofs}
\label{app:proofs}

\subsection{Preliminaries}
\label{app:proofs-prelim}

Two standard facts about the Bernstein basis are used throughout.

\begin{lemma}[Endpoint interpolation]
\label{lem:endpoint}
A Bernstein polynomial on $[l,u]$ satisfies $P_n^{[l,u]}(l) = c_0$ and
$P_n^{[l,u]}(u) = c_n$.
\end{lemma}

\begin{proof}
From~\eqref{eq:bern-poly}, $b_{n,k}^{[l,u]}(l) = 0$ for $k \ge 1$ and
$b_{n,0}^{[l,u]}(l) = 1$. Symmetrically at $u$ only $b_{n,n}^{[l,u]}(u) = 1$
survives.
\end{proof}

\Cref{lem:endpoint} is why the continuity constraint of \Cref{sec:pwbern} takes
the simple form $c_{j,n} = c_{j+1,0}$. Both sides evaluate the adjacent segments
at the shared knot.

\begin{lemma}[Degree-1 segments are linear interpolants]
\label{lem:deg1}
On $[l,u]$ with $n = 1$, $P_1^{[l,u]}(x) = c_0(1-\theta) + c_1\theta$ where
$\theta = (x-l)/(u-l)$; that is, the unique affine function taking value $c_0$
at $l$ and $c_1$ at $u$.
\end{lemma}

\begin{proof}
Immediate from~\eqref{eq:bern-poly} with $n=1$:
$b_{1,0}^{[l,u]}(x) = (u-x)/(u-l) = 1-\theta$ and
$b_{1,1}^{[l,u]}(x) = (x-l)/(u-l) = \theta$.
\end{proof}

\subsection{The global form as the case \texorpdfstring{$K = 0$}{K = 0}}
\label{app:proof-k0}

\begin{lemma}[$K = 0$ is the global Bernstein activation]
\label{lem:k0}
A \PBN{} unit of degree $n$ with no interior knot is the global Bernstein
activation~\eqref{eq:dbn-layer} of DeepBern-Nets~\citep{khedr2024deepbern}: the
same function of the same $n+1$ coefficients.
\end{lemma}

\begin{proof}
For $K = 0$ the knots are $t_0 = l$ and $t_1 = u$, so~\eqref{eq:pwbern} has the
single segment $[l,u]$ and reads $\sigma(x) = \sum_{k=0}^{n} c_{0,k}\,
b_{n,k}^{[l,u]}(x)$, which is~\eqref{eq:dbn-layer} with $c_k = c_{0,k}$. With no
interior knot there is no continuity constraint, and the count $(K{+}1)n + 1$
of free coefficients is $n + 1$.
\end{proof}

\subsection{Proof of \texorpdfstring{\Cref{thm:relu-exact}}{the theorem on exact piecewise-linear activations}}
\label{app:proof-relu}

\begin{proof}
Place the single interior knot at $t_1 = 0$, giving segments $[l,0]$ and
$[0,u]$, and take per-segment degree $n = 1$. By \Cref{lem:deg1} each segment is
the affine interpolant of its two control coefficients.

\textbf{ReLU.} Adopt the coefficients of~\eqref{eq:relu-coeffs} with
$\alpha = 0$. On $[l,0]$, writing $\theta = (x-l)/(0-l) = -x/l$,
\[
  \sigma(x) = c_{0,0}(1-\theta) + c_{0,1}\theta = 0\cdot(1-\theta) + 0\cdot\theta = 0 .
\]
On $[0,u]$, writing $\theta = x/u$,
\[
  \sigma(x) = c_{1,0}(1-\theta) + c_{1,1}\theta = 0\cdot(1-\theta) + u\cdot\tfrac{x}{u} = x .
\]
So $\sigma$ is $0$ for $x \le 0$ and $x$ for $x \ge 0$, which is
$\mathrm{ReLU}$ on $[l,u]$. The continuity constraint requires
$c_{0,1} = c_{1,0}$, and both are $0$, so the coefficients are admissible.

\textbf{Leaky ReLU.} Keep $c_{0,1} = 0$ and set $c_{0,0} = \alpha l$. On
$[l,0]$,
\[
  \sigma(x) = \alpha l\,(1-\theta) + 0\cdot\theta
            = \alpha l \left(1 - \tfrac{-x}{l}\right)\Big|_{\theta = -x/l}
            = \alpha x ,
\]
and the right segment is unchanged, giving $\mathrm{LeakyReLU}_\alpha$. The
constraint $c_{0,1} = c_{1,0} = 0$ still holds, so admissibility does not depend
on $\alpha$.

\textbf{PReLU.} Identical, with $\alpha$ a learnable parameter. Since
$c_{0,0} = \alpha l$ and $l$ is fixed, learning $c_{0,0}$ \emph{is} learning
$\alpha$. No additional mechanism is required.
\end{proof}

\subsection{Approximation of continuous activations}
\label{app:approx}

The bound in \Cref{cor:eps-approx} is the following general estimate for the
segment-wise Bernstein approximant. Both proofs follow.

\begin{theorem}[Approximation error]
\label{thm:pw-error}
Let $\sigma$ be continuous on $[l,u]$, and let $K$ uniform interior knots divide
$[l,u]$ into $K+1$ segments, each carrying a degree-$n$ Bernstein polynomial.
The resulting \PBN{} unit $\sigma_{\mathrm{PBN}}$ satisfies
\begin{equation}
\label{eq:pw-error}
  \|\sigma - \sigma_{\mathrm{PBN}}\|_\infty
  \;\le\; \tfrac{3}{2}\,\omega\!\left(\sigma;\ \frac{u-l}{(K+1)\sqrt{n}}\right),
  \qquad
  \omega(\sigma;\delta) = \sup_{|x-y|\le\delta}|\sigma(x)-\sigma(y)|.
\end{equation}
\end{theorem}

\subsection{Proof of \texorpdfstring{\Cref{thm:pw-error}}{the approximation-error theorem}}
\label{app:proof-error}

The argument is Popoviciu's bound applied segment-wise, with the observation
that rescaling to a segment shrinks the argument of the modulus of continuity.

\begin{proof}
Fix a segment $[t_j, t_{j+1}]$ of width $h_j = t_{j+1}-t_j$ and normalise
$\theta = (x-t_j)/h_j \in [0,1]$. Define the local function
$g_j(\theta) = \sigma(t_j + h_j\theta)$ on $[0,1]$. Popoviciu's theorem for the
degree-$n$ Bernstein operator $B_n$ gives
\begin{equation}
\label{eq:popoviciu}
  \|g_j - B_n g_j\|_\infty \;\le\; \tfrac{3}{2}\,\omega\!\left(g_j;\ \tfrac{1}{\sqrt{n}}\right).
\end{equation}
A shift of $\delta$ in $\theta$ corresponds to a shift of $h_j\delta$ in $x$, so
\begin{equation}
\label{eq:modulus-rescale}
  \omega\!\left(g_j;\ \tfrac{1}{\sqrt{n}}\right)
  \;=\; \omega_{[t_j,t_{j+1}]}\!\left(\sigma;\ \tfrac{h_j}{\sqrt{n}}\right)
  \;\le\; \omega\!\left(\sigma;\ \tfrac{h_j}{\sqrt{n}}\right),
\end{equation}
the inequality because the modulus taken over a subinterval cannot exceed the
modulus over $[l,u]$. Combining~\eqref{eq:popoviciu} and
\eqref{eq:modulus-rescale} and taking the worst case over segments, with
$h = \max_j h_j$ and $\omega$ non-decreasing,
\[
  \|\sigma - \sigma_{\mathrm{PBN}}\|_\infty \;\le\; \tfrac{3}{2}\,\omega\!\left(\sigma;\ \tfrac{h}{\sqrt{n}}\right).
\]
With $K$ uniformly spaced interior knots, $h = (u-l)/(K+1)$, which
is~\eqref{eq:pw-error}.
\end{proof}

\begin{remark}
Setting $K = 0$ recovers the bound for \PBNz{}, $\tfrac32\omega(\sigma;(u-l)/\sqrt{n})$.
The two differ only in the argument of $\omega$, so at fixed per-segment degree
$K$ interior knots divide that argument by $K+1$. Because $\omega$ is
non-decreasing, refining the mesh is never worse than not refining it, and is
strictly better whenever $\omega$ is strictly increasing near the relevant
scale, which is the case precisely when $\sigma$ has features that \PBNz{}
must resolve everywhere at once.
\end{remark}

\subsection{Proof of \texorpdfstring{\Cref{cor:eps-approx}}{the corollary on continuous activations}}
\label{app:proof-eps}

\begin{proof}
Let $\sigma$ be continuous on the compact interval $[l,u]$, hence uniformly
continuous, so $\omega(\sigma;\delta) \to 0$ as $\delta \to 0$. Given
$\varepsilon > 0$ choose $\delta$ with
$\tfrac32\omega(\sigma;\delta) < \varepsilon$, then choose $K$ and $n$ with
$(u-l)/((K+1)\sqrt{n}) \le \delta$. \Cref{thm:pw-error} gives
$\|\sigma - \sigma_{\mathrm{PBN}}\|_\infty < \varepsilon$.

For the explicit construction, take $\sigma_{\mathrm{PBN}}$ to be the
segment-wise Bernstein approximant $B_n g_j$, whose control coefficients are the
samples $g_j(k/n) = \sigma(t_j + \tfrac{k}{n}(t_{j+1}-t_j))$, which
is~\eqref{eq:init}. These coefficients are admissible: by \Cref{lem:endpoint}
the shared-knot constraint requires $c_{j,n} = c_{j+1,0}$, and
\[
  c_{j,n} = \sigma\!\left(t_j + \tfrac{n}{n}(t_{j+1}-t_j)\right) = \sigma(t_{j+1}),
  \qquad
  c_{j+1,0} = \sigma\!\left(t_{j+1} + 0\right) = \sigma(t_{j+1}),
\]
so the construction satisfies continuity automatically rather than by
projection.
\end{proof}

\clearpage
\section{Experimental details}
\label{app:setup}

This appendix lists every detail behind \cref{sec:results}: what the settings
share (\cref{app:setup-common}), then each setting's data, host network, recipe
and sweep. $n$ is the Bernstein degree and $K$ the number of interior
knots, so a \PBN{} activation has $K{+}1$ pieces.

\subsection{Shared protocol}
\label{app:setup-common}

\paragraph{Activations.}
\Cref{tab:families} defines the twelve activations. \PBNz{}~\citep{khedr2024deepbern} and \PBNk{} (\cref{sec:bernstein})
act on $[-5,5]$, the latter with frozen uniform knots $t_j=-5+10j/(K{+}1)$ and
$C^0$ continuity through shared junction coefficients. Inputs outside $[-5,5]$
are clamped (constant continuation), except in the FT-Transformer, where the unit
continues linearly with its boundary slope. The baselines are KAN~\citep{liu2024kan},
Chebyshev~\citep{ss2024chebyshev} and Fourier~\citep{fourierkan} edge-basis
networks and Pi-Net~\citep{chrysos2021deep}, which are not elementwise and run as
their own networks in the MLP settings only; \GRKAN{}~\citep{yang2024kat}, placed in the feed-forward activation slot without
KAT's restructured block; \BerLU{}~\citep{berlu2026}; and the fixed ReLU,
GELU~\citep{hendrycks2016gaussian}, tanh and ReGLU~\citep{shazeer2020glu}.

\begin{table}[htp]
  \centering
  \footnotesize
  \setlength{\tabcolsep}{4pt}
  \caption{The compared activations: Bernstein-basis, learnable baselines and
  fixed. Bernstein curves are per neuron (MLP), per channel (ResNet), per hidden
  feature (FT-Transformer) and one per block (ViT). Which activations each
  problem type uses is given in its own sweep table.}
  \label{tab:families}
  \begin{tabular}{@{}l>{\raggedright\arraybackslash}p{0.78\linewidth}@{}}
    \toprule
    Architecture & Definition \\
    \midrule
    \PBNz{}  & degree-$n$ polynomial on $[-5,5]$, $n{+}1$ coefficients per curve \\
    \PBNk{}     & $K{+}1$ degree-$n$ pieces, $C^0$, $(n{+}1)+Kn$ coefficients per curve \\
    \PBNkb{} & \PBN{} whose $K$ increases during training up to $\bar{K}$. The curve is unchanged at each increase \\
    \midrule
    KAN           & $L$ layers of cubic B-spline edges ($G$ intervals), SiLU branch \\
    Chebyshev     & $L$ edge layers of degree $\mathit{deg}$ on $\tanh$-squashed input \\
    Fourier       & $L$ edge layers, frequencies $1,\ldots,G$, output bias \\
    Pi-Net (CCP)  & polynomial network of degree $N$ and rank $h$ \\
    \GRKAN{}      & rational $(5,4)$, 8 groups, shared denominator, Swish init. \\
    \BerLU{}      & leaky ReLU, slope per site (init.\ $0.25$), quadratic on $|x|\le0.01$ \\
    \midrule
    ReLU, tanh, GELU & fixed \\
    ReGLU         & gated feed-forward block, FT-Transformer default \\
    \bottomrule
  \end{tabular}
\end{table}

\paragraph{\PBN{} with dynamic $K$.}
\label{par:dynamic-k}
\PBN{} with dynamic $K$, written \PBNkb{}, is a \PBN{} whose number of interior knots increases during training up to an upper bound $\bar{K}$. This bound is specified in place of $K$. An increase adds a knot at the midpoint of every piece. The number $K$ then becomes $2K+1$, and the knots remain uniform. The coefficients of the new pieces are computed from the old ones by de Casteljau's algorithm. Each unit computes exactly the same function immediately before and after an increase. The network therefore computes the same function as well. Where training stops early, a seed can end with fewer than $\bar{K}$ interior knots.

\paragraph{Bernstein coefficients.}
\PBNz{} coefficients are drawn i.i.d.\ from $\mathcal{N}(0,1/C)$, with
$C$ the number of neurons or channels the module serves ($C=W$ in the MLPs,
$384$ in the FT-Transformer, $768$ for the ViT's shared curve). Piecewise
coefficients start as a Gaussian random walk along each curve (increments
$\mathcal{N}(0,0.1^2)$) in the MLP settings, and in the scale settings identically
for every channel at GELU sampled at each piece's Bernstein abscissae,
$c^{(i)}_j=\mathrm{GELU}\bigl(t_j+\tfrac{i}{n}(t_{j+1}-t_j)\bigr)$. All three forms run
as fused Triton kernels~\citep{tillet2019triton} in
PyTorch~\citep{paszke2019pytorch}. In every setting the Bernstein coefficients form
their own parameter group, trained at the base learning rate without weight
decay.

\paragraph{Per-piece variant.}
A backward hook multiplies the coefficient gradients of piece $i=0,\ldots,K$ by
the fixed factor $0.5+|i-K/2|/(K/2)$: $1.5$ on the outermost pieces, $0.5$ at the
centre ($1.5,0.83,0.83,1.5$ for $K=3$; $1.5$ throughout for $K=1$). Under SGD with
zero weight decay it is a per-piece learning-rate multiplier; under AdamW it acts
only through $\epsilon$. It is on in every piecewise run on ImageNet and unused
elsewhere.

\paragraph{Parameter-matched protocol (MLP settings).}
Each configuration is built at $10^3$, $10^4$ and $10^5$ trainable parameters,
activation coefficients included. The Bernstein-basis activations, ReLU and tanh
share a scaffold of $D\in\{2,4,8\}$ hidden layers of width $W$ (linear map, batch
normalisation without affine parameters~\citep{ioffe2015batchnorm}, activation,
identity skip wherever input and output widths agree) and a linear read-out.
Chebyshev and Fourier put an affine LayerNorm between layers; KAN is pykan~0.2.8
with its default grid range $[-1,1]$, no grid update and the symbolic branch off
(that branch's four affine parameters per edge are counted but unused). The width (Pi-Net's
rank $h$) is solved in closed form from the exact parameter count, a polynomial
of degree at most two, and rounded to the nearest multiple of~8, or below~16 to
the nearest even number (at least~2). A shape is used only if its rounded count lies
within $50\%$ of the tier.

Both settings use AdamW~\citep{loshchilov2019adamw} (Adam~\citep{kingma2014adam}
with decoupled weight decay $10^{-4}$), default moments and no clipping. Biases
and Bernstein coefficients are not decayed; all other tensors are, including the
baselines' basis coefficients and LayerNorm gains, at the base rate. The kept
state is restored before testing. The seed sets the initialisation and, on HIGGS,
the batch order.

\paragraph{Substitution protocol (scale settings).}
In the four scale settings the host network and recipe are fixed and only the
activation module changes, one independent module per site. Widths are not
solved to a tier, so each activation adds its coefficients (sweep tables). The
transformers replace only the feed-forward hidden nonlinearity. In the ResNets,
the \PBN{} units and GELU keep ReLU at the post-skip site after each residual
addition, and on ImageNet every activation does.

\paragraph{Recipes, precision and hardware.}
\Cref{tab:setup-precision} gives each setting's optimiser, learning rates, batch,
epochs, precision and seeds. The MLP settings run in fp32 (TF32 off, the
PyTorch~2.0 default). CIFAR, the FT-Transformer and the ViT use fp16 mixed
precision~\citep{micikevicius2018mixed} with dynamic loss scaling; ImageNet uses
bf16 mixed precision without loss scaling, TF32 on. Each run uses one GPU, an NVIDIA A30 in every setting
but ImageNet, except the CIFAR degree-9 and baseline runs (NVIDIA V100, 16\,GB).

\begin{table}[htp]
  \centering
  \footnotesize
  \setlength{\tabcolsep}{2.5pt}
  \caption{Recipe of each setting. AMP is automatic mixed precision. Epochs are
  maxima where a
  stopping rule applies. Momentum is $0.9$ for both SGD settings.}
  \label{tab:setup-precision}
  \begin{tabular}{@{}llllll@{}}
    \toprule
    Setting & Optimiser, decay & Base lr & Batch, epochs, schedule & Precision & Seeds \\
    \midrule
    Regression     & AdamW, $10^{-4}$ & $10^{-2}$, $10^{-3}$ & full, $\le 3{,}000$, constant & fp32 & 42, 123, 456 \\
    Tabular        & AdamW, $10^{-4}$ & $10^{-3}$, $10^{-4}$ & $16{,}384$, $\le 500$, plateau & fp32 & 42, 123, 456 \\
    CIFAR          & SGD, $5\times10^{-4}$ & $0.1$, $0.05$ & $128$, $200$, cosine & fp16 AMP & 42, 123, 456 \\
    ImageNet       & SGD Nesterov, $10^{-4}$ & $0.1$ & $256$, $90$, warm-up, cosine & bf16 AMP & 42, 43, 44 \\
    FT-Transformer & AdamW, $10^{-5}$ & $10^{-4}$, $3\times10^{-4}$ & $1{,}024$, $\le 80$, constant & fp16 AMP & 42, 123, 456 \\
    ViT            & AdamW, $0.05$ & $2\times10^{-3}$ & $512$, $300$, warm-up, cosine & fp16 AMP & 42, 123, 456 \\
    \bottomrule
  \end{tabular}
\end{table}

\paragraph{Reported number.}
Every configuration is reported (Appendices~\ref{app:full-regression} to~\ref{app:full-vit}) as the median and range
over its seeds (three seeds on ImageNet, one for \PBNkb{}). Nothing is chosen on test data. Where one
configuration per activation must be named, it is chosen on validation. The
checkpoint read is the best-validation state on CIFAR and the ViT, the state kept
by the setting's improvement threshold in the MLP settings and on the
FT-Transformer, and on ImageNet, whose test labels are not public, the best
validation top-1 over training, selected and reported on one set.

\subsection{Parameter counts}
\label{app:params}

\Cref{tab:params-mlp,tab:params-scale} give the trainable parameters of every
network. In the MLP settings the width is solved so that every configuration
meets its parameter tier, activation coefficients included
(\cref{app:setup-common}). Counts still differ within a tier because widths are
rounded and shapes differ, and in function fitting because the input dimension
changes from target to target. In the scale settings the host network is fixed
and each learnable activation adds its coefficients to it. The largest addition
is $10.4\%$ of the default FT-Transformer, for \PBNk{} with $n=9$ and $K=8$. On
the ResNets it is at most $2.4\%$, and in the ViT at most $0.02\%$.

\begin{table}[htp]
\centering
\scriptsize
\setlength{\tabcolsep}{3pt}
\caption{Trainable parameters in the two MLP settings: the smallest and largest
count over each activation's configurations at each parameter tier (in function
fitting also over the targets).}
\label{tab:params-mlp}
\begin{tabular}{@{}lrrrrrr@{}}
\toprule
 & \multicolumn{3}{c}{Function fitting} & \multicolumn{3}{c}{HIGGS} \\
\cmidrule(lr){2-4}\cmidrule(l){5-7}
Architecture & $10^3$ & $10^4$ & $10^5$ & $10^3$ & $10^4$ & $10^5$ \\
\midrule
\PBNz{} & $823$ to $1{,}273$ & $8{,}513$ to $12{,}193$ & $94{,}305$ to $106{,}441$ & $881$ to $1{,}129$ & $9{,}265$ to $10{,}913$ & $95{,}537$ to $102{,}961$ \\
\PBNk{} & $737$ to $1{,}357$ & $7{,}921$ to $11{,}497$ & $93{,}889$ to $106{,}513$ & $773$ to $1{,}157$ & $7{,}993$ to $10{,}601$ & $97{,}649$ to $106{,}289$ \\
KAN & $812$ to $1{,}232$ & $8{,}736$ to $11{,}716$ & $93{,}728$ to $110{,}090$ & $812$ to $868$ & $9{,}744$ to $10{,}092$ & $100{,}688$ to $101{,}152$ \\
Chebyshev & $888$ to $1{,}128$ & $8{,}112$ to $10{,}152$ & $94{,}944$ to $105{,}696$ & $882$ to $1{,}074$ & $9{,}888$ to $10{,}584$ & $99{,}960$ to $100{,}992$ \\
Fourier & $805$ to $1{,}293$ & $9{,}361$ to $12{,}935$ & $90{,}481$ to $109{,}281$ & $935$ to $1{,}005$ & $9{,}717$ to $11{,}209$ & $95{,}617$ to $104{,}105$ \\
Pi-Net & $953$ to $1{,}205$ & $8{,}017$ to $10{,}193$ & $99{,}945$ to $102{,}529$ & $901$ to $1{,}129$ & $10{,}153$ to $10{,}801$ & $99{,}961$ to $100{,}801$ \\
ReLU, tanh & $793$ to $1{,}249$ & $9{,}001$ to $11{,}801$ & $98{,}593$ to $103{,}593$ & $753$ to $1{,}071$ & $8{,}353$ to $11{,}257$ & $98{,}737$ to $105{,}241$ \\
\bottomrule
\end{tabular}
\end{table}

\begin{table}[htp]
\centering
\scriptsize
\setlength{\tabcolsep}{3.5pt}
\caption{Trainable parameters in the four scale settings: the host network with a
fixed activation (ReLU, GELU and tanh add none), and the parameters each
learnable activation adds to it, over its configurations.}
\label{tab:params-scale}
\begin{tabular}{@{}llrrrrr@{}}
\toprule
Data & Host network & Fixed activation & $+$\PBNz{} & $+$\PBNk{} & $+$\BerLU{} & $+$\GRKAN{} \\
\midrule
CIFAR-10 & ResNet-18 & 11{,}173{,}962 & 7{,}936 to 19{,}840 & 55{,}552 to 162{,}688 & 17 &  \\
CIFAR-100 & ResNet-18 & 11{,}220{,}132 & 7{,}936 to 19{,}840 & 55{,}552 to 162{,}688 & 17 &  \\
ImageNet & ResNet-34 & 21{,}797{,}672 & 15{,}360 to 38{,}400 & 314{,}880 & one per site &  \\
ImageNet & ResNet-50 & 25{,}557{,}032 & 30{,}464 to 76{,}160 & 624{,}512 & one per site &  \\
HIGGS & FT-Transformer & 902{,}209$^{a}$ & 6{,}912 to 11{,}520 & 29{,}952 to 94{,}464 & 3 &  \\
CIFAR-10 & ViT-T/4 & 5{,}362{,}762 & 48 to 120 & 84 to 876 & 12 & 624 \\
CIFAR-100 & ViT-T/4 & 5{,}380{,}132 & 48 to 120 & 84 to 876 & 12 & 624 \\
\bottomrule
\end{tabular}

\smallskip
\raggedright\scriptsize
$^{a}$With ungated feed-forward blocks (ReLU, GELU); the default gated ReGLU
block has $902{,}593$.
\end{table}

\subsection{Function fitting: the regression suite}
\label{app:setup-regression}

\paragraph{Data.}
53 noiseless closed-form targets: nine toy functions of the KAN
paper~\citep{liu2024kan}; 15 bivariate SciPy special
functions~\citep{virtanen2020scipy} (Jacobi $\mathrm{sn}$, incomplete elliptic
integrals of both kinds, $J_\nu$, $Y_\nu$, $I_\nu$, $K_\nu$ of real order,
$P_\nu^m$ with $m\le2$, and real parts of five spherical harmonics of degree
$\le2$); 27 dimensionless Feynman equations~\citep{udrescu2020aifeynman} as
tabulated by \citet{liu2024kan}; and $e^{-x^2}\sin 5x$ and $e^{-x/4}\cos x$. Input
dimension is 1 to 100 (38 targets bivariate). The 100-dimensional target is one of the nine toy functions. Aggregates over targets exclude it. Inputs are uniform on $[-1,1]^d$,
narrowed or shifted per target at poles, branch points, restricted domains and
positive physical quantities (the whole sphere for the harmonics, $[-5,5]$ for
the last two targets). Each target is sampled once with a fixed seed, 5{,}000
points split in draw order 3{,}000/1{,}000/1{,}000, unstandardised.

\paragraph{Training and reported number.}
Full batch (one step per epoch), mean squared error, no schedule, warm-up or
augmentation. Validation root-mean-square error (RMSE) is computed after every step (batch
normalisation in evaluation mode). The kept state is the last epoch that improved
on the best so far by more than $0.1\%$ relative (the first epoch counts); a run
stops after $300$ epochs without one, at $3{,}000$ epochs, or at a non-finite
training loss. The reported number is the test mean squared error
$\frac{1}{m}\sum_{i=1}^{m}(\hat y_i - y_i)^2$ over the $m=1{,}000$ test points, at the kept state.

\paragraph{Realised parameter counts.}
$737$ to $1{,}357$, $7{,}921$ to $12{,}935$ and $90{,}481$ to $110{,}090$ at the three
tiers (\cref{tab:sweep-regression}; per activation in \cref{tab:params-mlp}).

\begin{table}[htp]
\centering
\footnotesize
\setlength{\tabcolsep}{2pt}
\caption{Sweeps of the two MLP settings, per activation. Every configuration runs
at each parameter tier ($10^3$, $10^4$ and $10^5$ trainable parameters) with
seeds 42, 123 and 456. The width is solved per tier, not swept, and a shape is
built only where it fits the tier. Learning rates (lr) are
$\{10^{-3},10^{-2}\}$ for regression and $\{10^{-4},10^{-3}\}$ on HIGGS. $D$:
hidden layers; $n$: Bernstein degree; $K$: interior knots, $\bar{K}$ its upper bound; $L$: edge layers;
$G$: grid size; $N$: polynomial degree. \emph{Cfg.}: configurations per
parameter tier (per target for regression).}
\label{tab:sweep-regression}\label{tab:sweep-tabular}
\begin{tabular}{@{}l>{\raggedright\arraybackslash}p{0.40\linewidth}c>{\raggedright\arraybackslash}p{0.335\linewidth}c@{}}
\toprule
Architecture & Regression sweep & Cfg. & HIGGS sweep & Cfg. \\
\midrule
\PBNz{} & $D\in\{2,4,8\}\times n\in\{3,5,9\}\times2$ lr & 18 & same & 18 \\
\PBNk{} & $D\in\{2,4,8\}\times K\in\{1,3\}\times n\in\{3,5,9\}\times2$ lr & 36 & $D\in\{2,4,8\}\times K\in\{2,4\}\times n\in\{5,9\}\times2$ lr & 24 \\
\PBNkb{} & $D\in\{2,4,8\}\times\bar{K}\in\{1,3\}\times n\in\{3,5,9\}\times2$ lr & 36 & $D\in\{2,4,8\}\times n\in\{5,9\}\times2$ lr$^{d}$ & 12 \\
\midrule
KAN & 3 shapes $(L,G)$$^{a}$ $\times\,2$ lr & 6 & same$^{b}$ & 4/6/6 \\
Chebyshev & $(L,\mathit{deg})\in\{(2,4),(2,8),(3,4)\}\times2$ lr & 6 & same & 6 \\
Fourier & $(L,G)\in\{(2,8),(2,32),(3,8)\}\times2$ lr & 6 & same$^{c}$ & 4/6/6 \\
Pi-Net & $N\in\{3,5,8\}\times2$ lr & 6 & same & 6 \\
\midrule
ReLU MLP & $D\in\{2,4,8\}\times2$ lr & 6 & same & 6 \\
tanh MLP & $D\in\{2,4,8\}\times2$ lr & 6 & same & 6 \\
\bottomrule
\end{tabular}

\smallskip
\raggedright\scriptsize
$^{a}$$(2,5)$, $(3,5)$, $(2,20)$ at $10^3$ and $10^4$; $(2,5)$, $(2,20)$, $(2,100)$
at $10^5$. \quad $^{b}$At $10^3$: $(2,5)$, $(3,5)$. \quad $^{c}$At $10^3$: $(2,8)$,
$(3,8)$. \quad $^{d}$$\bar{K}=1$ at $10^3$ and $10^4$, at most $3$ at $10^5$. \quad HIGGS Cfg.\ 4/6/6 are for $10^3$/$10^4$/$10^5$.
\end{table}

\subsection{Tabular classification: MLPs on HIGGS}
\label{app:setup-tabular}

HIGGS~\citep{baldi2014searching} (UCI repository~\citep{uci_repository}) has
11M simulated collision events with 28 kinematic features and a binary label. One
stratified 80/10/10 split with a fixed seed ($8.8$M/$1.1$M/$1.1$M, signal fraction
$0.530$ in each) serves every run here and on the FT-Transformer. Features are
standardised with training statistics, with no augmentation or reweighting.
Training minimises binary cross-entropy on one logit, with batches reshuffled
every epoch. After each epoch, validation AUC drives PyTorch's
\texttt{ReduceLROnPlateau} (mode max, factor $0.5$, patience $10$). A copy of the
model is kept whenever validation AUC exceeds that of the last kept copy by more than
$10^{-3}$. Training stops after 30 epochs without such a gain (cap 500; runs
lasted 31 to 446 epochs, none non-finite). The reported number is the test ROC
AUC~\citep{pedregosa2011sklearn} of the kept copy. Infeasible at $10^3$: KAN
$(L,G)=(2,20)$ and Fourier $(2,32)$. Realised counts are $753$ to $1{,}157$,
$7{,}993$ to $11{,}257$ and $95{,}537$ to $106{,}289$ (per activation in
\cref{tab:params-mlp}); widths run from 2 to $680$.
Runs near chance are kept: Fourier $(3,8)$ at $10^3$ (four of six runs near
$0.51$) and one Pi-Net run at $10^3$ ($0.505$).
\subsection{Convolutional networks: ResNet-18 on CIFAR}
\label{app:setup-cifar}

\paragraph{Data and host network.}
CIFAR-10 and CIFAR-100~\citep{cifar10}, split 45{,}000/5{,}000/10{,}000 by one
fixed permutation of the training set shared by every run, normalised with
per-dataset channel statistics. The CIFAR ResNet-18~\citep{he2016deep} has a
$3\times3$ stride-1 stem without max-pooling, four stages of two basic blocks
(64, 128, 256, 512 channels), $1\times1$ convolution and batch-normalisation
shortcuts where stride or width changes, global average pooling and a linear
classifier (11.17M parameters on CIFAR-10, 11.22M on CIFAR-100, with ReLU). Its 17
activation sites (3{,}904 channels) are the stem, one in-block site per block and
one post-skip site per residual addition. The three \PBN{} forms and
GELU take the stem and in-block sites (9 sites, 1{,}984 channels) and keep ReLU at
the 8 post-skip sites, after each residual addition.

\paragraph{Recipe and reported number.}
SGD (no Nesterov) with cosine annealing~\citep{loshchilov2017sgdr} to zero,
stepped per epoch, no warm-up. Weight decay applies only to convolution and linear
weights. The \BerLU{} slope joins the Bernstein coefficient group. Cross-entropy without label smoothing; augmentation is a 4-pixel-padded
random crop and a horizontal flip. There is no early stopping. The weights of the
best validation epoch (earliest on ties) are tested.

\begin{table}[htp]
\centering
\footnotesize
\setlength{\tabcolsep}{3.5pt}
\caption{Sweep for ResNet-18 on CIFAR-10 and CIFAR-100; the three \PBN{} forms and
GELU keep ReLU after each residual addition. \emph{Act.\ params} are the activation
parameters added to the backbone. \emph{Configs} and \emph{runs} are summed over
both datasets; seeds 42, 123 and 456 throughout.}
\label{tab:sweep-cifar}
\begin{tabular}{@{}lccl rrr@{}}
\toprule
Architecture & $n$ & $K$ & Base lr & Act.\ params & Configs & Runs \\
\midrule
ReLU, GELU        &                 &     & $\{0.1, 0.05\}$ & 0 & 8 & 24 \\
\BerLU{}          &                 &     & $\{0.1, 0.05\}$ & 17 & 4 & 12 \\
\midrule
\PBNz{}      & $\{3, 5, 9\}$   &     & $\{0.1, 0.05\}$ & 7{,}936 to 19{,}840 & 12 & 36 \\
\PBNk{}         & $\{3, 5, 9\}$   & 8   & $\{0.1, 0.05\}$ & 55{,}552 to 162{,}688 & 12 & 36 \\
\PBNkb{}        & $\{3, 5, 9\}$   & $\bar{K}{=}7$ & $\{0.1, 0.05\}$ & & 12 & 36 \\
\midrule
Total             &                 &     &                 &           & 48 & 144 \\
\bottomrule
\end{tabular}
\end{table}
\subsection{Convolutional networks at scale: ResNet-34 and ResNet-50 on ImageNet}
\label{app:setup-imagenet}

\paragraph{Data and host networks.}
ImageNet-1k~\citep{deng2009imagenet,russakovsky2015imagenet}: the full training
split (about 1.28M images, 5{,}004 steps of 256 per epoch, last partial batch
dropped); the 50{,}000-image validation split is both monitor and report set.
Training uses a random-resized crop to 224 (area 8 to 100\%, aspect ratio $3/4$ to $4/3$)
and a horizontal flip ($p=0.5$, drawn once per batch). Evaluation resizes the
shorter side to 256 and centre-crops 224. Both normalise with ImageNet
statistics. ResNet-34 (basic blocks) and ResNet-50 (bottleneck, stride on the
$3\times3$ convolution)~\citep{he2016deep} have the standard stem and projection
shortcuts. ReLU is the torchvision model. The others use our re-implementation,
identical in topology and parameter count but with an $\mathcal{N}(0,0.01^2)$,
zero-bias classifier. Both use Kaiming-normal (fan-out) convolutions and no
zero-initialised residual normalisation. Every activation replaces the stem and
in-block sites (17 in ResNet-34, 33 in ResNet-50) and keeps ReLU at the 16
post-skip sites. Per-channel Bernstein coefficients add 15{,}360 to 314{,}880
parameters to ResNet-34 (21.80M) and 30{,}464 to 624{,}512 to ResNet-50 (25.56M).

\paragraph{Recipe and reported number.}
The learning rate warms up linearly per step over 5 epochs, then follows a cosine
with a 90-epoch period counted from the end of warm-up (final rate about
$7.6\times10^{-4}$). Weight decay applies to convolution and classifier weights,
not to biases, batch normalisation or Bernstein coefficients. Cross-entropy with label smoothing $0.1$~\citep{szegedy2016rethinking}; no
gradient clipping, weight averaging, mixup, CutMix, stochastic depth or early
stopping. The seeds initialise the Python, NumPy and PyTorch generators (cuDNN
not deterministic). The reported value is the highest validation top-1 over the 90
epochs, which is the saved checkpoint.

\begin{table}[htp]
\centering
\footnotesize
\caption{ImageNet sweep. Every row runs on ResNet-34 and ResNet-50 at base
learning rate $0.1$ for 90 epochs with seeds 42, 43 and 44 (runs $=$
configurations $\times$ 2 depths $\times$ 3 seeds), with ReLU at every post-skip
site. The \PBNkb{} row has seed 44 only. The \PBNk{} row carries the per-piece factor.}
\label{tab:sweep-imagenet}
\begin{tabular}{@{}lllrr@{}}
\toprule
Architecture & Shape values & Post-skip & Configs & Runs \\
\midrule
ReLU, GELU, tanh, \BerLU{} &              & ReLU  & 4 & 24 \\
\PBNz{}  & $n=9$                        & ReLU  & 1 & 6 \\
\PBNz{}  & $n=3$                        & ReLU  & 1 & 6 \\
\PBNk{}       & $(n,K)=(9,8)$                & ReLU  & 1 & 6 \\
\PBNkb{}      & $(n,\bar{K})=(3,3)$          & ReLU  & 1 & 2 \\
\midrule
Total         &                              &       & 8 & 44 \\
\bottomrule
\end{tabular}
\end{table}
\subsection{FT-Transformer on HIGGS}
\label{app:setup-ftt}

\paragraph{Data and host network.}
The HIGGS split of \cref{app:setup-tabular}. The FT-Transformer
of~\citet{gorishniy2021ftt} on numerical features has a per-feature linear
tokeniser with bias and a [CLS] token; three pre-norm blocks with
$d_{\text{token}}=192$ and 8 heads, the first without the pre-attention LayerNorm;
attention dropout $0.2$, feed-forward dropout $0.1$, no residual dropout; and a
head (LayerNorm, ReLU, linear) on [CLS] with one logit. Initialisation follows the
reference implementation. ReGLU maps $192\to512$, gates to $256$ and maps back to
$192$. Every other configuration is ungated, $192\to384\to192$, which matches
ReGLU's weight-matrix count (128 fewer bias entries per block). Bernstein curves
are per hidden channel. \BerLU{} has one slope per layer.

\paragraph{Recipe.}
AdamW (default moments) at a constant rate, no warm-up or clipping; batches are
reshuffled every epoch by a generator seeded with the run seed; binary
cross-entropy. Weight decay applies to the weight matrices of attention, the
feed-forward blocks and the head, not to biases, LayerNorm, the tokeniser or
[CLS]. The \BerLU{} slope joins the Bernstein coefficient group.

\paragraph{Boundary rule.}
A linear layer sits between the LayerNorm and the activation here, so nothing
keeps the unit's input inside $[-5,5]$. On trained FT-Transformer checkpoints with
clamped units ($68.4$M activation inputs from HIGGS test rows per activation),
$10.75\%$ of the inputs of \PBNz{} and $2.97\%$ of those of \PBNk{} fall outside
it, against $0.23\%$ in the CIFAR ResNet-18, where batch normalisation precedes the
unit. A clamped unit is constant outside the interval and passes no gradient
there, so every reported FT-Transformer run continues its units linearly with the
boundary slope. The rule changes little. With the clamp instead, the
validation-selected \PBNz{} reaches a test AUC of $0.8710$ ($0.8707$ with the
tail) and \PBNk{} $0.8716$ ($0.8717$). Over the twelve shapes and learning rates
run with both rules, the tail changes the median test AUC by $-0.0006$ to
$0.0011$, raising it for seven of the eight \PBNk{} configurations and lowering it
slightly for the four \PBNz{} ones.

\paragraph{Stopping rule and reported number.}
After every epoch, validation AUC on the full split is compared with a stored
reference; a checkpoint is written, and the reference reset, whenever it is higher
by more than $\delta=10^{-3}$, and training stops after 5 epochs without one (cap
80, never reached). The reported number is the checkpoint's test ROC AUC on the
logits. There are 60 runs (20 configurations $\times$ 3 seeds).

\begin{table}[htp]
\centering
\footnotesize
\setlength{\tabcolsep}{3.5pt}
\caption{FT-Transformer sweep on HIGGS, seeds 42, 123 and 456 throughout.
Every \PBN{} unit continues linearly outside $[-5,5]$.
\emph{Params} is the measured trainable total.}
\label{tab:sweep-ftt}
\begin{tabular}{@{}llcrrr@{}}
\toprule
Architecture & Shape axes & lr ($10^{-4}$) & Cfgs & Runs & Params \\
\midrule
ReGLU (default) &  & 1, 3 & 2 & 6 & 902{,}593 \\
ReLU &  & 1, 3 & 2 & 6 & 902{,}209 \\
GELU &  & 1, 3 & 2 & 6 & 902{,}209 \\
\BerLU{} &  & 1, 3 & 2 & 6 & 902{,}212 \\
\PBNz{} & $n\in\{5,9\}$ & 1, 3 & 4 & 12 & 909{,}121 to 913{,}729 \\
\PBNk{} & $n\in\{5,9\}$, $K\in\{4,8\}$ & 1, 3 & 8 & 24 & 932{,}161 to 996{,}673 \\
\PBNkb{} & $n\in\{5,9\}$, $\bar{K}{=}3$ & 1, 3 & 4 & 12 & \\
\midrule
Total & & & 24 & 72 & \\
\bottomrule
\end{tabular}
\end{table}

\subsection{Vision transformer: ViT-T/4 on CIFAR}
\label{app:setup-vit}

\paragraph{Data and host network.}
The CIFAR split of \cref{app:setup-cifar}. The ViT-T/4~\citep{dosovitskiy2021vit}
(DeiT's Tiny configuration~\citep{touvron2021deit}) has a stride-4 $4\times4$
patch embedding (64 tokens and a class token), a learnable position embedding, 12
pre-LayerNorm blocks of width 192 with 3 heads and MLP width 768, a final
LayerNorm, a linear head on the class token and no dropout. Linear weights, the
position embedding and the class token start from a truncated normal (standard
deviation $0.02$), biases at zero; with a parameter-free activation it has 5.38M
parameters (CIFAR-100) and 5.36M (CIFAR-10). Each block owns its activation. The
\PBN{} layers are built over one channel and broadcast over the 768 hidden
channels, one curve per block. \BerLU{} has one slope per block, and \GRKAN{} 8
groups of 96 channels with degree-5 numerators and one shared degree-4
denominator (52 parameters per block). Odd $K$ puts a knot at the origin.

\paragraph{Recipe and reported number.}
AdamW with $\beta=(0.9,0.999)$, 88 steps per epoch, no early stopping or
clipping. The rate, updated per epoch, rises linearly from $10^{-6}$ over 10
epochs, follows a cosine to $10^{-5}$ ending at epoch 290, and stays there. Weight
decay applies to linear and patch-embedding weights, the position embedding, the
class token, the \BerLU{} slope and the \GRKAN{} coefficients, not to biases,
LayerNorm or Bernstein coefficients. Augmentation and schedule follow the
CIFAR-100 configuration of Compact Transformers~\citep{hassani2021cct},
implemented with torchvision: random resized crop to 32 (scale $[0.8,1]$,
bicubic), horizontal flip, RandAugment~\citep{cubuk2020randaugment} (2
operations, magnitude 9 of 31 levels), random
erasing~\citep{zhong2020randomerasing} ($p=0.25$, random fill), then per batch
Mixup~\citep{zhang2018mixup} ($\alpha=0.8$) or CutMix~\citep{yun2019cutmix}
($\alpha=1.0$) with equal probability, CutMix weighted by the clipped box area.
Label smoothing $0.1$ is applied before mixing (cross-entropy on soft targets).
Stochastic depth~\citep{huang2016stochasticdepth} acts per sample on both residual
branches, rising linearly from 0 to $0.1$ over the blocks. The weights of the
first epoch with the best validation accuracy are tested. No loss became non-finite. One tanh run
(CIFAR-10, seed 456) peaked at epoch 12, then failed to train (26\% final
training accuracy), and is kept at 47.36\%.

\paragraph{Shared setting.}
The learning rate follows the CIFAR-100 recipe of Compact Transformers
($6\times10^{-4}$ at batch 128; \citealp{hassani2021cct}) scaled to our batch of
512: among $10^{-3}$, $2\times10^{-3}$ and $4\times10^{-3}$, which bracket its
square-root ($1.2\times10^{-3}$) and linear ($2.4\times10^{-3}$) scalings, a
single-seed CIFAR-100 pilot of both \PBN{} forms selected $2\times10^{-3}$ on
validation accuracy, together with stochastic depth $0.1$. Every configuration,
baselines included, uses them on both datasets.

\begin{table}[htp]
\centering
\footnotesize
\caption{Vision transformer sweep (ViT-T/4): one recipe,
CIFAR-10 and CIFAR-100, seeds 42, 123, 456 (runs $=$ configurations $\times$ 2
datasets $\times$ 3 seeds). The \PBNkb{} row has 4 configurations per dataset. Three have $\bar{K}=1$. The fourth has $\bar{K}=3$, with $n=5$ on CIFAR-10 and $n=3$ on CIFAR-100. \emph{Act.\ params} counts activation parameters
over the 12 blocks.}
\label{tab:sweep-vit}
\begin{tabular}{@{}llrrr@{}}
\toprule
Architecture & Shape axes & Act.\ params & Configs & Runs \\
\midrule
ReLU, GELU, tanh &                                   & 0         & 3  & 18 \\
\BerLU{}     & one slope per block                   & 12        & 1  & 6  \\
\GRKAN{}     & 8 groups, rational $(5,4)$            & 624       & 1  & 6  \\
\PBNz{} & $n\in\{3,5,9\}$                       & 48 to 120   & 3  & 18 \\
\PBNk{}    & $n\in\{3,5,9\}\times K\in\{1,3,7\}$   & 84 to 876   & 9  & 54 \\
\PBNkb{}   & $n\in\{3,5,9\}$ at $\bar{K}{=}1$, one at $\bar{K}{=}3$ &   & 4  & 24 \\
\midrule
Total        &                                       &           & 21 & 126 \\
\bottomrule
\end{tabular}
\end{table}

\clearpage
\section{Overview of the results}
\label{app:full}

This appendix gathers the results across settings: when to use \PBN{}
(\cref{app:when}), accuracy against cost and memory (\cref{app:cost-benefit})
and every activation on every benchmark (\cref{app:full-summary}).
Appendices~\ref{app:full-regression} to~\ref{app:full-vit} then report each setting in full,
one appendix per setting: the configurations on test and on validation data, the
spread over configurations and seeds, the effect of the shape parameters, a
control for the size of the grids, learning curves, the crossing analysis of
\cref{sec:res-convergence} and the cost per epoch relative to ReLU. Unless a
caption says otherwise, a configuration is summarised by the median over its
seeds and their range, the ringed marker is the configuration selected on
validation, and ReLU's selected configuration is the reference. In the
crossing analysis, a configuration's curve is, at each epoch, the median over
seeds of the best validation value so far. In the two HIGGS settings and in
function fitting it is the value of the checkpoint that the stopping rule keeps
so far. The target is the end of the curve of ReLU's selected configuration.

\FloatBarrier
\subsection{Decision on PBN Usage}
\label{app:when}

\begin{figure}[htp]
  \centering
  \includegraphics[width=\textwidth]{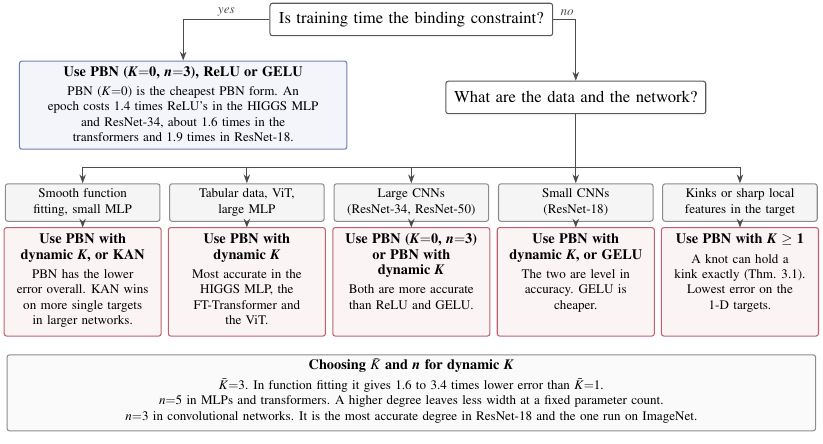}
  \caption{Guidelines for using \PBN{} across the benchmarks. Red boxes recommend \PBN{}. The blue box also offers fixed activations. Each box states the reason for its recommendation.}
  \label{fig:when}
\end{figure}

\Cref{fig:when} summarizes the empirical results of \cref{sec:results} into a practical decision chart, inspired by the activation selection guide introduced by \citet{liu2024kan}. The flowchart is designed to be read from top to bottom, beginning with the most critical constraint: training time. Because \PBN{} requires more compute time per epoch than fixed activations (as detailed in Appendix~\ref{app:cost-benefit}), the chart immediately directs users to the most computationally efficient alternatives if training budget is the primary bottleneck.

If training time is flexible, the chart branches based on the specific data modality and network architecture, recommending the most accurate activation observed in our corresponding experiments. The strength of these recommendations depends directly on the empirical margin of victory. The chart provides firm recommendations for settings where \PBN{} demonstrates a clear lead, such as the HIGGS MLP, the vision transformer, and large convolutional networks. In settings where the performance gap is narrow, such as the FT-Transformer, small convolutional networks, and function fitting, the recommendation is softer, explicitly listing highly competitive fixed activations or KAN alongside \PBN{}.

Additionally, the chart includes a specialized branch for modeling non-smooth functions with kinks. Because our function-fitting benchmark suite does not contain one-dimensional targets with inherent kinks, this specific branch is grounded purely in the theoretical exact-representation guarantees of \cref{thm:relu-exact} rather than empirical trials. Finally, to ensure the chart is immediately actionable without requiring expensive hyperparameter sweeps, the bottom box provides default values for $\bar{K}$ and $n$ when deploying \PBN{} with dynamic $K$ ($K\rightarrow\bar{K}$).

\FloatBarrier
\subsection{Accuracy, cost and memory}
\label{app:cost-benefit}

\begin{figure}[htp]
  \centering
  \includegraphics[width=\textwidth]{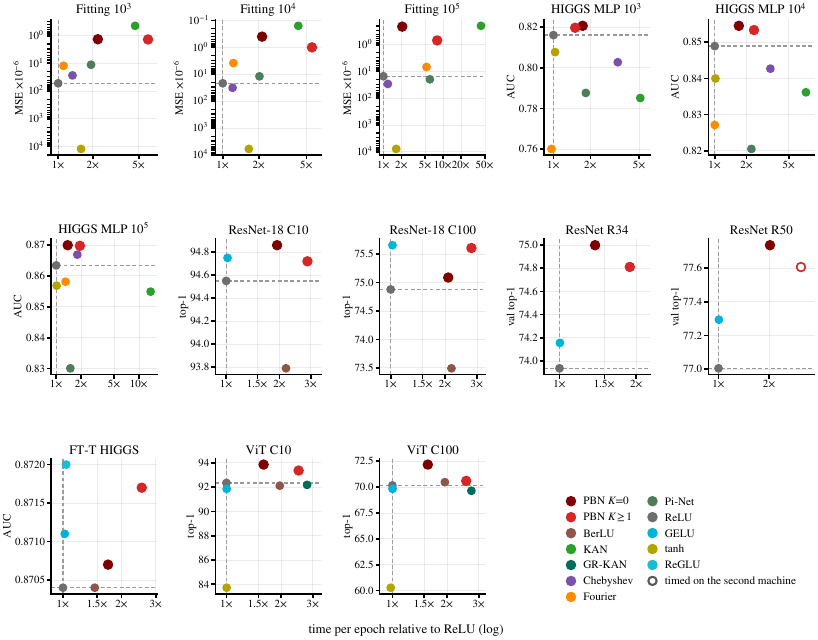}
  \caption{Accuracy against cost. One panel per benchmark column. Each marker is
  an activation at its validation-selected configuration, placed by its reported
  metric (function fitting: test MSE, log axis, lower at the top) and its time
  per epoch relative to ReLU in the same column, each run alone on one GPU. The
  dashed lines mark ReLU. On ImageNet, the open marker was timed on the second
  machine (\cref{fig:in-cost}); \BerLU{} and tanh have no ReLU run timed under
  their conditions and are not drawn. Every \PBN{} marker lies on the better side of ReLU's line, at 1.4 to 3.1 times ReLU's epoch time in the scale settings.}
  \label{fig:cost-benefit}
\end{figure}

\Cref{fig:cost-benefit} places each activation, at its validation-selected
configuration, by its reported metric and its time per epoch relative to ReLU,
for every column of \cref{fig:cross-arena}. In function fitting, \PBNz{} lowers
the error of the ReLU network 39 to 72 times for about twice its epoch time. KAN
is more accurate still, by a factor of 2.5 to 3.0 at $10^3$ and $10^4$
parameters, but it costs 4.3 to 43 times ReLU. At $10^5$, its error is only 7\%
below that of \PBNz{}, for 21 times the epoch time of \PBNz{}. \PBNk{} has a higher error
than \PBNz{} at 2.6 to 3.8 times its cost. The Chebyshev, Fourier and Pi-Net
units cost 1.1 to 6.0 times ReLU and keep at least eight times the error of
\PBNz{}.

On HIGGS, \PBNz{} has the best AUC of the activations drawn at every tier for 1.4 to 1.7 times ReLU's
epoch time, and \PBNk{} the second best for 1.5 to 2.3 times. KAN costs 5.1 to
13.7 times ReLU and still trails it at every tier. Chebyshev at $10^5$ parameters
is the only other learnable basis that improves on ReLU, and it is both slower
and less accurate than \PBNz{}.

In the scale settings, the better \PBN{} form gains 0.3 to 2.0 points of top-1
over ReLU, at 1.4 to 3.1 times ReLU's epoch time. The largest gains come from
\PBNz{} in the ViT, 1.5 and 2.0 points for 1.6 times ReLU's epoch time. In these
settings \PBNk{} costs 1.3 to 1.6 times as much as \PBNz{}. It is the more
accurate form only on CIFAR-100 and in the FT-Transformer, and in these two
columns GELU and ReGLU are slightly more accurate still, at about ReLU's cost.
GELU costs almost nothing more than ReLU and gains 0.2 to 0.8 points on the
ResNets, but it loses 0.3 to 0.5 points in the ViT. \BerLU{} and \GRKAN{} cost
1.5 to 2.8 times ReLU and fall below it in five of their seven markers. Only
\BerLU{} in the ViT on CIFAR-100 is above ReLU, and \BerLU{} in the
FT-Transformer is level with it.

\begin{figure}[htp]
  \centering
  \includegraphics[width=\textwidth]{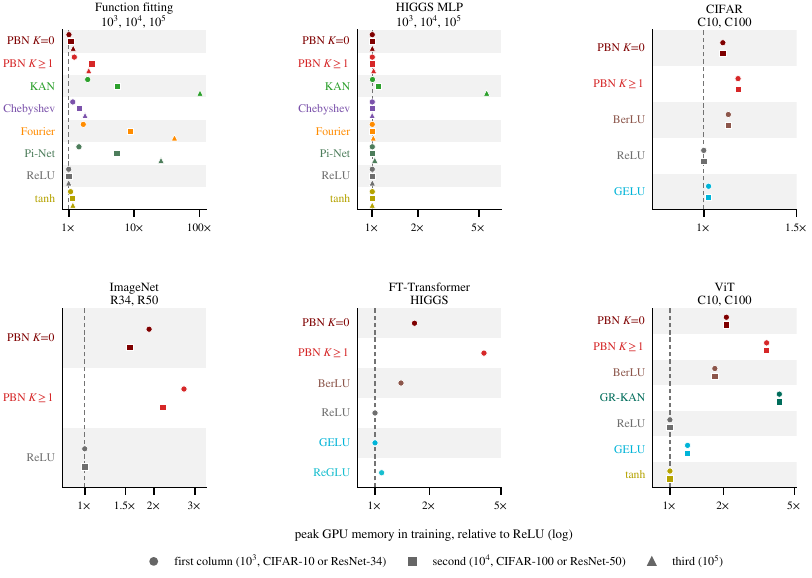}
  \caption{Peak GPU memory during training, relative to ReLU in the same column (log axis), for each activation at its validation-selected configuration. The markers are the columns of the setting: the three parameter tiers in the MLP settings, CIFAR-10 and CIFAR-100 for the ResNet-18 and the ViT, and ResNet-34 and ResNet-50 on ImageNet, where the memory of \PBN{} and ReLU was measured separately, in a short training run on one A30 at 128 images per GPU. The dashed line marks ReLU. Both \PBN{} forms stay within 2.3 times ReLU's memory in the MLP settings and on CIFAR and within 4.1 times elsewhere, while KAN needs up to 102 times in function fitting.}
  \label{fig:memory}
\end{figure}

\paragraph{Memory.}
\Cref{fig:memory} gives the peak GPU memory that training allocates, relative to
ReLU, for each activation at its validation-selected configuration. In the scale
settings, \PBNz{} needs 1.09 times ReLU's memory in the ResNet-18, 1.65 times in
the FT-Transformer and 2.07 times in the ViT. \PBNk{} needs 1.16, 4.01 and 3.49
times. The overhead of \PBNk{} is largest in the transformers. There it needs more
than \BerLU{} (1.39 and 1.79 times) and GELU (at most 1.26 times), but in the ViT
it stays below \GRKAN{} (4.11 times). The memory does not grow with the degree or
the number of knots. On CIFAR, the selected \PBNz{} configurations with $n=3$ and
$n=9$ peak within 0.01\% of each other. In the ViT, every shape of a \PBN{} form
peaks at the same memory on each dataset, and in the FT-Transformer the four \PBNk{}
shapes peak within 0.03\% of one another. In function fitting, both \PBN{} forms
stay within 2.3 times ReLU at every tier. The memory of the layer-level networks
grows with the tier instead: KAN needs 1.95 times ReLU's memory at $10^3$
parameters and 102 times at $10^5$, and the Fourier and Pi-Net units reach 42
and 26 times. On HIGGS, the data set is held on the GPU and dominates the memory
of every network. Every activation is within 4\% of ReLU there, except KAN at
$10^4$ and $10^5$ parameters (1.1 and 5.6 times). On ImageNet, the memory was
measured afterwards, in a short training run of each selected configuration on
one A30 at 128 images per GPU. \PBNz{} needs 1.90 and 1.57 times ReLU's memory
with ResNet-34 and ResNet-50, and \PBNk{} 2.69 and 2.18 times. A training step in
these runs, without data loading, takes 2.1 times as long as ReLU's with \PBNz{}
and 3.0 and 3.1 times with \PBNk{}.

\Cref{tab:triton} measures the effect of the fused Triton kernels on one
setting. The same network is trained twice, with the kernels and with the unit
evaluated by plain PyTorch operations. With the kernels an epoch is 5.8 times
faster and the peak memory is 2.1 times lower.

\begin{table}[htp]
\centering
\small
\caption{Effect of the fused Triton kernels on the HIGGS MLP at $10^5$ parameters
(\PBNz{}, depth 4, $n=9$). Each run is alone on one NVIDIA A30. The time is the
median over four epochs.}
\label{tab:triton}
\begin{tabular}{@{}lrrr@{}}
\toprule
 & With kernels & Without kernels & Ratio \\
\midrule
Time per epoch (s) & 3.77 & 22.06 & 5.8 \\
Peak GPU memory (MB) & 1{,}789 & 3{,}711 & 2.1 \\
\bottomrule
\end{tabular}
\end{table}

\FloatBarrier
\subsection{Summary by activation}
\label{app:full-summary}

\begin{figure}[htp]
  \centering
  \includegraphics[width=\textwidth]{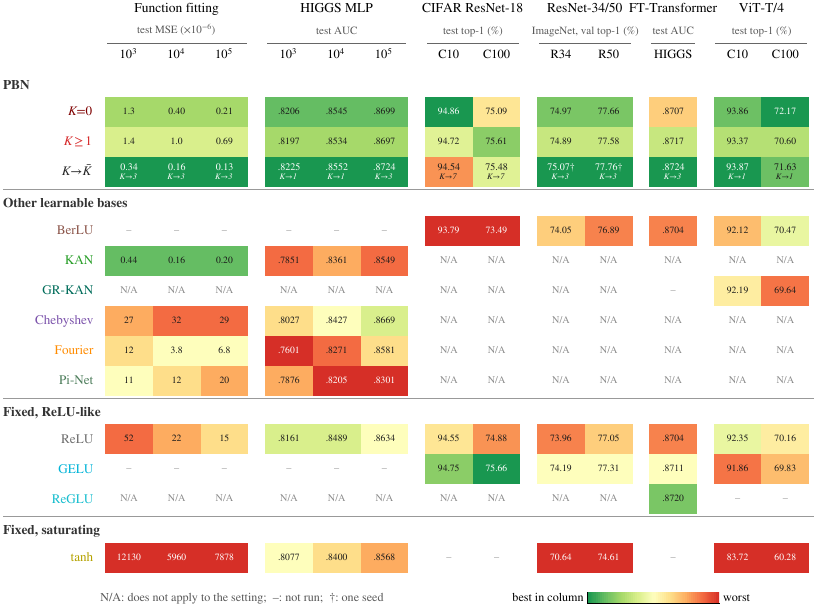}
  \caption{Every activation on every benchmark column, grouped as in
  \cref{fig:cross-arena}. Each cell is the activation's validation-selected
  configuration with its reported metric; colour gives the position among the
  activations in the column. N/A: the activation does not apply to the setting
  (layer-level networks such as KAN run only in the MLP settings, and \GRKAN{}
  and ReGLU only in the transformers); a dash marks an activation that was not
  run. $\dagger$ marks a single seed. At least one \PBN{} form is first or second in every column.}
  \label{fig:cross-arena-grouped}
\end{figure}

\Cref{fig:cross-arena-grouped} expands \cref{fig:cross-arena} to one row per
activation, each at its own validation-selected configuration. At least one
\PBN{} form is first or second in every column. Taken as single activations, \PBNkb{} is the most accurate in 10 of the 13 columns. \PBNz{} is the most accurate in two more, ResNet-18 CIFAR-10 (94.86, against 94.75 for GELU) and ViT CIFAR-100 (72.17). A \PBN{} form is therefore the most accurate activation in 12 of the 13 columns. GELU is the most accurate in the remaining one, ResNet-18 CIFAR-100 (75.66, against 75.61 for \PBNk{}). In function fitting, \PBNz{} is behind KAN at every tier, and its
error falls from 3.0 times KAN's at $10^3$ parameters to 1.07 times at $10^5$.
The error of \PBNkb{} is $0.34$, $0.16$ and $0.13\times10^{-6}$, against $0.44$, $0.16$ and $0.20$ for KAN. In the FT-Transformer, \PBNkb{} is first (0.8724), ReGLU second (0.8720) and \PBNk{} third (0.8717). Leaving \PBNkb{} aside, \PBNk{} is second in nine
columns, including CIFAR-100 and the FT-Transformer, where GELU and ReGLU are
first. It is third in the other four, so it is never below third. No other
activation that runs in more than one setting achieves this.

Among the other learnable bases, KAN is the most accurate in function
fitting but trails ReLU in the HIGGS MLP at every tier, where it is sixth or
seventh of eight. The Chebyshev, Fourier and Pi-Net units lie between \PBN{} and
ReLU in six of their nine function-fitting cells. In the HIGGS MLP they lie below
ReLU, except Chebyshev at $10^5$. \BerLU{} exceeds ReLU only with ResNet-34
and in the ViT on CIFAR-100, and \GRKAN{} trails ReLU on both ViT datasets. Among the fixed activations, GELU is first on CIFAR-100
and second on CIFAR-10 but below ReLU in the ViT. tanh is last in every column of
function fitting, ImageNet and the ViT, although in the HIGGS MLP it is ahead of
two to four of the four other learnable bases of that setting.

\clearpage
\section{Function fitting}
\label{app:full-regression}
Unless stated otherwise, the figures in this appendix report MSE over the 52 targets that every
activation has at every parameter tier, with seeds 42, 123 and 456. The excluded target has 100 input
dimensions and belongs to group B. \Cref{fig:reg-pertarget} shows all 53 targets. The targets
form four groups: B, the functions of the KAN paper (8 targets without the 100-dimensional one); C, the special
functions (15); D, the Feynman equations (27); and E, the pair $e^{-x^2}\sin 5x$
and $e^{-x/4}\cos x$. Averages over targets are geometric means, because the
errors of different targets differ by orders of magnitude. Every axis of error
is logarithmic.

\FloatBarrier
\subsection{Configurations}
\begin{figure}[htp]
  \centering
  \includegraphics[width=\textwidth]{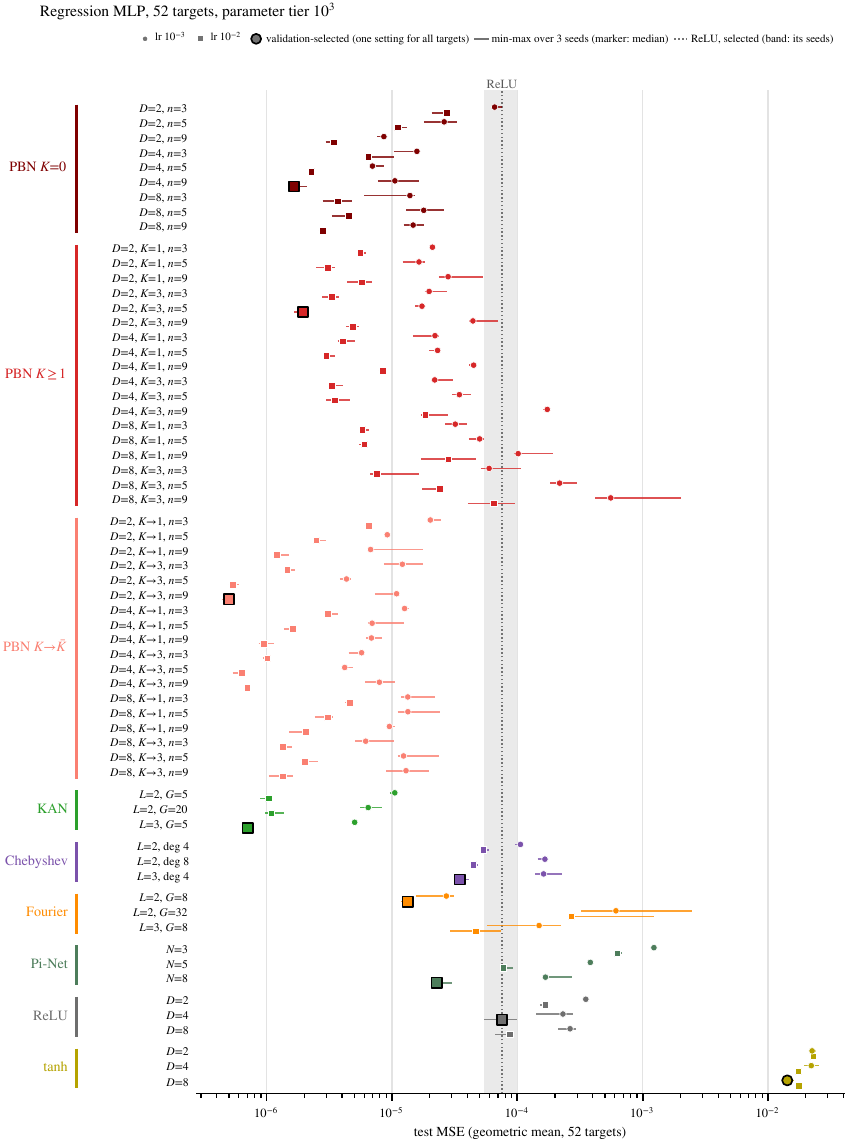}
  \caption{Function fitting at $10^3$ parameters: every configuration applied to
  all 52 targets, test MSE (geometric mean over the targets per seed; marker:
  median of three seeds; bar: their range). Rows are the shapes, grouped by
  activation: depth $D$, knots $K$ (the upper bound $\bar{K}$ for \PBNkb{}) and degree $n$ for the scaffold networks,
  layers $L$ and grid $G$ for KAN and Fourier, layers and degree for Chebyshev,
  and degree $N$ for Pi-Net. Circles are learning rate $10^{-3}$ and squares
  $10^{-2}$. The ringed marker is the configuration selected on validation for
  all targets together. The dotted line and the grey band are ReLU's selected
  configuration and its seed range. The \PBNz{} and \PBNk{} grids and KAN's lie almost entirely at lower error than ReLU's selected configuration, while the Chebyshev, Fourier and Pi-Net grids straddle it.}
  \label{fig:reg-configs-1e3}
\end{figure}

\begin{figure}[htp]
  \centering
  \includegraphics[width=\textwidth]{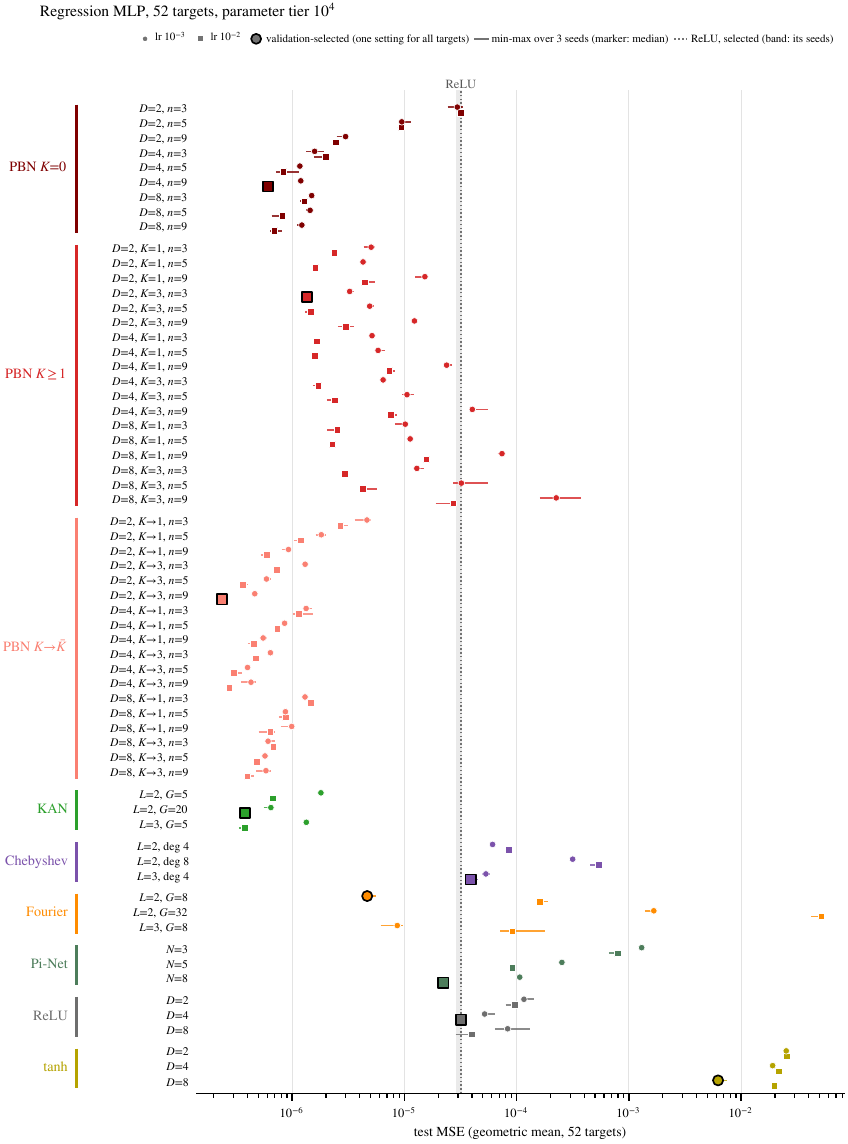}
  \caption{As \cref{fig:reg-configs-1e3}, at $10^4$ parameters. As at $10^3$, the \PBN{} and KAN grids lie almost entirely at lower error than ReLU's selected configuration.}
  \label{fig:reg-configs-1e4}
\end{figure}

\begin{figure}[htp]
  \centering
  \includegraphics[width=\textwidth]{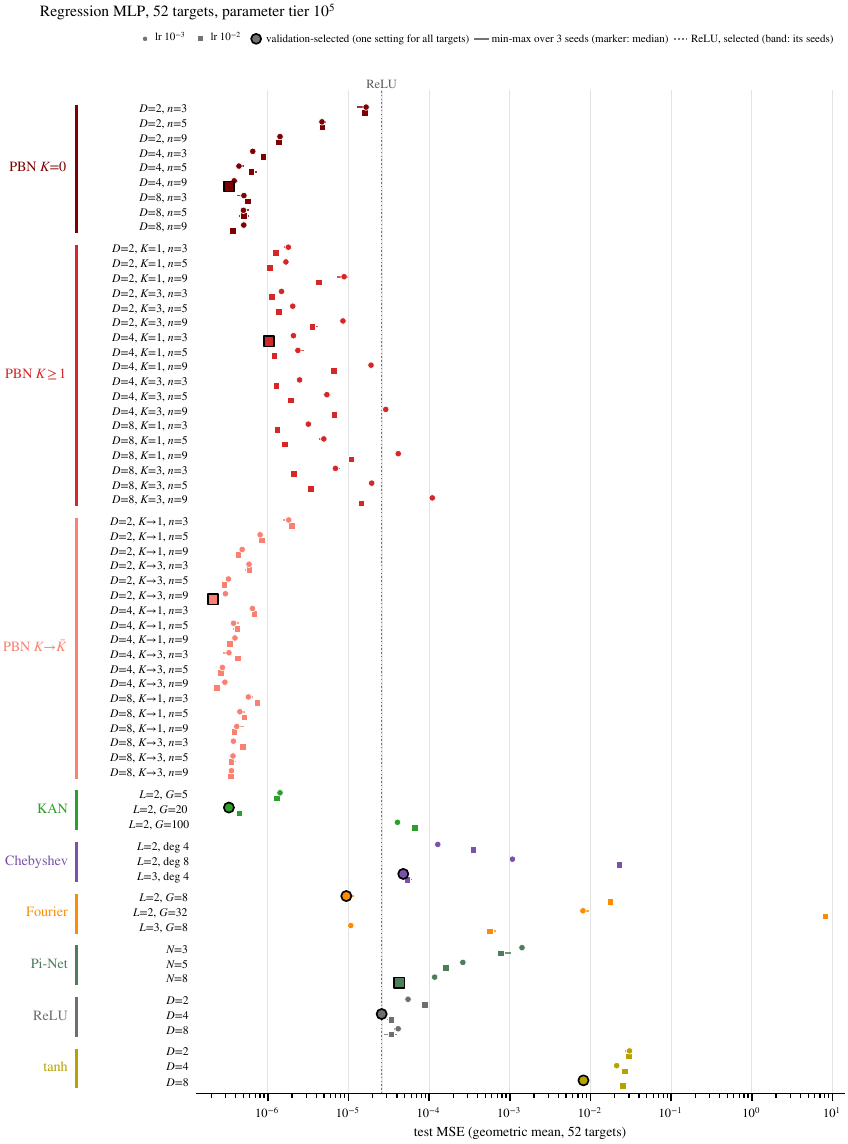}
  \caption{As \cref{fig:reg-configs-1e3}, at $10^5$ parameters. The \PBN{} grids still lie almost entirely at lower error than ReLU's selected configuration, and four of the six KAN configurations do; every Chebyshev and Pi-Net configuration and four of the six Fourier configurations are less accurate than it.}
  \label{fig:reg-configs-1e5}
\end{figure}

\Cref{fig:reg-configs-1e3,fig:reg-configs-1e4,fig:reg-configs-1e5} apply every
configuration to the 52 common targets at once and show its test MSE. All 18 \PBNz{}
configurations are more accurate than ReLU's selected configuration at $10^3$
and $10^5$, and 17 at $10^4$. So are 32, 32 and 33 of the 36 \PBNk{}
configurations, and six, six and four of the six KAN configurations. The
Chebyshev, Fourier and Pi-Net grids straddle ReLU's selected configuration at
$10^3$. At $10^4$ and $10^5$, at most two of their configurations are more
accurate than it, and none of Chebyshev's.

The selected \PBNz{} configuration improves with the tier, from $1.7$ to $0.61$
and $0.33\times10^{-6}$, and it is level with the selected KAN configuration at
$10^5$. The selected \PBNk{} configuration improves from $2.0$ to $1.4$ and
$1.0\times10^{-6}$. The selected Chebyshev and Pi-Net configurations, in
contrast, are least accurate at $10^5$. The \PBNk{} grid is the more sensitive
to its shape. Its configurations span 2.0 to 2.5 orders of magnitude of error,
against 1.6 to 1.7 for \PBNz{}. The three or four \PBNk{} configurations that
are less accurate than ReLU's selected one all use learning rate $10^{-3}$ with
degree 5 or 9 at depth 4 or 8. Learning rate $10^{-2}$ is the better one for
every \PBNk{} shape at every tier, by a median factor of 7.2 at $10^3$ and 2.4 at
$10^5$. For \PBNz{} it is better for all nine shapes at $10^3$ but for only four
of nine at $10^5$.

\begin{figure}[htp]
  \centering
  \includegraphics[width=\textwidth]{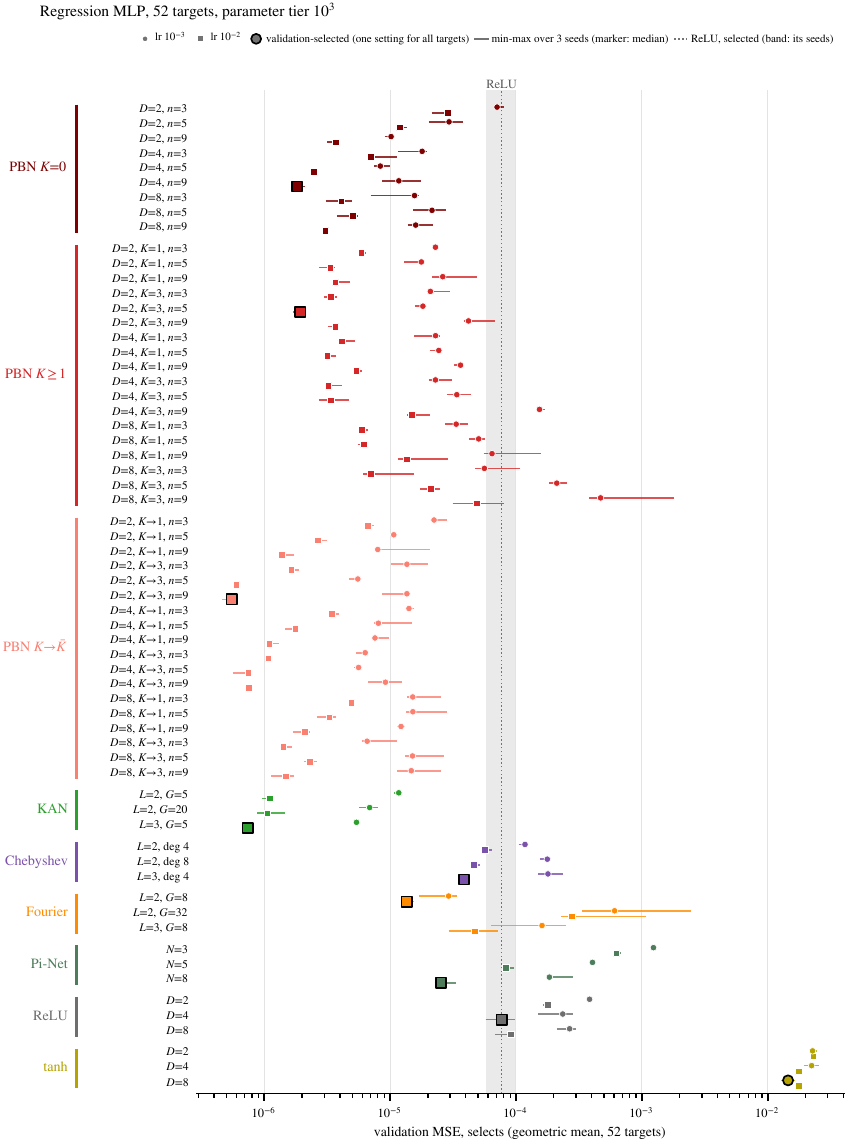}
  \caption{As \cref{fig:reg-configs-1e3}, on the validation MSE that selects
  the configurations. Validation orders the configurations as test does (Spearman correlation of 0.99 or more at every tier).}
  \label{fig:reg-configs-val-1e3}
\end{figure}

\begin{figure}[htp]
  \centering
  \includegraphics[width=\textwidth]{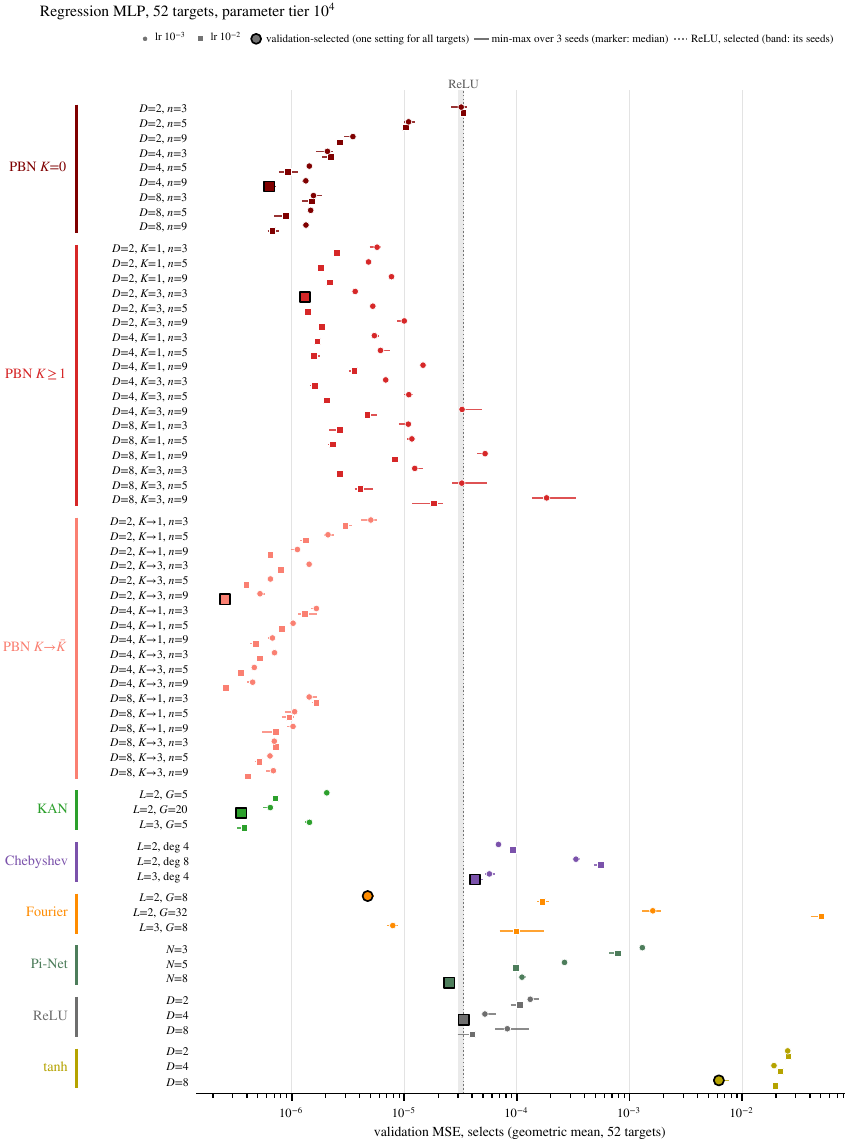}
  \caption{As \cref{fig:reg-configs-val-1e3}, at $10^4$ parameters. Validation and test agree as closely as at $10^3$.}
  \label{fig:reg-configs-val-1e4}
\end{figure}

\begin{figure}[htp]
  \centering
  \includegraphics[width=\textwidth]{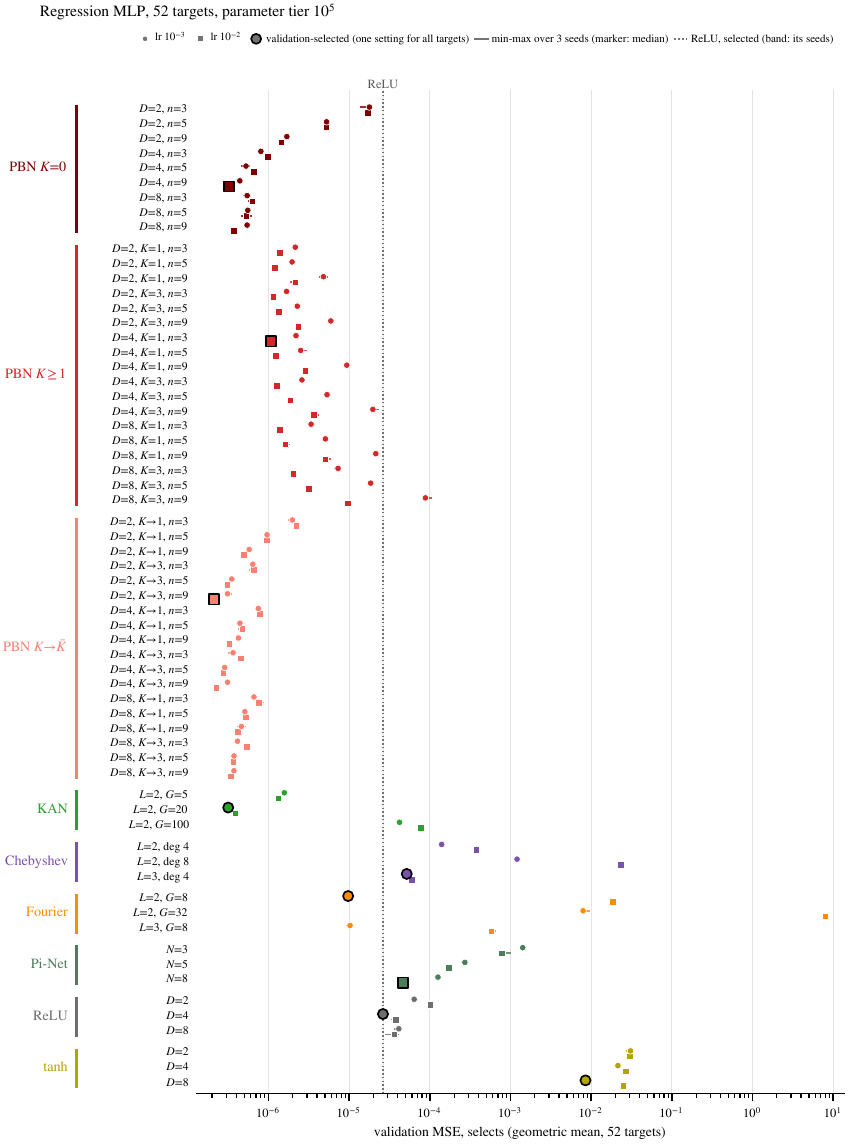}
  \caption{As \cref{fig:reg-configs-val-1e3}, at $10^5$ parameters. Validation and test agree as closely as at $10^3$.}
  \label{fig:reg-configs-val-1e5}
\end{figure}

\Cref{fig:reg-configs-val-1e3,fig:reg-configs-val-1e4,fig:reg-configs-val-1e5}
show the validation MSE that selects the configurations. For 23 of the 24 pairs
of activation and tier, the configuration selected on validation is also the
best on test. In the exception, KAN at $10^4$, the two differ by 0.3\% in test
MSE. Only the degree-9 \PBNk{} configurations are systematically less accurate
on test than on validation, with a validation MSE of 0.43 to 0.95 times the test
MSE, against 0.85 to 1.31 for every other configuration. None of them is
selected.


\FloatBarrier
\subsection{Target groups and shapes}
\begin{figure}[htp]
  \centering
  \includegraphics[width=\textwidth]{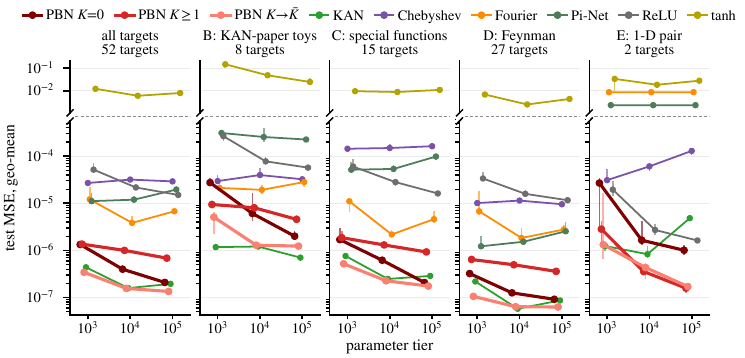}
  \caption{Test MSE against the parameter tier, over all 52 targets and per
  target group. On each target every activation uses its configuration with the
  lowest validation error. A point is the geometric mean over the group's
  targets, computed per seed, then the median of the three seeds, and the bars
  give the range over seeds. \PBNz{} and \PBNk{} reduce ReLU's error about 40-fold at $10^3$ parameters. KAN is more accurate than both at the two smaller tiers, and at $10^5$ \PBNz{} matches it. Over all targets, \PBNkb{} reaches $0.34$, $0.16$ and $0.13\times10^{-6}$ at the three tiers, against $0.44$, $0.16$ and $0.20$ for KAN.}
  \label{fig:reg-scaling}
\end{figure}

When every activation may choose its configuration per target
(\cref{fig:reg-scaling}), \PBNz{} and \PBNk{} reduce the MSE of the ReLU network
about 40-fold at $10^3$ parameters. At $10^5$, the reduction is 72-fold for
\PBNz{} and 22-fold for \PBNk{}. Apart from \PBNkb{}, KAN has the lowest error at $10^3$ and $10^4$,
3.0 and 2.5 times below \PBNz{}. At $10^5$, \PBNz{} matches it ($0.21$ against
$0.20\times10^{-6}$). The error of \PBNz{} falls with every tier in every group,
while that of KAN rises from $10^4$ to $10^5$, overall and in groups C, D and E.
Over all targets, \PBNk{} trails \PBNz{} by a factor of 2.5 and 3.3 at the two
larger tiers. Over the same targets, \PBNkb{} reaches $0.34$, $0.16$ and $0.13\times10^{-6}$, against $0.44$, $0.16$ and $0.20$ for KAN and $52$, $22$ and $15$ for ReLU. In group E, however, \PBNk{} has the lowest error of all activations except \PBNkb{} at
$10^4$ and $10^5$. \PBN{} is weakest in group B, where KAN's error is 2.8 to 8.0
times below that of the better of \PBNz{} and \PBNk{}, and in group E at $10^3$, where
\PBNz{} is less accurate than ReLU.

\begin{figure}[htp]
  \centering
  \includegraphics[width=0.9\textwidth]{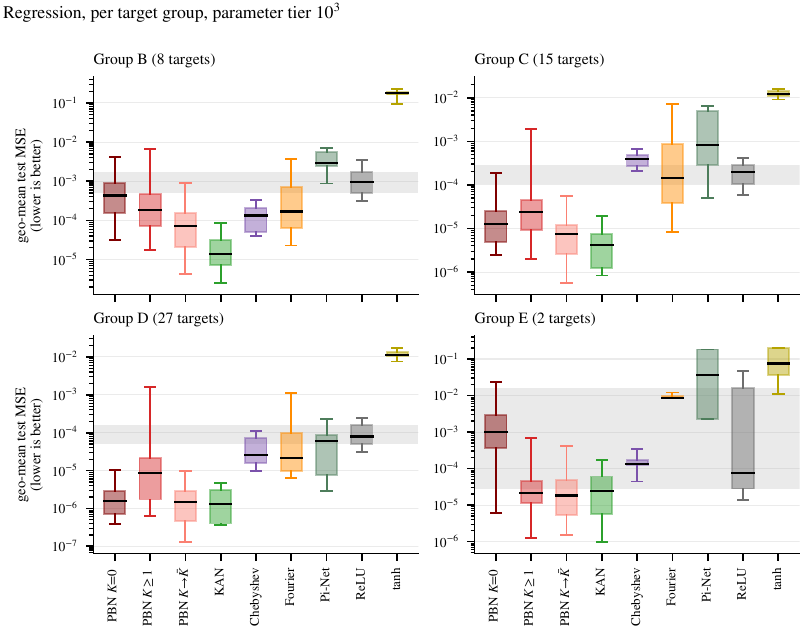}
  \caption{As the top row of \cref{fig:mlp-box}, per target group, at $10^3$
  parameters. Without \PBNkb{}, KAN has the lowest median in groups B, C and D, and \PBNk{} on the one-dimensional targets of group E.}
  \label{fig:reg-box-groups-1e3}
\end{figure}

\begin{figure}[htp]
  \centering
  \includegraphics[width=0.9\textwidth]{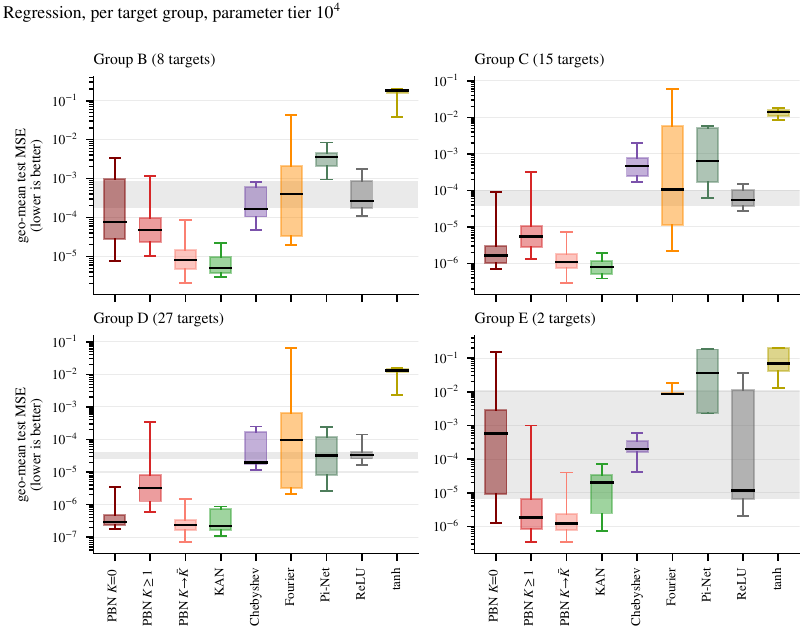}
  \caption{As \cref{fig:reg-box-groups-1e3}, at $10^4$ parameters. Without \PBNkb{}, the leaders are those of $10^3$. They are KAN in groups B, C and D, and \PBNk{} in group E.}
  \label{fig:reg-box-groups-1e4}
\end{figure}

\begin{figure}[htp]
  \centering
  \includegraphics[width=0.9\textwidth]{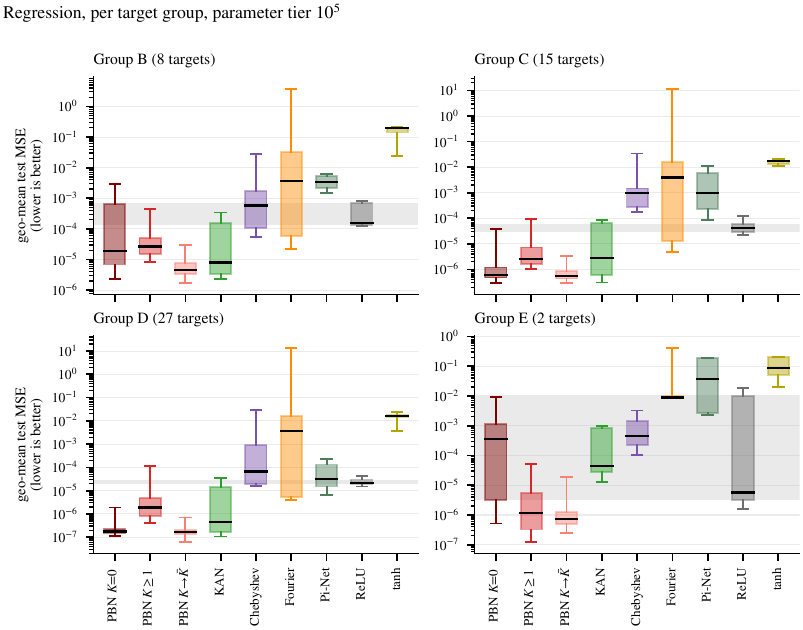}
  \caption{As \cref{fig:reg-box-groups-1e3}, at $10^5$ parameters. Without \PBNkb{}, \PBNz{} now has the lowest median in groups C and D, \PBNk{} in group E and KAN in group B.}
  \label{fig:reg-box-groups-1e5}
\end{figure}

\Cref{fig:reg-box-groups-1e3,fig:reg-box-groups-1e4,fig:reg-box-groups-1e5} pool
every configuration and seed. Without \PBNkb{}, KAN has the lowest median in groups B, C and D at
$10^3$ and $10^4$, with \PBNz{} second in C and D. Without it, \PBNk{} has the lowest median
in group E at every tier. At $10^5$, \PBNz{} has the lowest median in groups C and
D, and KAN keeps group B. In group B at $10^3$, even Chebyshev and Fourier have
lower medians than \PBNz{} and \PBNk{}. In group E, the runs of \PBNz{} span 3.6 to
5.1 orders of magnitude, and its median lies above ReLU's at every tier. On these
two targets, at least half of its runs are therefore less accurate than ReLU's
median run.

\begin{figure}[htp]
  \centering
  \includegraphics[width=0.88\textwidth]{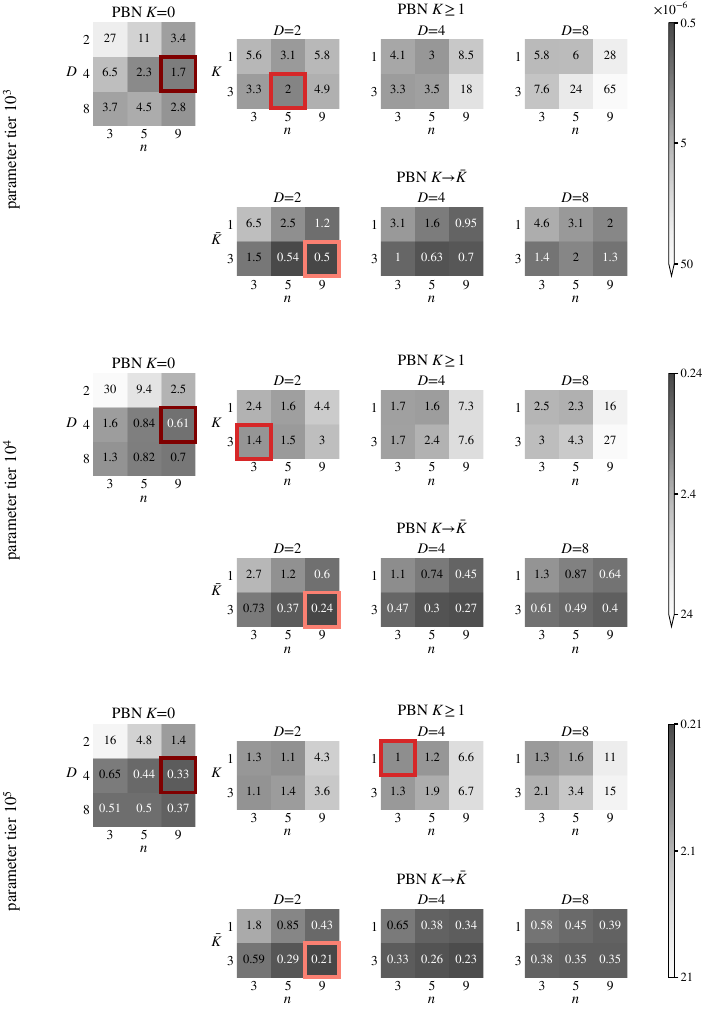}
  \caption{Test MSE ($\times10^{-6}$) for each depth $D$ and degree $n$
  (\PBNz{}) and for each number of knots $K$ and degree $n$ at each depth
  (\PBNk{}), at the learning rate that validation selects for the cell. The
  panels of \PBNkb{} have $\bar{K}$ on the axis of knots. The
  outlined cell is the configuration selected for all targets together. Within \PBNz{}, depth 4 and degree 9 give the lowest error at every tier. Within \PBNk{}, degree 3 or 5 with one or three knots at depth 2 or 4 is best.}
  \label{fig:reg-heatmaps}
\end{figure}

\Cref{fig:reg-heatmaps} shows that \PBNz{} and \PBNk{} respond to the degree in
opposite ways. Within \PBNz{}, degree 9 is the best degree at every depth and
tier, and depth 4 with degree 9 gives the lowest error at every tier. Depth 2
with degree 3 has 17 to 49 times that error, while every cell at depths 4 and 8
lies within a factor of 3.9 of it. Within \PBNk{}, degree 9 is the worst degree
for every depth, number of knots and tier. Degree 3 or 5 with one or three knots
at depth 2 or 4 is best, and degree 9 with three knots at depth 8 is the weakest
shape. Three knots beat one in eight of the nine cells at depth 2, but one knot
is better in eight of nine at depth 4 and in all nine at depth 8.


\FloatBarrier
\subsection{Individual targets}
\begin{figure}[htp]
  \centering
  \includegraphics[width=\textwidth]{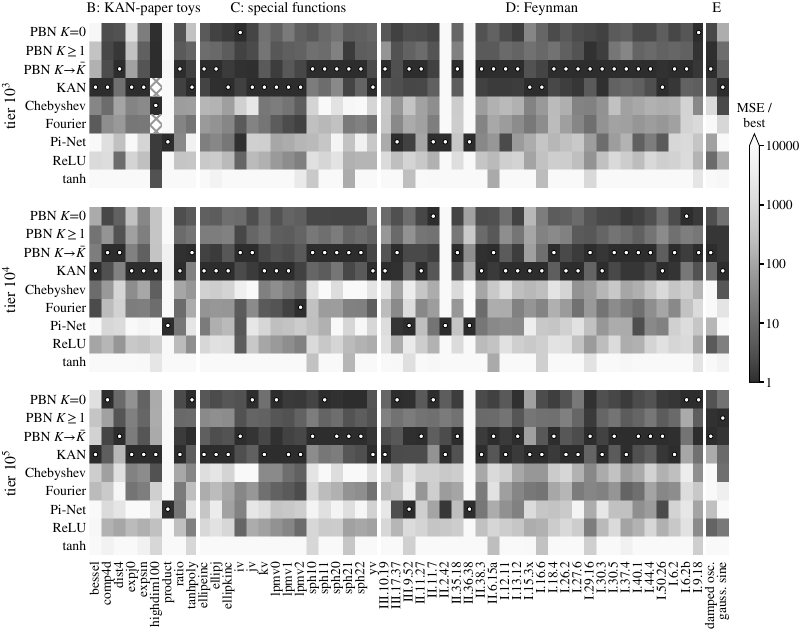}
  \caption{Every target. Each cell is an activation's MSE divided by the MSE of
  the best activation on that target and tier (dark: close to the best); a dot
  marks the best. Hatched: no configuration fits that tier. The figure shows all 53 targets, including the 100-dimensional target of group B. The counts that follow are over the 52 common targets. At $10^3$, $10^4$ and $10^5$, the most accurate activation is \PBNkb{} on 29, 22 and 17, KAN on 16, 23 and 22, and \PBNz{} on 2, 2 and 9. On the 100-dimensional target, Chebyshev is the most accurate at $10^3$ and KAN at $10^4$ and $10^5$.}
  \label{fig:reg-pertarget}
\end{figure}

\begin{figure}[htp]
  \centering
  \includegraphics[width=0.95\textwidth]{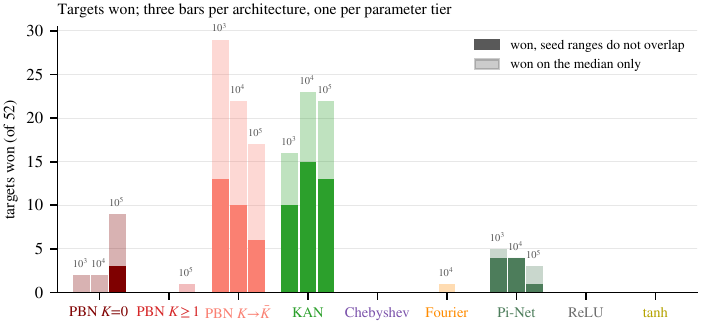}
  \caption{Targets on which each activation has the lowest median MSE. The
  solid part counts the targets where even its worst seed is better than the
  best seed of the runner-up. Of the 52 targets at $10^3$, $10^4$ and $10^5$, \PBNkb{} wins 29, 22 and 17, KAN 16, 23 and 22, \PBNz{} 2, 2 and 9, \PBNk{} 0, 0 and 1, and Pi-Net 5, 4 and 3. Fourier wins one target at $10^4$.}
  \label{fig:reg-wins}
\end{figure}

\PBNkb{} is the most accurate activation on 29, 22 and 17 of the 52 targets at
the three tiers, KAN on 16, 23 and 22, \PBNz{} on 2, 2 and 9 and Pi-Net on 5, 4
and 3 (\cref{fig:reg-pertarget,fig:reg-wins}).
\PBNkb{} is also rarely far from the best. The median over targets of its
error relative to the best activation is 1.0, 1.5 and 1.3 at the three tiers.
At $10^5$, it is within a factor of 10 of the best on more targets than KAN (46
against 42). \PBNkb{} and \PBNk{} are more accurate than ReLU on all 52 targets
at every tier, and \PBNz{} on 49, 50 and 52. At the two smaller tiers, the
exceptions for \PBNz{} are $J_0(20x)$, $\exp(J_0(20x)+y^2)$, $e^{-x^2}\sin 5x$
and $I_\nu(x)$.

The wins of \PBNz{} grow with the tier (2, 2 and 9). Almost all of them are among the special
functions and the Feynman equations. Those of \PBNkb{} are most numerous at
$10^3$, where 19 of its 29 are Feynman equations. They fall to 17 at $10^5$. At
$10^5$, on 6 of its 17 targets, even its worst seed is more accurate than the
best seed of the runner-up. At $10^3$ this holds on 13 of 29. \PBNkb{} wins
$e^{-x/4}\cos x$ at every tier. It also wins
$\sqrt{(x_1-x_2)^2+(x_3-x_4)^2}$ of group B, which is not differentiable where
$x_1=x_2$ and $x_3=x_4$. \PBNk{} is the most accurate on none of the targets at
$10^3$ and $10^4$. It is the most accurate on one at $10^5$, $e^{-x^2}\sin 5x$, one of the two targets
of group E.

\begin{figure}[htp]
  \centering
  \includegraphics[width=0.8\textwidth]{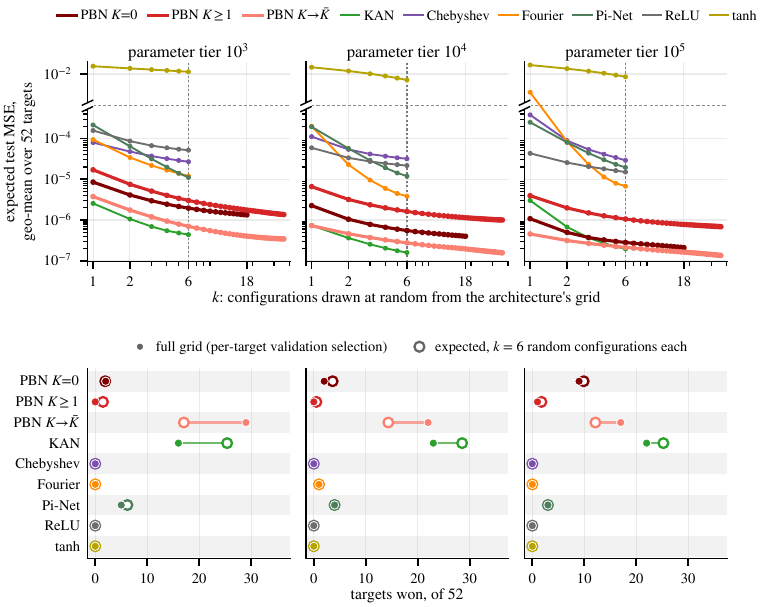}
  \caption{Equal grid sizes. The grids hold 6 to 36 configurations. Top: the
  MSE an activation is expected to reach if it may try only $k$ configurations
  drawn at random from its grid. Bottom: targets on which each activation is the
  most accurate with its full grid (filled) and the expected count when every
  activation has six random configurations (open). With six random configurations, the size of the baselines' grids, KAN wins the most targets at every tier. With the full grids, \PBNkb{} wins the most targets at $10^3$.}
  \label{fig:reg-gridsize}
\end{figure}

When every activation may try only six random configurations, the size of the
baselines' grids, KAN wins 25 to 29 targets, \PBNkb{} 12 to 17, \PBNz{} 2 to 10
and \PBNk{} fewer than 2 (\cref{fig:reg-gridsize}). KAN then wins the most
targets at every tier. With the full grids, KAN wins the most targets at $10^4$ and $10^5$,
and \PBNkb{} at $10^3$. In expected error, a single
random \PBNz{} configuration is 6, 10 and 14 times more accurate than ReLU with
its whole grid. A single \PBNk{} configuration is 3.0 to 3.8 times more accurate than ReLU with its whole grid, and a single
\PBNkb{} configuration 14, 30 and 33 times. With equal numbers of configurations,
KAN has the lowest expected error at $10^3$. At $10^4$ it has the lowest expected error from two
configurations on, and \PBNkb{} is level with it at one. At $10^5$, \PBNkb{} is
ahead of KAN with up to four configurations, level with it at five and behind it at
six.


\FloatBarrier
\subsection{Learning curves, crossings and cost}
\begin{figure}[htp]
  \centering
  \includegraphics[width=0.66\textwidth]{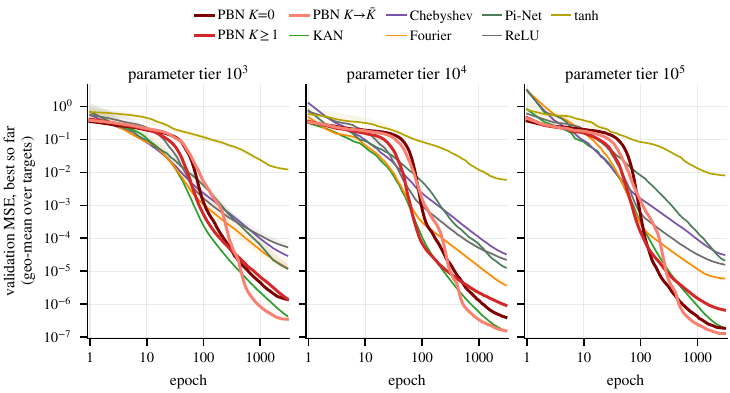}\\[2pt]
  \includegraphics[width=0.66\textwidth]{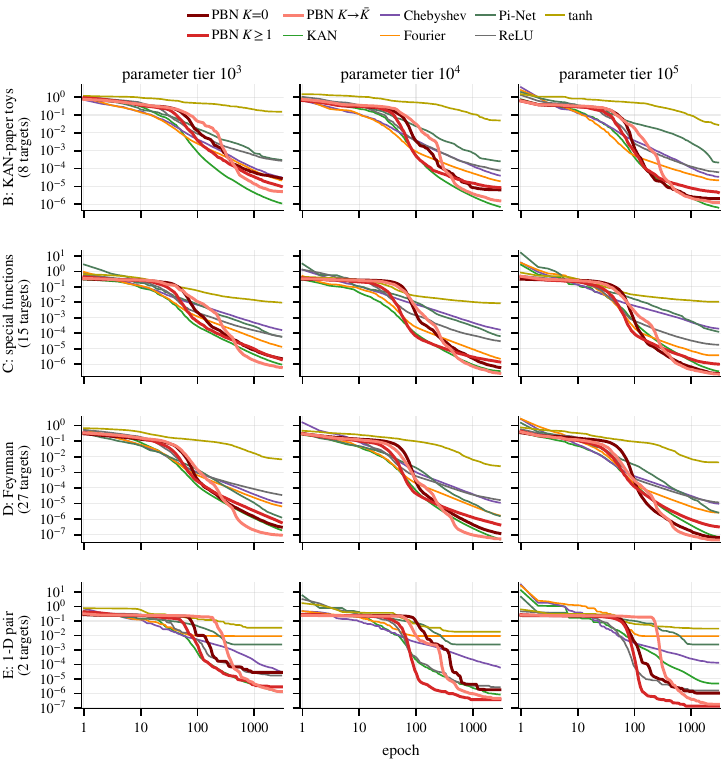}
  \caption{Learning curves: the best validation MSE reached so far against the
  epoch, for each activation's configurations selected per target; the median
  over seeds, over all targets (top) and per target group (bottom). \PBNz{} and \PBNk{} fall below ReLU's final validation error by epoch 286 at every tier. Of the baselines only KAN ends lower, and at $10^5$ \PBNz{} matches it.}
  \label{fig:reg-curves}
\end{figure}

In the learning curves of the configurations selected per target
(\cref{fig:reg-curves}), \PBN{} starts slowly. \PBNz{} stays above ReLU's curve
until about epoch 100, and \PBNk{} until epochs 46 to 66, while KAN is below it
from the start. Between epochs 50 and 100, both curves then fall faster
than those of any baseline. Every curve still falls between epoch
1{,}000 and the cap of 3{,}000 epochs, ReLU's by a factor of about 2, so ReLU's
final error is not a plateau. In group E (bottom), \PBNz{} is the slow case. It
reaches ReLU's final error only at $10^4$ and $10^5$, at epochs 1{,}243 and 743,
against 184 and 137 for \PBNk{}.

\begin{figure}[htp]
  \centering
  \includegraphics[width=\textwidth]{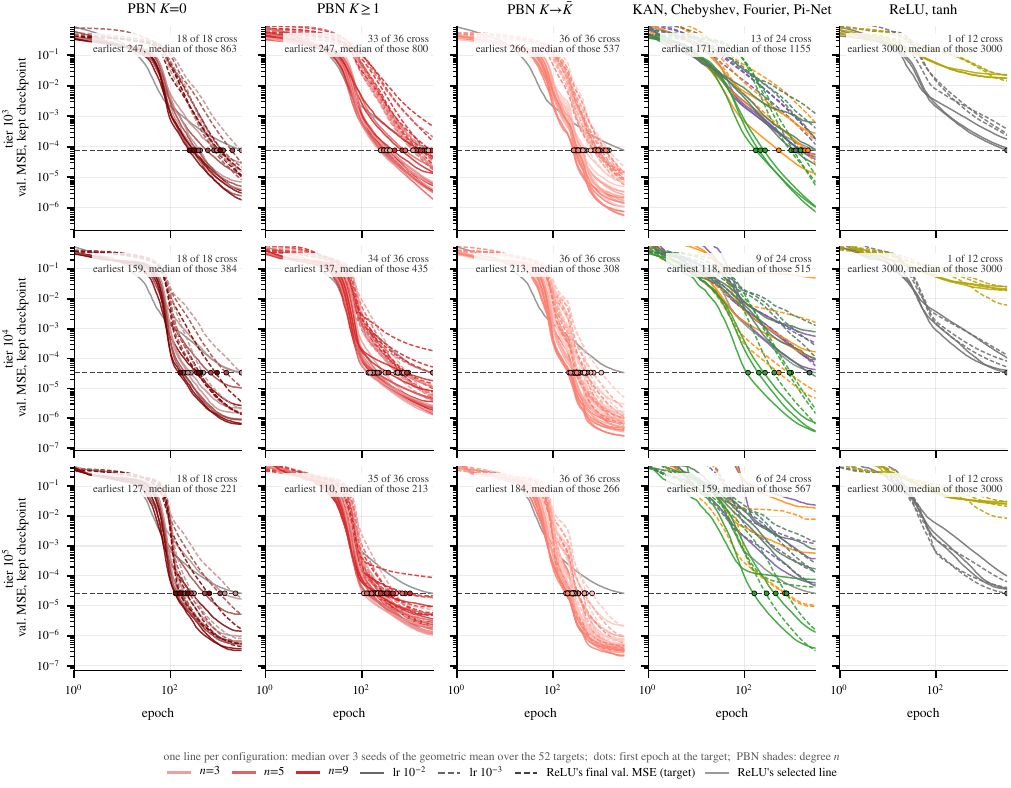}
  \caption{The curves behind the crossings of \cref{fig:crossings}, one row per
  parameter tier: for every configuration, the median over seeds of the
  geometric mean over the targets of the best validation MSE so far (both axes
  logarithmic). \PBN{} lines are shaded by degree. Solid lines are learning rate
  $10^{-2}$ and dashed $10^{-3}$. The dashed black line is the target, the grey
  line ReLU's selected configuration, and the dots mark the crossings. The note
  in each panel counts the configurations that cross. The median \PBN{} configuration falls below ReLU's final value at epochs 537 to 863 at $10^3$ parameters, 308 to 436 at $10^4$ and 213 to 266 at $10^5$.}
  \label{fig:reg-crossing-curves}
\end{figure}

\Cref{fig:reg-crossing-curves} shows the curves of every configuration behind
the crossings of \cref{fig:crossings}. ReLU's selected configuration reaches its
own final value only at the cap. Every \PBNz{} configuration, 33 to 35 of the
36 \PBNk{} configurations and all 36 \PBNkb{} configurations cross, against six, six and four of the six KAN
configurations and at most three of any other activation. Among the
configurations that cross, the median \PBN{} crossing is at epochs 537 to 863 at
$10^3$ parameters, 308 to 436 at $10^4$ and 213 to 266 at $10^5$. The \PBN{}
configurations selected for all targets together cross at epochs 137 to 308,
against 118 to 286 for KAN's. The learning rate explains much of the spread.
With $10^{-2}$ every \PBN{} configuration crosses, and the \PBNk{} configurations
that never cross all use $10^{-3}$ with degree 5 or 9 at depth 4 or 8.

\begin{figure}[htp]
  \centering
  \includegraphics[width=0.8\textwidth]{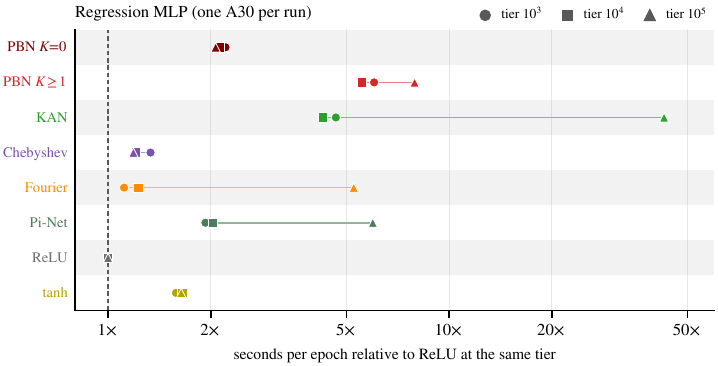}
  \caption{Time per training epoch (one full-batch step on 3{,}000 points)
  relative to ReLU's at the same tier, for each activation's selected
  configuration, with each run alone on one NVIDIA A30; the median over three
  targets and two seeds. The markers are the three parameter tiers, and the
  dashed line is ReLU. \PBNz{} costs about twice as much as ReLU per epoch, \PBNk{} 5.6 to 7.9 times and KAN 4.3 to 43 times, the most at $10^5$.}
  \label{fig:reg-time}
\end{figure}

Per epoch (\cref{fig:reg-time}), \PBNz{} costs about twice as much as ReLU,
\PBNk{} 5.6 to 7.9 times as much and KAN 4.3 to 43 times, the most at $10^5$
parameters. Combined with the crossings, \PBNz{} reaches ReLU's final error in
less than ReLU's training time at every tier: 0.64, 0.27 and 0.15 of it at its
median crossing. \PBNk{} does so only at $10^4$ and $10^5$ (1.6, 0.81 and 0.56),
and KAN only at $10^3$ and $10^4$ (0.92, 0.48 and 5.2).


\FloatBarrier
\subsection{Fitted functions}
\begin{figure}[htp]
  \centering
  \includegraphics[width=0.8\textwidth]{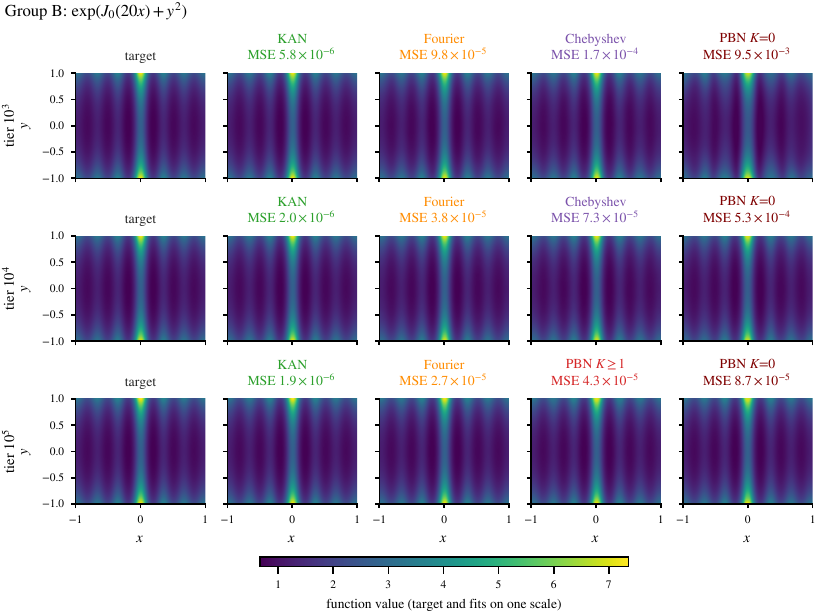}
  \caption{Fits of $\exp(J_0(20x)+y^2)$ (group B). Each row is a parameter
  tier. The first panel is the target; the others are the functions fitted by
  three of the most accurate activations and by \PBNz{}, on the target's colour
  scale, with the test MSE of each fit above it. KAN is the most accurate at every tier. By eye, every fit is indistinguishable from the target.}
  \label{fig:reg-fits-expj0}
\end{figure}

\begin{figure}[htp]
  \centering
  \includegraphics[width=0.8\textwidth]{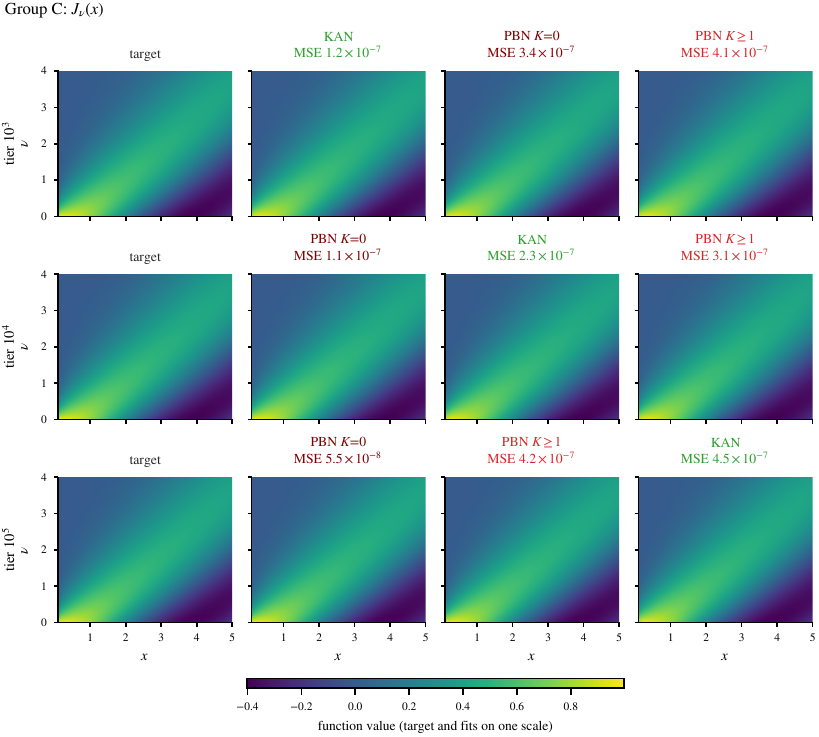}
  \caption{Fits of the Bessel function $J_\nu(x)$ of order $\nu$ (group C). Layout as in \cref{fig:reg-fits-expj0}. \PBNz{} is among the three most accurate at every tier and the most accurate at $10^5$.}
  \label{fig:reg-fits-jv}
\end{figure}

\begin{figure}[htp]
  \centering
  \includegraphics[width=0.76\textwidth]{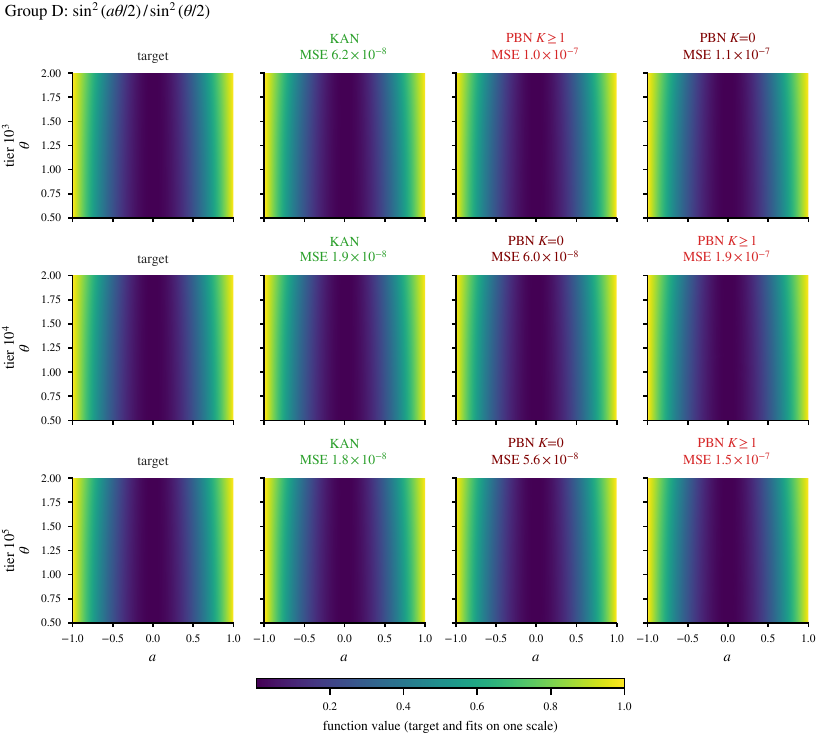}
  \caption{Fits of Feynman equation I.30.3, $\sin^2(a\theta/2)/\sin^2(\theta/2)$ (group D). Layout as in \cref{fig:reg-fits-expj0}. KAN is the most accurate of the activations shown at every tier, and \PBNz{} is among the three most accurate of them.}
  \label{fig:reg-fits-feynman}
\end{figure}

\begin{figure}[htp]
  \centering
  \includegraphics[width=0.76\textwidth]{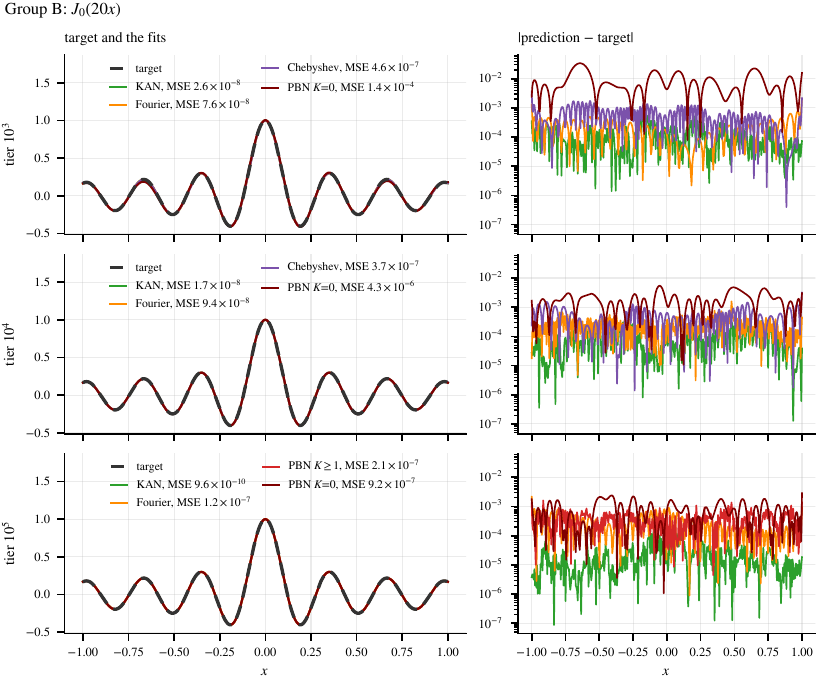}
  \caption{Fits of $J_0(20x)$ (group B). Each row is a parameter tier. Left: the
  target (dashed) and the fits of three of the most accurate activations
  and of \PBNz{}, with the test MSE of each fit. Right: the absolute error of each fit
  along $x$. KAN is the most accurate at every tier. The error curves show where the fits differ.}
  \label{fig:reg-fits-bessel}
\end{figure}

\begin{figure}[htp]
  \centering
  \includegraphics[width=0.76\textwidth]{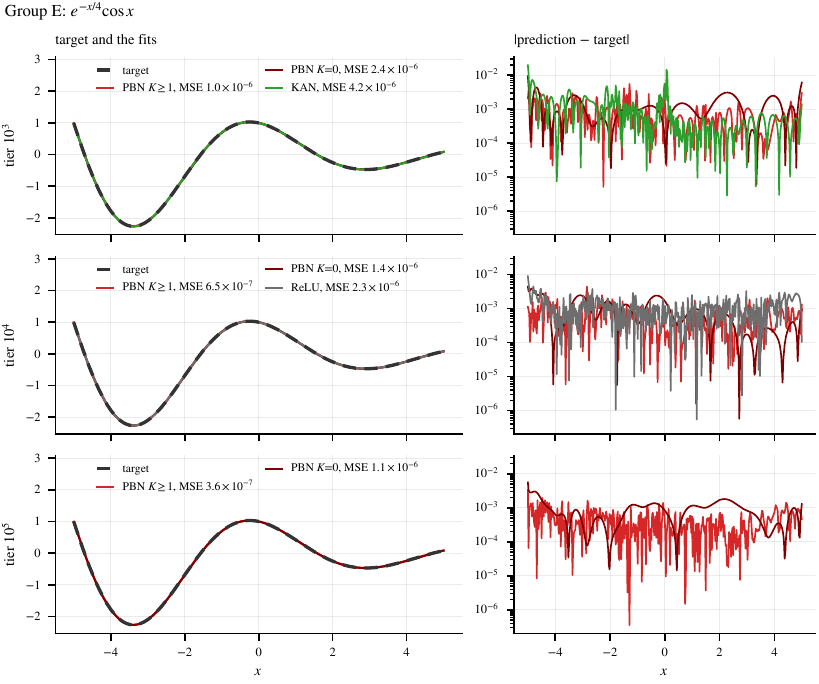}
  \caption{Fits of $e^{-x/4}\cos x$ (group E). Layout as in \cref{fig:reg-fits-bessel}. \PBNk{} is the most accurate of the activations shown at every tier, and \PBNz{} is among the three most accurate of them. At $10^5$ the panel shows \PBNz{} and \PBNk{}, which are among the three most accurate activations there.}
  \label{fig:reg-fits-damped}
\end{figure}

\Cref{fig:reg-fits-expj0,fig:reg-fits-jv,fig:reg-fits-feynman,fig:reg-fits-bessel,fig:reg-fits-damped}
show the fitted functions on five targets: one two-dimensional target from each
of groups B, C and D, and the one-dimensional targets $J_0(20x)$ (group B) and
$e^{-x/4}\cos x$ (group E). At each tier they show the three activations other than \PBNkb{} with
the lowest median test MSE on that target, and \PBNz{} when it is not among them.
Each is drawn at the configuration that validation selects, with the seed whose
test MSE is the median of its three. These models were trained again to record
the fitted functions. Their test MSE equals the recorded one, except for KAN,
whose training on the GPU does not repeat exactly. At these errors, every fit is
indistinguishable from its target by eye. The differences appear in the MSE and,
for the one-dimensional targets, in the error curves.

On $\exp(J_0(20x)+y^2)$ (\cref{fig:reg-fits-expj0}), KAN is the most accurate at
every tier, by more than an order of magnitude over the runner-up, and \PBNz{} is
not among the first three at any tier. On Feynman equation I.30.3
(\cref{fig:reg-fits-feynman}), KAN and the two \PBN{} forms are the three most
accurate of the activations shown at every tier, with KAN ahead of \PBNz{} by a factor of 1.7 to 3.1. On
$J_\nu(x)$ (\cref{fig:reg-fits-jv}) the same three lead among the activations shown, and at $10^5$ \PBNz{}
is the most accurate. On $J_0(20x)$ (\cref{fig:reg-fits-bessel}), KAN and Fourier
are the two most accurate at every tier. The error of \PBNz{} there is a smooth
residual that oscillates along the whole interval, and it is the largest of the
plotted fits. On $e^{-x/4}\cos x$ (\cref{fig:reg-fits-damped}) the order
reverses. \PBNk{} is the most accurate of the activations shown at every tier, and \PBNz{} is 2.2 to 3.0
times behind it. Here too the error of \PBNz{} is a smooth oscillating residual,
while that of \PBNk{} is irregular and mostly smaller.


\FloatBarrier
\subsection{Learned activations}
\begin{figure}[htp]
  \centering
  \includegraphics[width=\textwidth]{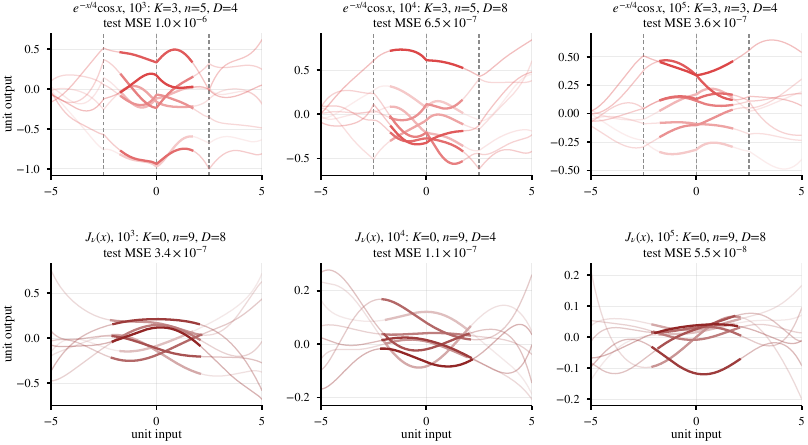}
  \caption{Learned \PBN{} activations on two targets where a \PBN{} form is the most accurate activation: $e^{-x/4}\cos x$ with $K=3$ (top) and $J_\nu(x)$ with $K=0$ (bottom), at the three parameter tiers. Eight units of the first hidden layer, each solid over the central 98\% of its inputs and faint elsewhere; dashed lines are the knots. The models are the fit-gallery models of \cref{fig:reg-fits-damped,fig:reg-fits-jv}. On $e^{-x/4}\cos x$ several units have a corner at the knot at the origin. On $J_\nu(x)$ the units stay smooth and differ in curvature and asymmetry.}
  \label{fig:reg-learned-act}
\end{figure}

\begin{figure}[htp]
  \centering
  \includegraphics[width=\textwidth]{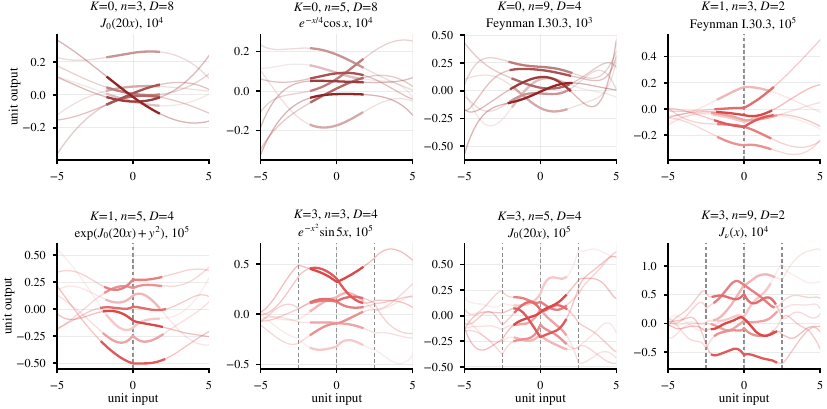}
  \caption{Learned \PBN{} activations for $K=0,1,3$ and degrees $n=3,5,9$ on six targets, drawn as in \cref{fig:reg-learned-act}. Higher degrees give more structure within a piece, and the outer knots of $K=3$, at $\pm2.5$, receive few inputs.}
  \label{fig:pbn-act-gallery}
\end{figure}

\Cref{fig:reg-learned-act,fig:pbn-act-gallery} show what trained \PBN{} units
compute. Each panel draws eight units of the first hidden layer of a
fit-gallery model from their coefficients, solid over the central 98\% of their
inputs. On $e^{-x/4}\cos x$, where \PBNk{} is the most accurate activation at
every tier (\cref{fig:reg-learned-act}, top), several units have a corner at the
knot at the origin. A single polynomial cannot produce such a corner. On the
Bessel function $J_\nu(x)$, where \PBNz{} is the most accurate activation at
$10^5$ (bottom), the units stay smooth and differ in curvature and asymmetry.
None of the plotted units resembles a standard fixed activation. Across degrees
and numbers of knots (\cref{fig:pbn-act-gallery}), higher degrees give more
structure within a piece. With $n=3$ the units are close to linear or gently
curved within each piece, while with $n=9$ several bend more than once. Batch
normalisation keeps the inputs of the first layer within about $[-2,2]$, so the
outer knots of $K=3$, at $\pm2.5$, receive few inputs. Such a unit works mainly
with its two central pieces.


\clearpage
\section{Tabular classification}
\label{app:full-tabular}
Every figure in this appendix reports the AUC of the MLPs on HIGGS (higher is
better) at the three parameter tiers, with seeds 42, 123 and 456.
\Cref{app:setup-tabular} describes the setup.

\FloatBarrier
\subsection{Configurations}
\begin{figure}[htp]
  \centering
  \includegraphics[width=\textwidth]{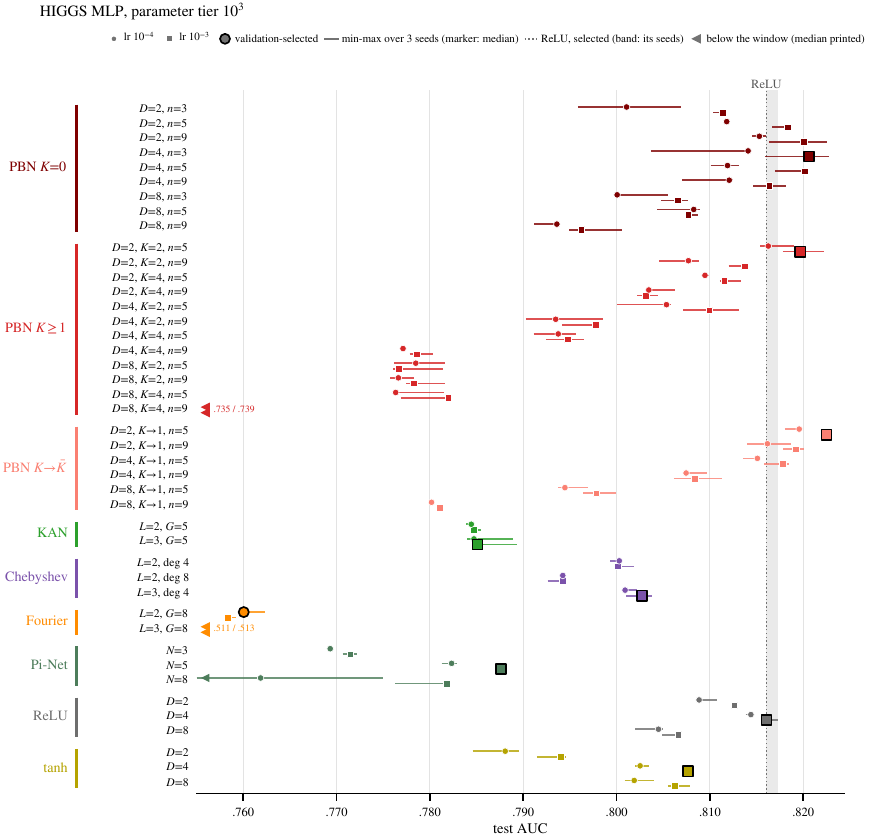}
  \caption{HIGGS at $10^3$ parameters: test AUC of every configuration (marker: median of three seeds; bar: their range). Rows are the shapes, grouped by activation as in \cref{fig:reg-configs-1e3}. Circles are learning rate $10^{-4}$ and squares $10^{-3}$. The ringed marker is the validation-selected configuration, and the dotted line and the grey band are ReLU's selected configuration and its seed range. Configurations whose AUC lies below the axis are marked at its left edge with their median. Five \PBNz{} and two \PBNk{} configurations exceed ReLU's selected configuration and the best is a \PBNkb{} configuration. The depth-8 \PBNk{} configurations reach only 0.74 to 0.78.}
  \label{fig:tab-configs-1e3}
\end{figure}

\begin{figure}[htp]
  \centering
  \includegraphics[width=\textwidth]{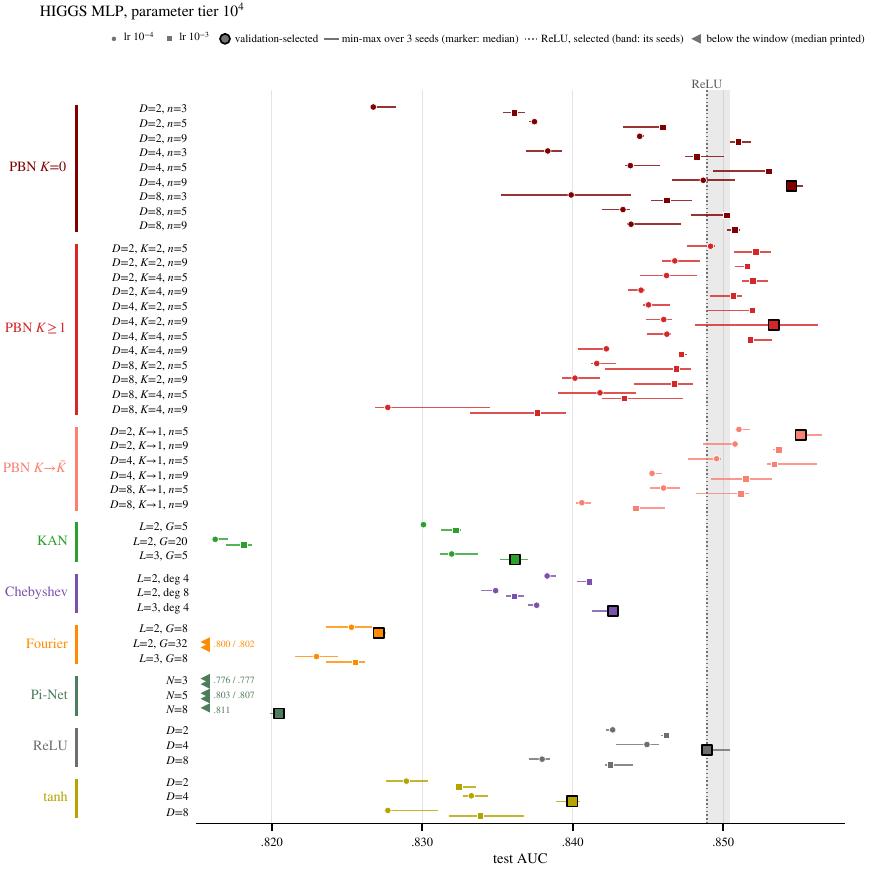}
  \caption{As \cref{fig:tab-configs-1e3}, at $10^4$ parameters. Five \PBNz{} and eight \PBNk{} configurations exceed ReLU's selected configuration, and the best is a \PBNkb{} configuration.}
  \label{fig:tab-configs-1e4}
\end{figure}

\begin{figure}[htp]
  \centering
  \includegraphics[width=\textwidth]{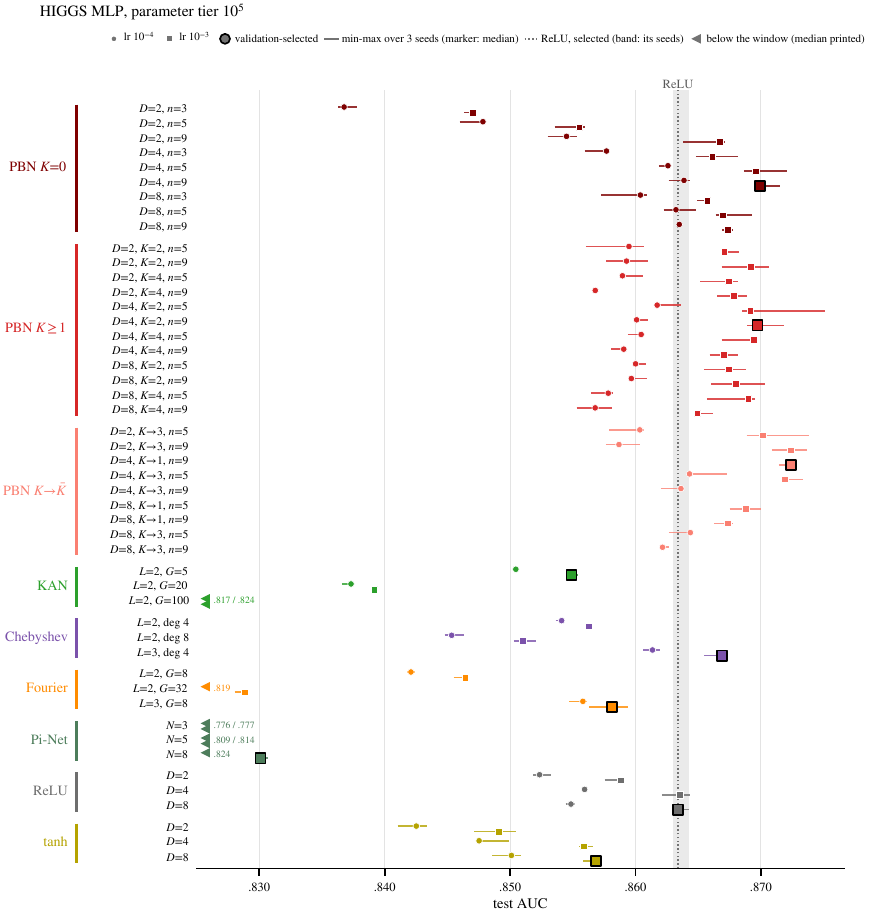}
  \caption{As \cref{fig:tab-configs-1e3}, at $10^5$ parameters. Nine of the 18 \PBNz{} and 12 of the 24 \PBNk{} configurations exceed ReLU's selected configuration, and the best is a \PBNkb{} configuration.}
  \label{fig:tab-configs-1e5}
\end{figure}

\begin{figure}[htp]
  \centering
  \includegraphics[width=\textwidth]{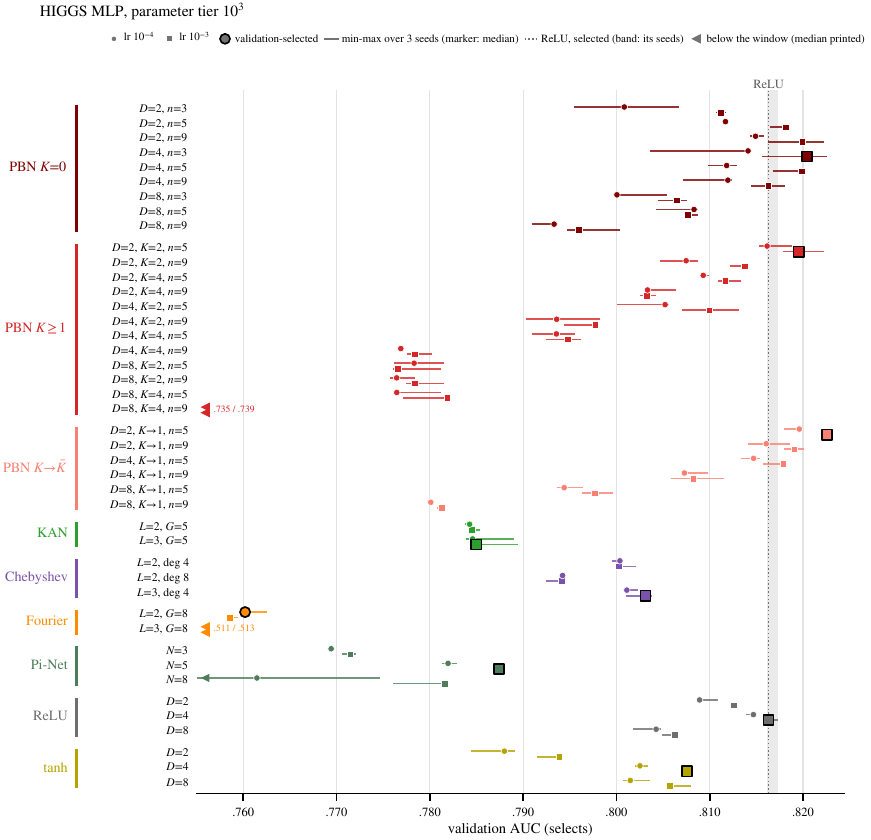}
  \caption{As \cref{fig:tab-configs-1e3}, on the validation AUC that selects the
  configurations. Validation orders the configurations as test does (Spearman correlation above 0.999 at every tier).}
  \label{fig:tab-configs-val-1e3}
\end{figure}

\begin{figure}[htp]
  \centering
  \includegraphics[width=\textwidth]{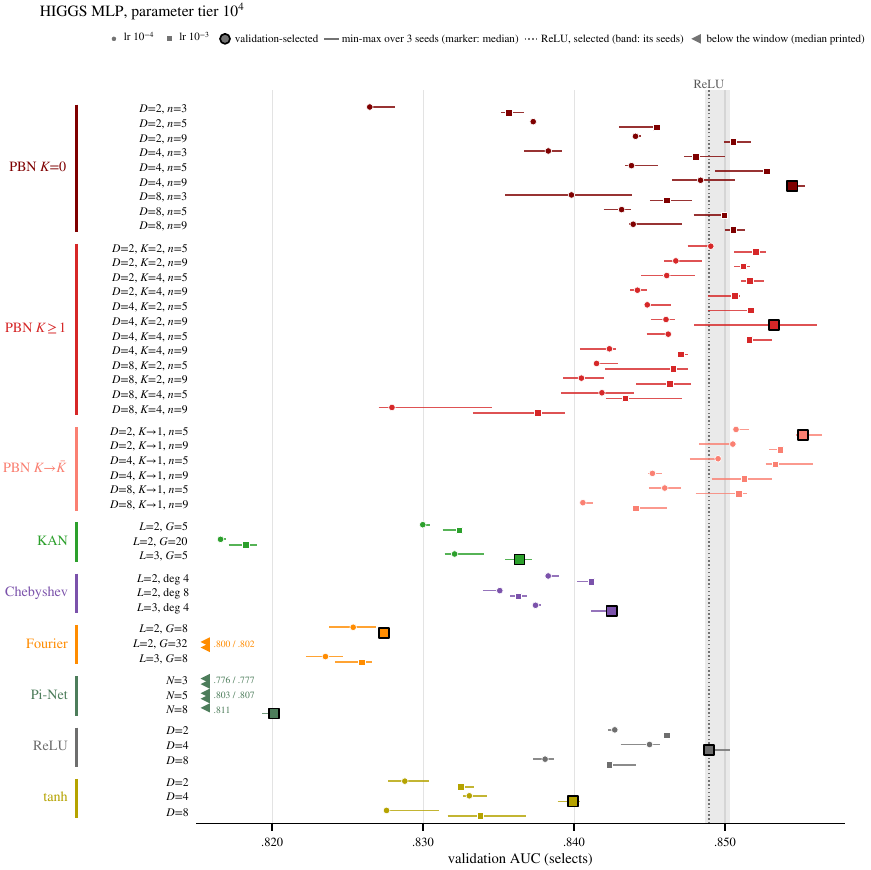}
  \caption{As \cref{fig:tab-configs-val-1e3}, at $10^4$ parameters. Validation and test agree as closely as at $10^3$.}
  \label{fig:tab-configs-val-1e4}
\end{figure}

\begin{figure}[htp]
  \centering
  \includegraphics[width=\textwidth]{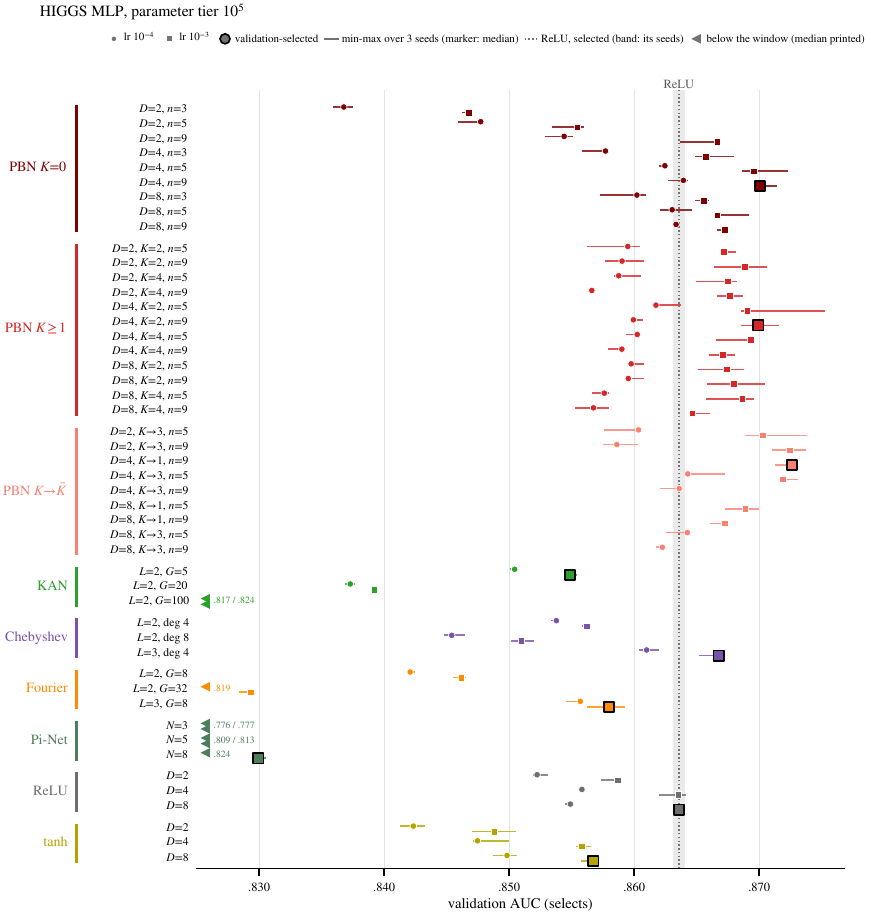}
  \caption{As \cref{fig:tab-configs-val-1e3}, at $10^5$ parameters. Validation and test agree as closely as at $10^3$.}
  \label{fig:tab-configs-val-1e5}
\end{figure}

\Cref{fig:tab-configs-1e3,fig:tab-configs-1e4,fig:tab-configs-1e5} show the
test AUC of every configuration, and
\cref{fig:tab-configs-val-1e3,fig:tab-configs-val-1e4,fig:tab-configs-val-1e5}
show the validation AUC that selects them. With 1.1M rows in each split, the two
order the configurations almost identically (Spearman correlation above 0.999 at
every tier). For 26 of the 27 pairs of activation and tier, validation selects
the configuration with the highest test AUC.

The best configuration at every tier is a \PBNkb{} configuration (0.822, 0.855
and 0.872). The best \PBNz{} configuration is at depth 4
(0.821, 0.855 and 0.870), and the best \PBNk{} configuration is within 0.0012 of
it. The \PBN{} grids move to the right of ReLU's selected configuration as the
tier grows. Five of the 18 \PBNz{} and two of the 24 \PBNk{} configurations exceed
it at $10^3$, five and eight at $10^4$, and nine and 12 at $10^5$. At $10^5$,
these 12 are exactly the \PBNk{} configurations with learning rate $10^{-3}$, and
each has its whole seed range above ReLU's. No configuration of KAN, Fourier,
Pi-Net or tanh exceeds ReLU's selected configuration at any tier. Only one
Chebyshev configuration does, at $10^5$.

\PBN{} is weaker in two respects. First, \PBNk{} is sensitive to its shape at
$10^3$. Its configurations spread over 0.084 AUC there, and those at depth 8
reach only 0.74 to 0.78. The spread narrows to 0.026 at $10^4$ and 0.013 at
$10^5$. At $10^5$ it is smaller than that of any other learnable activation
(0.022 to 0.054). Second, the seeds of a \PBN{} configuration spread more than
those of ReLU, with a median range of 0.0020 to 0.0042 against 0.0013 to 0.0016.
The learning rate matters as well: $10^{-3}$ gives the higher test AUC for 60 of
the 63 pairs of \PBN{} shape and tier. At $10^3$, both Fourier configurations
with $(L,G)=(3,8)$ stay near chance (medians 0.511 and 0.513), and one Pi-Net
seed ends at 0.505. They are marked at the left edge of the axis.


\FloatBarrier
\subsection{Selected configurations and grid size}
\begin{figure}[htp]
  \centering
  \includegraphics[width=0.8\textwidth]{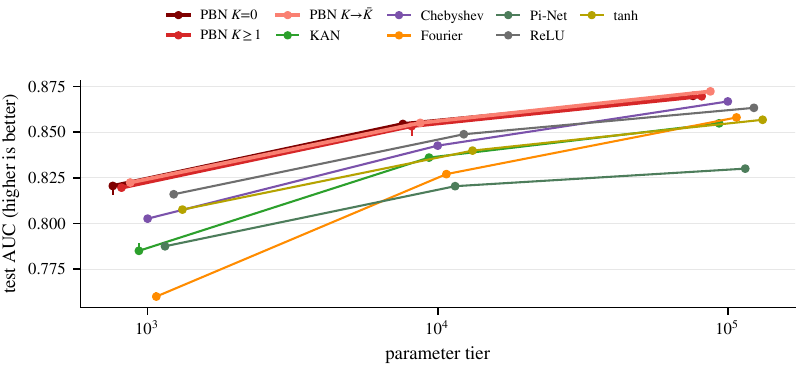}
  \caption{Test AUC of each activation's validation-selected configuration
  against the parameter tier. Points are the median over three seeds and bars
  their range. The three \PBN{} forms are the most accurate at every tier, 0.004 to 0.009 AUC above ReLU.}
  \label{fig:tab-scaling}
\end{figure}

With the validation-selected configurations (\cref{fig:tab-scaling}), the three
\PBN{} forms are the most accurate at every tier. \PBNz{} reaches 0.821, 0.855
and 0.870, \PBNk{} 0.820, 0.853 and 0.870, and \PBNkb{} 0.822, 0.855 and 0.872, against 0.816, 0.849 and 0.863
for ReLU. The lead of \PBNz{} and \PBNk{} grows with the tier, from 0.004 to 0.005 at $10^3$ to about
0.0065 at $10^5$. At $10^5$ the seed ranges of \PBNz{} and \PBNk{} lie entirely above
ReLU's. Chebyshev is the only other activation to pass ReLU, at $10^5$ (0.867).

\begin{figure}[htp]
  \centering
  \includegraphics[width=0.88\textwidth]{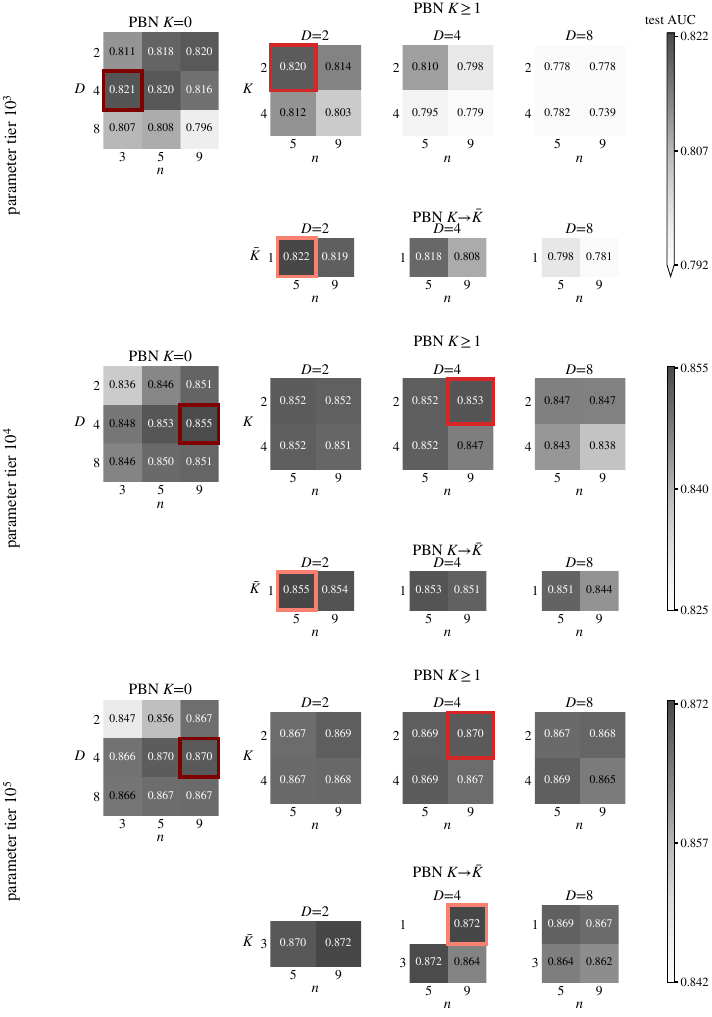}
  \caption{Test AUC for each depth $D$ and degree $n$ (\PBNz{}) and for each
  number of knots $K$ and degree $n$ at each depth (\PBNk{}), at the learning
  rate that validation selects for the cell. The panels of \PBNkb{} have
  $\bar{K}$ on the axis of knots. The outlined cell is the selected
  configuration. Within \PBNk{}, depth 2 or 4 with two knots works best and depth 8 is the weakest at the two smaller tiers. \PBNz{} works best at depth 4.}
  \label{fig:tab-heatmaps}
\end{figure}

\begin{figure}[htp]
  \centering
  \includegraphics[width=0.8\textwidth]{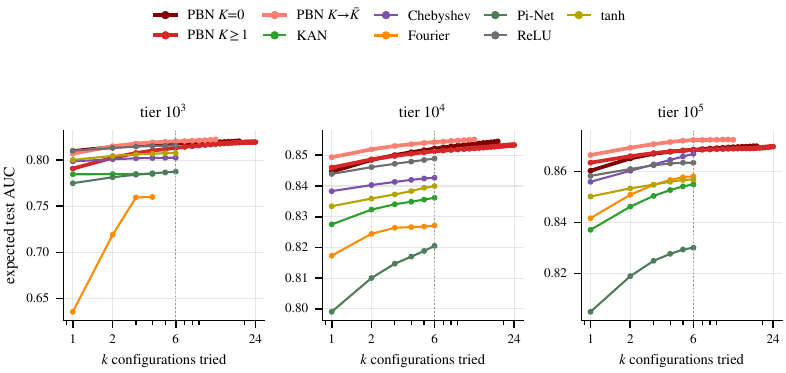}
  \caption{Equal grid sizes. The expected test AUC of the configuration that
  validation would select if an activation could try only $k$ configurations
  drawn at random from its grid of 4 to 24. The dotted line marks six, the size
  of ReLU's grid. With six random configurations, the size of ReLU's grid, the expected AUC of \PBNz{} and \PBNk{} drops by at most 0.006 and still exceeds ReLU's at $10^4$ and $10^5$.}
  \label{fig:tab-gridsize}
\end{figure}

The heatmaps (\cref{fig:tab-heatmaps}) show where the shape matters. For
\PBNz{}, the AUC rises with the degree at every depth at $10^4$ and $10^5$, while
depth 8 is the weakest row at $10^3$. For \PBNk{}, four knots with degree 9 is
the weakest cell of its depth in eight of the nine panels. At $10^5$, all twelve
\PBNk{} cells lie within 0.005 of each other. With only six random
configurations, the size of ReLU's grid, the expected AUC of \PBNz{} and \PBNk{}
drops by at most 0.006 (\cref{fig:tab-gridsize}). Leaving \PBNkb{} aside, \PBNz{} still has the highest
expected AUC at every tier (0.818, 0.852 and 0.869), and \PBNz{} and \PBNk{} stay above
ReLU at $10^4$ and $10^5$. At $10^3$, \PBNk{} falls just below ReLU (0.813
against 0.816).


\FloatBarrier
\subsection{Learning curves, crossings and cost}
\begin{figure}[htp]
  \centering
  \includegraphics[width=0.85\textwidth]{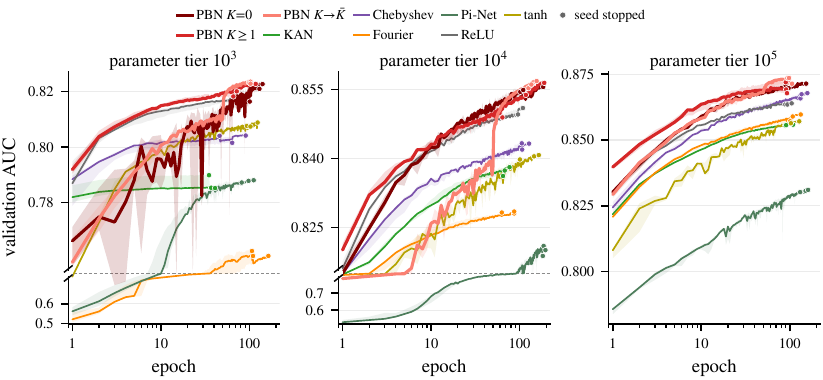}
  \caption{Learning curves on HIGGS: the validation AUC against the epoch, for each activation's selected configuration; the median over seeds. A dot marks where a seed stopped. At $10^5$, \PBNk{} reaches 0.864 after 10 epochs, above every other activation (0.859 at most).}
  \label{fig:tab-curves}
\end{figure}

The \PBN{} forms also learn fastest (\cref{fig:tab-curves}). Among the selected
configurations, a \PBN{} form has the highest median validation AUC at every
epoch at which all activations are still training (the first 41, 77 and 93
epochs at the three tiers). At $10^5$, \PBNk{} reaches 0.864 after 10
epochs, above every other activation (0.859 at most). \PBNz{} is slower only at
$10^3$. There its median still trails ReLU at epoch 10 and drops to 0.782 at
epoch 29. It trains longer, however, and its kept checkpoint has the highest
validation AUC of all activations except \PBNkb{} (0.820).

\begin{figure}[htp]
  \centering
  \includegraphics[width=\textwidth]{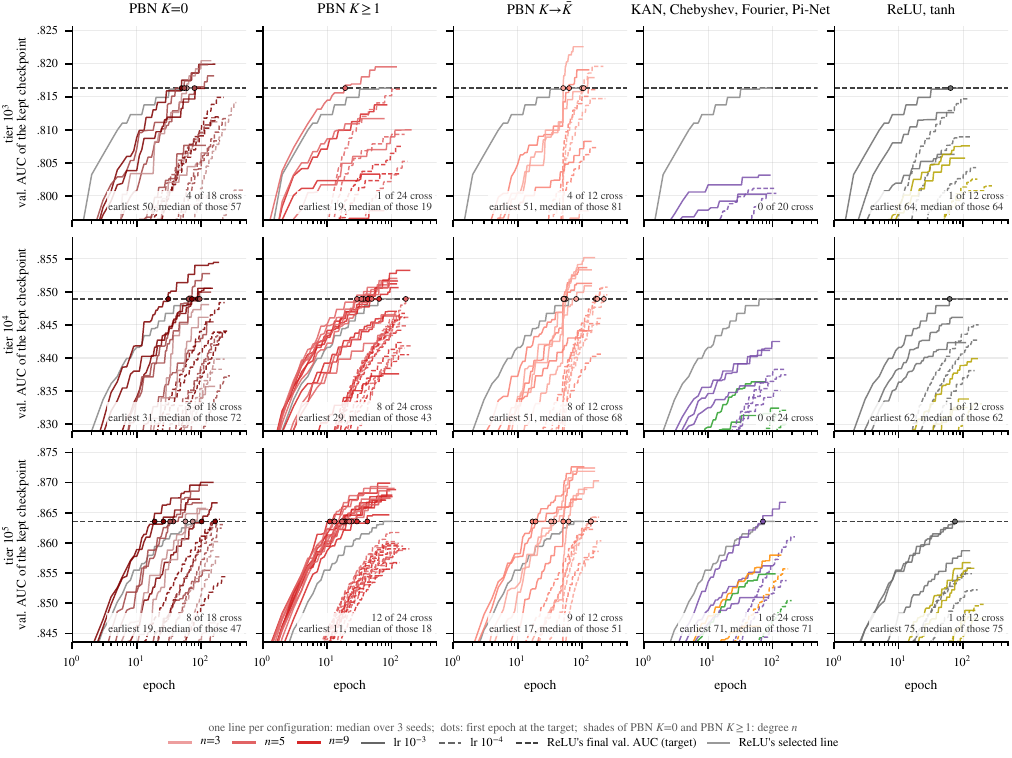}
  \caption{HIGGS: for every configuration, the median over seeds of the
  validation AUC of the checkpoint kept so far, one row per parameter tier
  (logarithmic epoch axis). \PBN{} lines are shaded by degree. Solid lines are
  learning rate $10^{-3}$ and dashed $10^{-4}$. The dashed black line is ReLU's
  final value, the grey line its selected configuration, and the dots mark the
  crossings. Half of the \PBNk{} configurations reach ReLU's final AUC at $10^5$, and 8 of 24 at $10^4$. For \PBNkb{} it is nine of 12 at $10^5$ and eight of 12 at $10^4$.}
  \label{fig:tab-crossing-curves}
\end{figure}

\begin{figure}[htp]
  \centering
  \includegraphics[width=\textwidth]{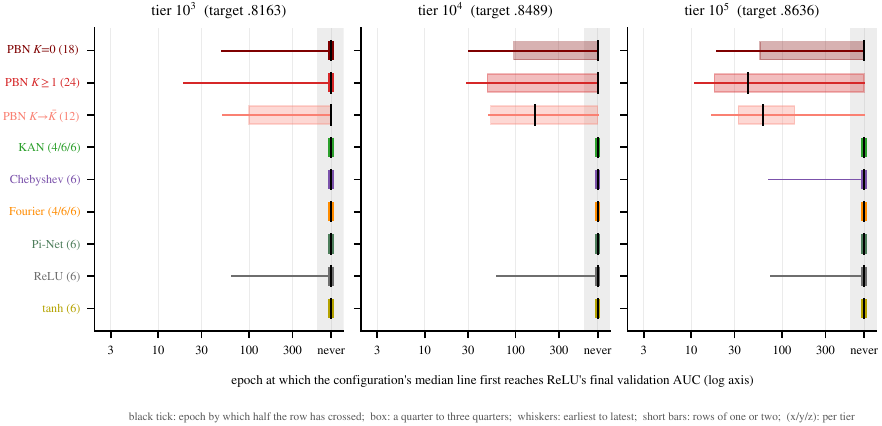}
  \caption{HIGGS: the epoch at which each configuration first reaches ReLU's final validation AUC, by activation and parameter tier (logarithmic axis). Boxes as in \cref{fig:crossings}. At $10^5$, the 12 \PBNk{} configurations that cross do so at a median of 18.5 epochs, against epoch 75 for ReLU's selected configuration. The nine \PBNkb{} configurations that cross do so at a median of 51. No configuration of KAN, Chebyshev, Fourier or Pi-Net crosses below $10^5$.}
  \label{fig:tab-crossing-box}
\end{figure}

In the crossing analysis (\cref{fig:tab-crossing-curves,fig:tab-crossing-box}),
the selected configurations of the three \PBN{} forms reach ReLU's final validation
AUC before ReLU does at every tier. \PBNz{} crosses at epochs 60, 31 and 19,
\PBNk{} at 19, 43 and 11, and \PBNkb{} at 51, 56 and 17, against 64, 62 and 75 for ReLU. Across the grids, the
effect grows with the tier. At $10^3$ only four \PBNz{}, one
\PBNk{} and four \PBNkb{} configurations cross. At $10^4$ five of 18, eight of 24 and eight of 12 cross. At
$10^5$ eight of 18, 12 of 24 and nine of 12 do. The 12 \PBNk{} configurations that cross at
$10^5$ do so within 11 to 42 epochs (median 18.5), and they are exactly those
with learning rate $10^{-3}$. Of KAN, Chebyshev, Fourier, Pi-Net and tanh, only
one Chebyshev configuration crosses, at $10^5$ after 71 epochs.

With each selected configuration run alone on one NVIDIA A30, an epoch over the
8.8M training rows takes 1.2 to 2.5\,s with ReLU. It takes 1.4 to 1.7 times as
long with \PBNz{}, 1.5 to 2.3 times with \PBNk{}, 1.8 to 3.4 times with Chebyshev
and 5 to 14 times with KAN. At $10^5$, \PBNk{} therefore reaches ReLU's final
validation AUC in about half of ReLU's training time.


\clearpage
\section{CIFAR ResNet-18}
\label{app:full-cifar}
Every figure in this appendix reports the top-1 accuracy of ResNet-18 on
CIFAR-10 and CIFAR-100, with seeds 42, 123 and 456. \Cref{tab:sweep-cifar} lists
the configurations. On each dataset, each \PBN{} form has six (degrees 3, 5 and 9
at two learning rates), and each baseline has two (its two learning rates).
\Cref{fig:conv-configs} gives the test top-1 of every configuration.

\FloatBarrier
\subsection{Configurations and spread}
\begin{figure}[htp]
  \centering
  \includegraphics[width=\textwidth]{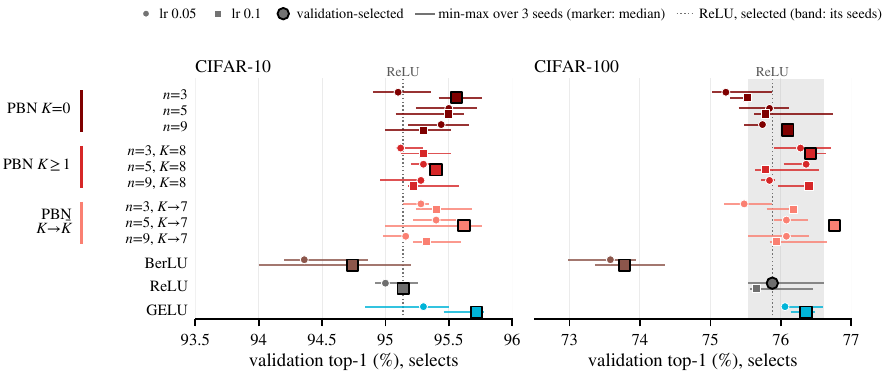}
  \caption{As the top of \cref{fig:conv-configs}, on the validation top-1 that
  selects the configurations. Validation orders the configurations less consistently with test than in the MLP settings (Spearman correlation 0.51 and 0.66), since they differ by tenths of a point on 5{,}000 validation images.}
  \label{fig:cifar-configs-val}
\end{figure}

Validation orders the configurations less consistently with test than in the MLP
settings (\cref{fig:cifar-configs-val}). The Spearman correlation is 0.51 on
CIFAR-10 and 0.66 on CIFAR-100. The validation split holds only 5{,}000 images,
and the configurations differ by tenths of a point. The leading configuration also
changes. On validation, the best configuration is GELU's on CIFAR-10 and a \PBNkb{} one on
CIFAR-100. On test, it is a \PBNz{} one and GELU's. On CIFAR-100, validation also
picks ReLU's weaker learning rate (0.05, with a test top-1 of 74.88 against 75.23
for 0.1). Every \PBNk{} configuration there (75.27 to 75.61) exceeds both ReLU
configurations, and the selected one leads the better ReLU configuration by
0.38 points.

\begin{figure}[htp]
  \centering
  \includegraphics[width=0.8\textwidth]{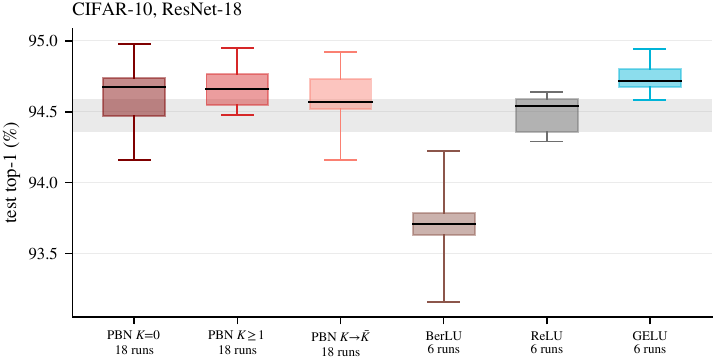}\\[2pt]
  \includegraphics[width=0.8\textwidth]{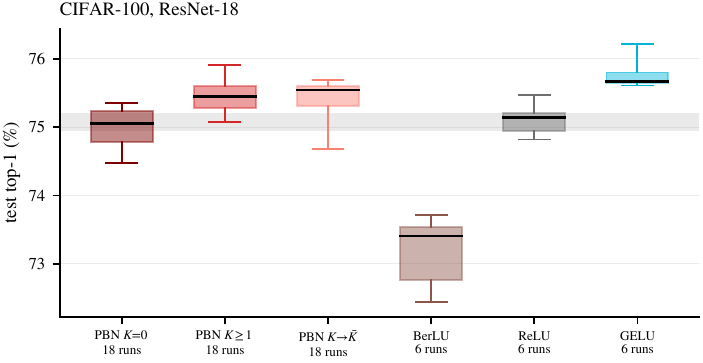}
  \caption{Test top-1 of every configuration and seed on CIFAR-10 (top) and
  CIFAR-100 (bottom). Each box pools an activation's runs. The box covers the
  middle half, the line is the median, the whiskers reach the best and the worst
  run, and the grey band spans ReLU's box. \PBNz{} and \PBNk{} lie about 0.1 point above ReLU on CIFAR-10. On CIFAR-100 \PBNk{} is 0.3 point above ReLU and \PBNz{} 0.1 below, and \BerLU{} trails by one to two points.}
  \label{fig:cifar-box}
\end{figure}

\Cref{fig:cifar-box} pools every configuration and seed. On CIFAR-10, both \PBN{}
forms lie about 0.1 point above ReLU and within 0.1 point of GELU. On CIFAR-100,
\PBNk{} is 0.3 point above ReLU, \PBNz{} is 0.1 below it, and GELU is highest.
\PBNk{} is the more consistent form. Its runs span 0.47 points on CIFAR-10,
against 0.82 for \PBNz{}. On CIFAR-100, the middle half of its runs lies above
that of ReLU. \BerLU{} trails the others by about one point on CIFAR-10 and two
on CIFAR-100.

\begin{figure}[htp]
  \centering
  \includegraphics[width=0.9\textwidth]{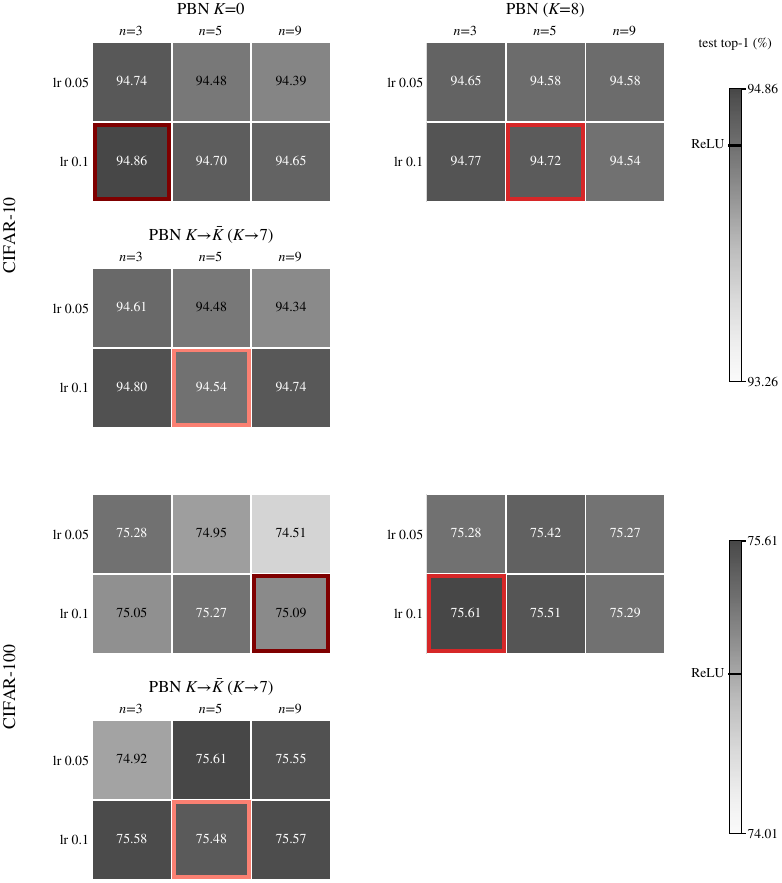}
  \caption{Test top-1 for each degree $n$ and learning rate (\PBNz{}, and
  \PBNk{} with $K=8$, and \PBNkb{} with $\bar{K}$ on the axis of knots); the outlined cell is the validation-selected
  configuration. Every \PBN{} configuration lies within 0.5 point of the others on CIFAR-10 and within 1.1 on CIFAR-100.}
  \label{fig:cifar-heatmaps}
\end{figure}

\begin{figure}[htp]
  \centering
  \includegraphics[width=0.9\textwidth]{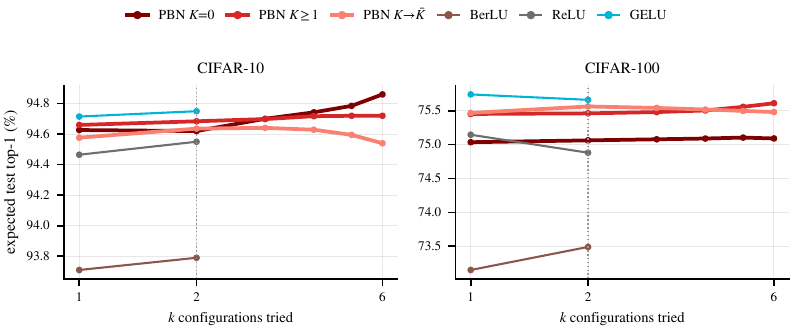}
  \caption{Equal grid sizes on CIFAR: the expected test top-1 of the
  configuration that validation would select if an activation could try only
  $k$ configurations drawn at random from its grid. The dotted line marks the
  baselines' grid of two. More configurations change the expected result of \PBNz{} and \PBNk{} by about 0.2 point at most.}
  \label{fig:cifar-gridsize}
\end{figure}

The degree and the learning rate matter little (\cref{fig:cifar-heatmaps}). The
six \PBNk{} configurations span only 0.23 and 0.34 points, against 0.47 and 0.77
for \PBNz{}. Low degrees suffice. The best cell of every row has $n=3$ or $n=5$,
and \PBNz{} with $n=9$ at learning rate 0.05 is the weakest \PBN{} configuration
on both datasets. Learning rate 0.1 is the better one in 10 of the 12 columns,
and all four selected configurations use it. \Cref{fig:cifar-gridsize} gives the
expected accuracy of smaller grids. With two random configurations, the size of
the baselines' grids, GELU has the highest expected accuracy on both datasets.
\PBNk{} is second on CIFAR-10, and \PBNkb{} is second on CIFAR-100. \PBNz{} and \PBNk{} lie 0.07 to 0.58 points above ReLU.
More configurations change the expected result of \PBNz{} and \PBNk{} by about 0.2
point at most. On CIFAR-10 this decides the first place. \PBNz{} passes GELU's
94.75 only with five or six configurations.


\FloatBarrier
\subsection{Learning curves, crossings and cost}
\begin{figure}[htp]
  \centering
  \includegraphics[width=0.8\textwidth]{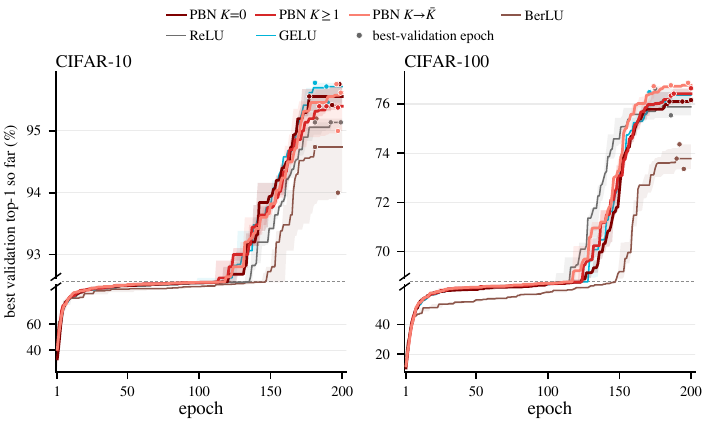}
  \caption{Learning curves on CIFAR: the best validation top-1 reached so far
  against the epoch, for each activation's selected configuration; the median
  over seeds and their range. Under the cosine schedule, accuracy rises most in the last epochs.}
  \label{fig:cifar-curves}
\end{figure}

\begin{figure}[htp]
  \centering
  \includegraphics[width=\textwidth]{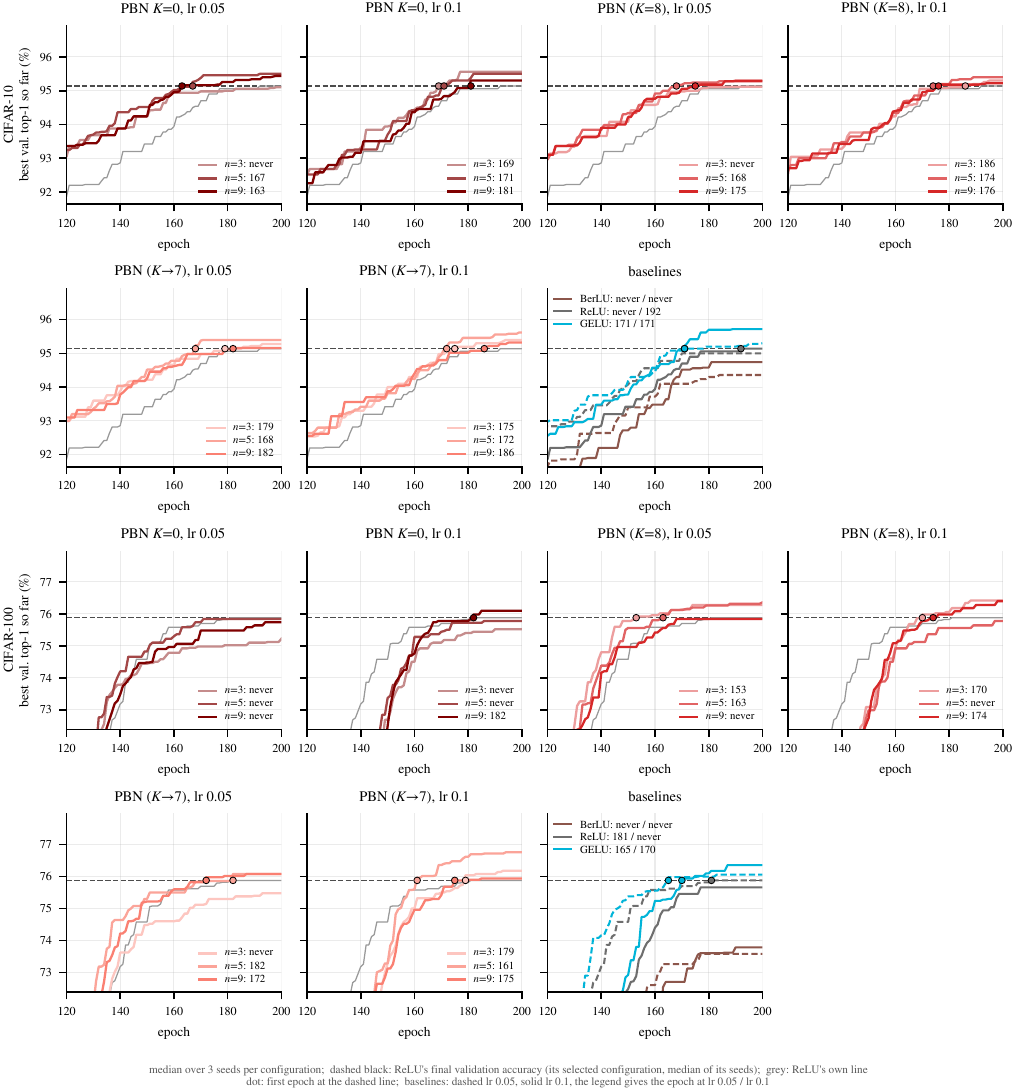}
  \caption{CIFAR: for every configuration, the median over seeds of the best
  validation top-1 so far, one row per dataset. The \PBN{} panels are split by
  learning rate, with one line per degree. The last panel holds the baselines
  (solid lines learning rate 0.1, dashed 0.05). The dashed black line is ReLU's
  final value, and the dots mark the crossings. Every crossing falls between epochs 153 and 192.}
  \label{fig:cifar-crossing-curves}
\end{figure}

Under the cosine schedule, accuracy rises most in the last epochs
(\cref{fig:cifar-curves}). Every seed of every selected configuration except \PBNkb{} reaches
its best validation accuracy between epochs 171 and 200. On CIFAR-10, \PBNz{},
\PBNk{} and GELU stay 0.1 to 1.3 points above ReLU from epoch 100 to the end, and
\BerLU{} stays below it. On CIFAR-100, ReLU's selected configuration uses
learning rate 0.05. It rises earlier, as every configuration at that rate does
(\cref{fig:cifar-crossing-curves}). It leads the selected configurations of \PBNz{}, \PBNk{} and GELU
from epoch 101 to 164, by 2.0 to 2.9 points at epoch 140. \PBNk{} passes it at
epoch 165 and GELU at 170. \PBNz{} passes it at epoch 167, falls back from epoch
176 to 181, and stays ahead from epoch 182.

\begin{figure}[htp]
  \centering
  \includegraphics[width=\textwidth]{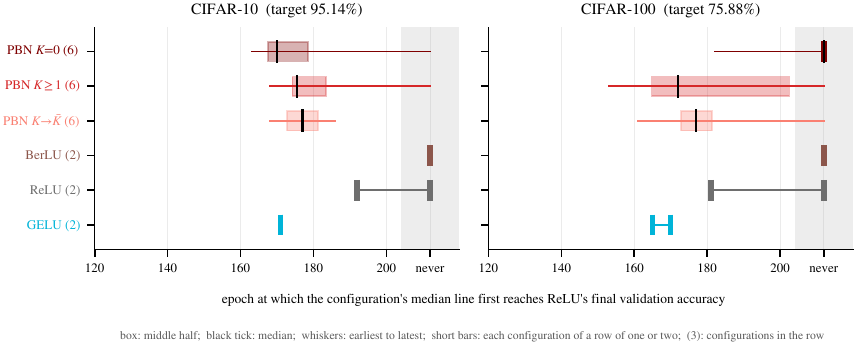}
  \caption{CIFAR: the epoch at which each configuration first reaches ReLU's final validation accuracy, CIFAR-10 left and CIFAR-100 right. Boxes as in \cref{fig:crossings}. Rows of one or two configurations are drawn as short bars. On CIFAR-10, five of the six configurations of \PBNz{} and of \PBNk{} and all six of \PBNkb{} cross, at median epochs 169, 175 and 177 against 192 for ReLU. No \BerLU{} configuration crosses.}
  \label{fig:cifar-crossing-box}
\end{figure}

Every crossing falls between epochs 153 and 192 (\cref{fig:cifar-crossing-box}).
On CIFAR-10, five of the six configurations of \PBNz{} and of \PBNk{} and all six of \PBNkb{} reach ReLU's final
validation accuracy. Among the five that cross for \PBNz{} and for \PBNk{}, the median crossing is epoch 169 for \PBNz{} and 175 for \PBNk{}. It is 177 for \PBNkb{} (epochs 168 to 186), against 192 for ReLU. Both GELU configurations also cross (171). On CIFAR-100, four \PBNk{}
configurations cross (median 166.5, against 181). So do five \PBNkb{} configurations (median 175, epochs 161 to 182) and both GELU
configurations (167.5). \PBNz{} is the weaker form there. Only its selected
configuration crosses, at epoch 182, one epoch after ReLU. The other five end
below ReLU's final validation accuracy. Neither \BerLU{}
configuration reaches the target on either dataset.

\begin{figure}[htp]
  \centering
  \includegraphics[width=0.9\textwidth]{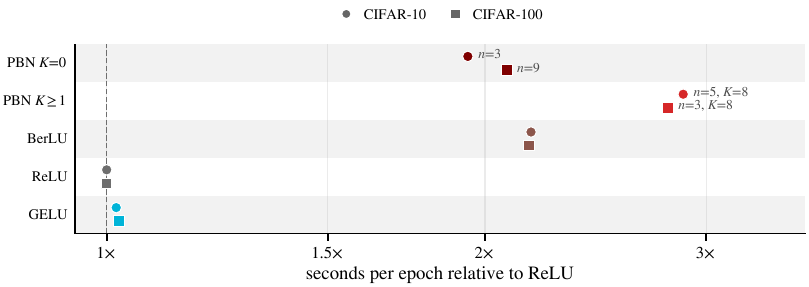}
  \caption{Training cost on CIFAR: time per epoch relative to ReLU's for each
  activation's selected configuration, each run alone on one NVIDIA A30. An epoch costs 1.9 to 2.1 times ReLU's with \PBNz{} and 2.8 to 2.9 times with \PBNk{}.}
  \label{fig:cifar-cost}
\end{figure}

On one A30, an epoch costs 1.9 to 2.1 times ReLU's with \PBNz{}, 2.8 to 2.9 times
with \PBNk{} and 2.2 times with \BerLU{} (\cref{fig:cifar-cost}). GELU costs about
as much as ReLU. With these costs, the selected \PBN{} configurations need 1.7 to
2.6 times as long as ReLU to reach its final accuracy. On CIFAR, the earlier
crossing does not make up for the cost of an epoch.


\clearpage
\section{ImageNet}
\label{app:full-imagenet}
Every figure in this appendix reports validation top-1 on ImageNet-1k for
ResNet-34 and ResNet-50. The bottom of \cref{fig:conv-configs} uses seeds 42, 43
and 44. \Cref{fig:in-curves,fig:in-crossing-curves,fig:in-crossing-box,fig:in-cost} draw seeds 42 and 43.
\Cref{tab:sweep-imagenet} lists the configurations, and the bottom of
\cref{fig:conv-configs} gives the accuracy of each. With three seeds, a result
is shown as the median and the range of the seeds. The three seeds of a
configuration span at most 0.27 points (\PBNz{} with $n=3$ at ResNet-50), except
for GELU with ResNet-34 (0.47). This is less than the 0.53 to 1.00 points by
which the selected \PBN{} configurations lead ReLU. Every seed of these
configurations lies above ReLU's best seed, by at least 0.68 points with
ResNet-34 and 0.51 with ResNet-50.

\FloatBarrier
\subsection{Learning curves, crossings and cost}
\begin{figure}[htp]
  \centering
  \includegraphics[width=\textwidth]{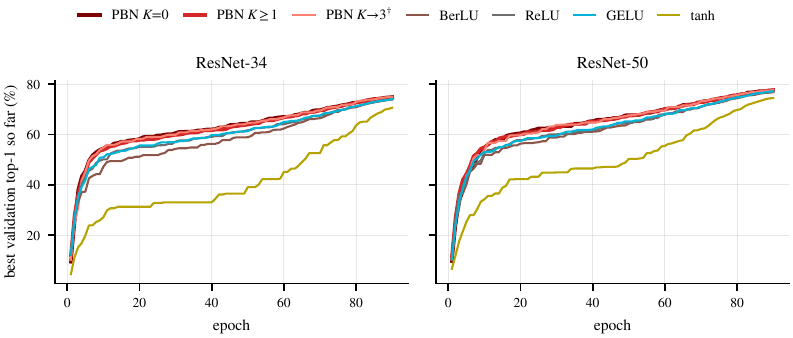}
  \caption{Learning curves on ImageNet: the best validation top-1 reached so far
  against the epoch, the mean of seeds 42 and 43. Half-way, at epoch 45, \PBNz{} and \PBNk{} are 2.2 to 3.2 points ahead of ReLU. \PBNkb{} has one seed ($\dagger$).}
  \label{fig:in-curves}
\end{figure}

With seeds 42 and 43, \PBNz{} and \PBNk{} lead ReLU at every epoch from epoch 8 onwards, at both depths
(\cref{fig:in-curves}). The lead peaks at 4.1 to 5.8 points in the first half of
training. It is still 2.2 to 3.2 points at epoch 45, and it narrows as the
learning rate decays, to 0.60 to 1.06 points at the end. GELU and \BerLU{} settle
above ReLU only in the last 7 to 13 epochs, if at all. tanh trails ReLU by 16.6
to 24.1 points at epoch 45.

\begin{figure}[htp]
  \centering
  \includegraphics[width=\textwidth]{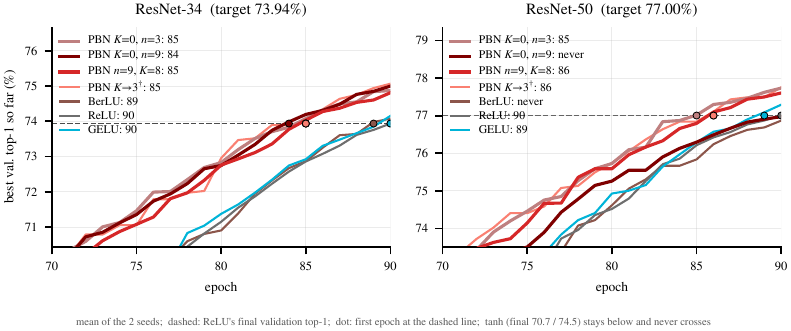}
  \caption{ImageNet: for every configuration, the mean over seeds 42 and 43 of the
  best validation top-1 so far, with ReLU's final value (dashed) and the
  crossings (dots). tanh stays far below the target and is omitted. The selected \PBN{} configurations reach ReLU's final accuracy at epochs 84 to 86, against 90 for ReLU. \PBNkb{} is drawn from one seed ($\dagger$).}
  \label{fig:in-crossing-curves}
\end{figure}

\begin{figure}[htp]
  \centering
  \includegraphics[width=\textwidth]{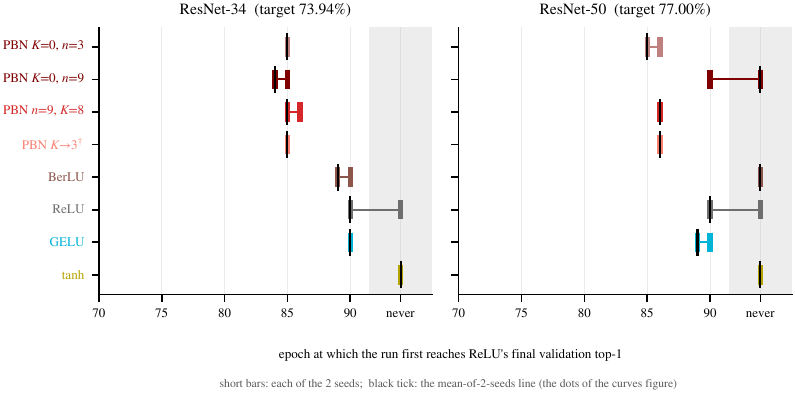}
  \caption{ImageNet: the epoch at which each configuration first reaches ReLU's
  final validation top-1, one row per configuration. The short bars are each
  seed's own crossing, joined by a line, and the black tick is the crossing of
  the mean curve. Both seeds (42 and 43) of each selected \PBNz{} and \PBNk{} configuration cross within one epoch of each other. \PBNkb{} has one seed ($\dagger$).}
  \label{fig:in-crossing-box}
\end{figure}

The selected \PBNz{} and \PBNk{} configurations reach ReLU's final accuracy at epochs 84 and
85 with ResNet-34 and at 85 and 86 with ResNet-50. \PBNkb{} (one seed) reaches it at epochs 85 and 86. ReLU reaches it at epoch 90
(\cref{fig:in-crossing-curves,fig:in-crossing-box}). Both seeds (42 and 43) of each cross
within one epoch of each other. GELU reaches the target at epochs 90 and 89, and
\BerLU{} at epoch 89 with ResNet-34 only. The degree of \PBNz{} matters with
ResNet-50. There $n=3$ crosses at epoch 85. The mean curve of $n=9$ ends 0.03
points below ReLU and does not cross, and only one of its seeds reaches the
target, at epoch 90. With ResNet-34, both degrees cross.

\begin{figure}[htp]
  \centering
  \includegraphics[width=0.9\textwidth]{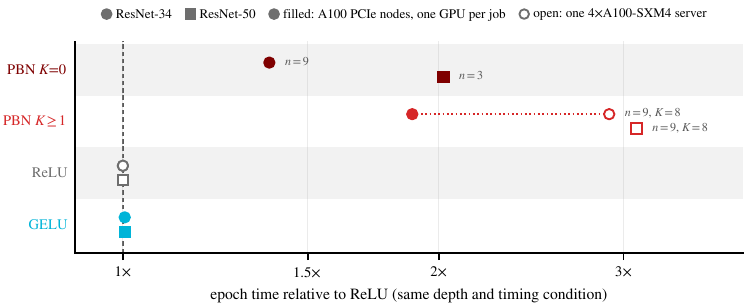}
  \caption{Training cost on ImageNet: epoch time relative to ReLU at the same
  depth under the same timing condition. Circles are ResNet-34 and squares
  ResNet-50. Filled markers are runs on nodes with one NVIDIA A100 80GB PCIe per
  run, and open markers runs on a server with four A100-SXM4-40GB, one run per
  GPU. The same configuration timed under both conditions is joined by a dotted
  line. \BerLU{} and tanh ran under conditions without a ReLU run and are not
  shown. An epoch costs 1.38 and 2.02 times ReLU's with \PBNz{} and 1.89 to 3.09 times with \PBNk{}, depending on the machine and the depth.}
  \label{fig:in-cost}
\end{figure}

Timed under the same conditions as ReLU, an epoch costs 1.38 (ResNet-34) and
2.02 (ResNet-50) times ReLU's with \PBNz{}, and 1.89 to 3.09 times with \PBNk{}
(\cref{fig:in-cost}). GELU costs the same as ReLU. The ratio grows with depth
more than with the degree. With ResNet-50, \PBNz{} with $n=9$ costs 2.10 times
ReLU on the same nodes. The ratio also depends on the machine. The same \PBNk{}
configuration with ResNet-34 costs 1.89 times ReLU on the PCIe nodes and 2.91
times on the four-GPU server. That server runs a ReLU epoch faster (10.1 against
14.5 minutes), but not a \PBNk{} epoch. Crossing four to six epochs early
therefore does not offset the cost of an epoch. On ImageNet, the gain of \PBN{}
is final accuracy, not training time.


\clearpage
\section{FT-Transformer}
\label{app:full-ftt}
Every AUC in this appendix is that of the FT-Transformer on HIGGS, with seeds
42, 123 and 456, for the 20 configurations of \cref{tab:sweep-ftt}.
ReGLU is the default block of this architecture. Every \PBN{} unit continues
linearly outside $[-5,5]$ (\cref{app:setup-ftt}).

\FloatBarrier
\subsection{Configurations and spread}
\begin{figure}[htp]
  \centering
  \includegraphics[width=0.96\textwidth]{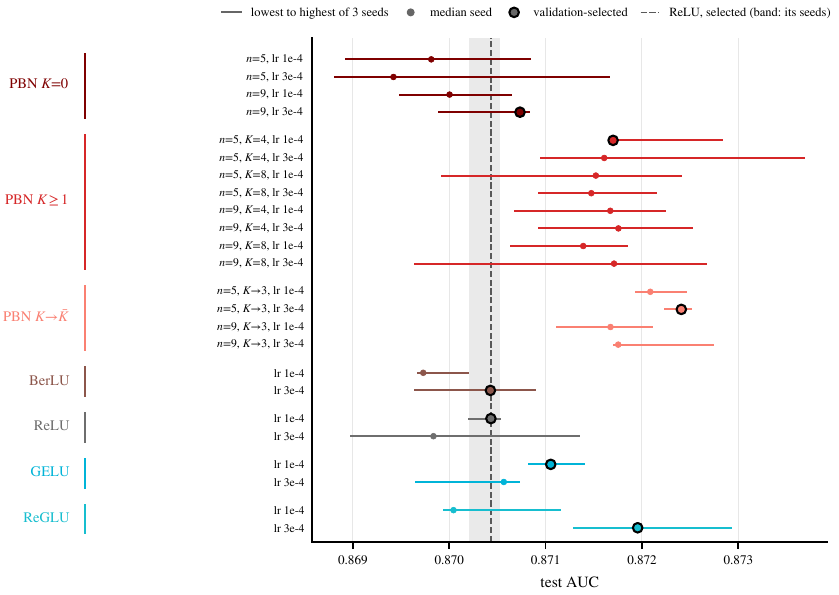}
  \caption{Every configuration of the FT-Transformer on HIGGS, test AUC, with
  the linear tail throughout. The circle is the median of three seeds and the
  line spans the lowest to the highest. The ringed marker is the
  validation-selected configuration, and the dashed line and the grey band are
  ReLU's selected configuration and its seed range. All eight \PBNk{} and all four \PBNkb{} configurations exceed ReLU's selected configuration, and every configuration lies within 0.003 AUC of the others.}
  \label{fig:ftt-configs}
\end{figure}

\begin{figure}[htp]
  \centering
  \includegraphics[width=0.96\textwidth]{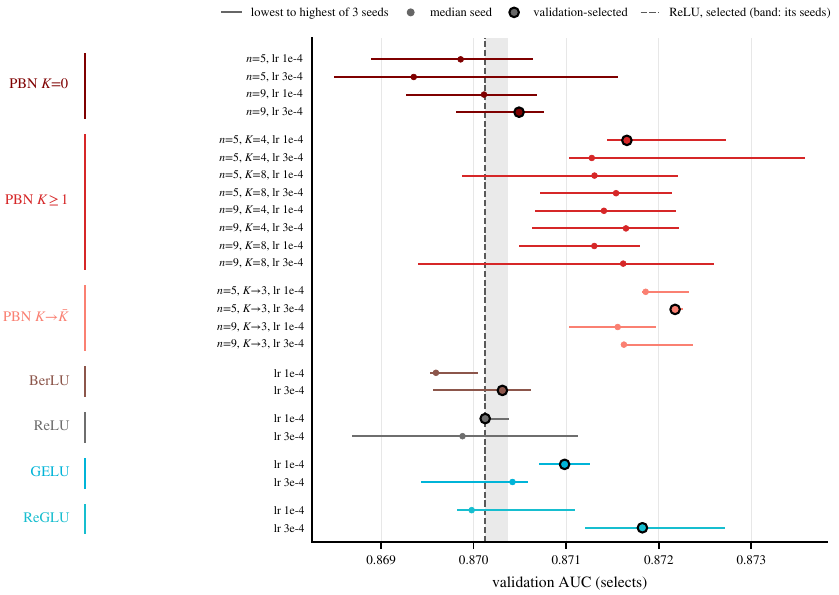}
  \caption{As \cref{fig:ftt-configs}, on the validation AUC of the kept
  checkpoint, which selects the configurations. Validation orders the configurations as test does (Spearman correlation 0.98).}
  \label{fig:ftt-configs-val}
\end{figure}

\Cref{fig:ftt-configs} shows the test AUC of every configuration, and
\cref{fig:ftt-configs-val} shows the validation AUC that selects them. Validation
orders the configurations as test does (Spearman correlation 0.98). On both, the
eight \PBNk{} configurations take ranks 2 to 9 of the 20 configurations that are not \PBNkb{} configurations. Only ReGLU at learning
rate $3\times10^{-4}$ is ahead of them. ReGLU at $10^{-4}$, both \BerLU{}
configurations and three of the four \PBNz{} configurations lie at or below
ReLU's selected configuration. The
medians of these 20 span only 0.0025 AUC. This is less than the seed range of the widest
single configuration (0.0030), so the choice of activation matters little in
this setting.

\begin{figure}[htp]
  \centering
  \includegraphics[width=0.85\textwidth]{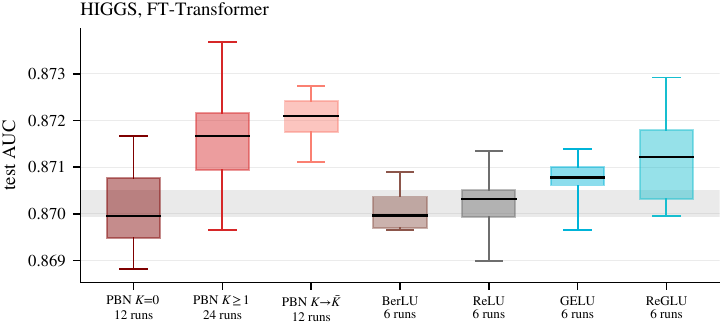}
  \caption{Test AUC of every configuration and seed of the FT-Transformer on
  HIGGS. The box covers the middle half, the line is the median, the whiskers
  reach the best and the worst run, and the grey band spans ReLU's box. \PBNkb{} has the highest median AUC (0.8721, against 0.8717 for \PBNk{} and 0.8712 for ReGLU). \PBNk{} has the best single run (0.8737, against 0.8727 for \PBNkb{}).}
  \label{fig:ftt-box}
\end{figure}

\begin{figure}[htp]
  \centering
  \includegraphics[width=0.9\textwidth]{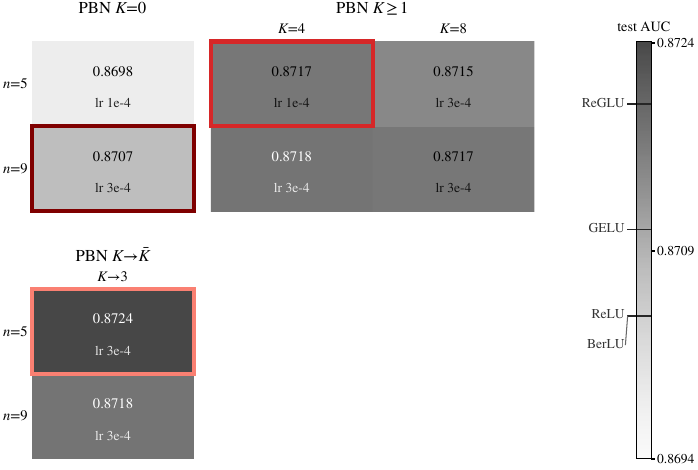}
  \caption{Test AUC for each degree $n$ and number of knots $K$ (the upper bound $\bar{K}$ for \PBNkb{}) at the learning
  rate that validation selects. The baselines are marked on the colour bar. Every \PBNk{} shape is within 0.0004 AUC of the others.}
  \label{fig:ftt-heatmaps}
\end{figure}

\begin{figure}[htp]
  \centering
  \includegraphics[width=0.55\textwidth]{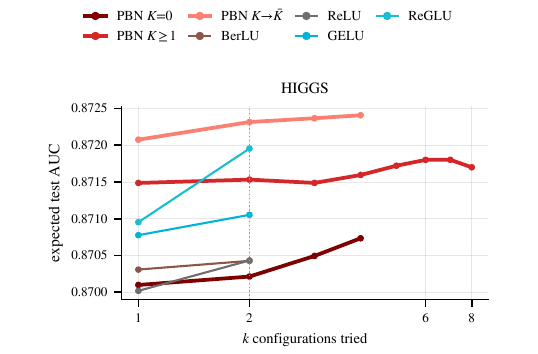}
  \caption{Equal grid sizes in the FT-Transformer: the expected test AUC of the
  configuration that validation would select from $k$ random configurations. Leaving \PBNkb{} aside, with one random configuration \PBNk{} has the highest expected AUC; with two, the size of the baselines' grids, ReGLU has the highest.}
  \label{fig:ftt-gridsize}
\end{figure}

Over every configuration and seed (\cref{fig:ftt-box}), \PBNkb{} has the highest
median test AUC (0.8721, against 0.8717 for \PBNk{} and 0.8712 for ReGLU). \PBNk{} has the best single run
(0.8737). Its lower quartile lies above ReLU's upper quartile. \PBNz{} and
\BerLU{} have the lowest medians (0.8700, against 0.8703 for ReLU). The four
\PBNk{} shapes range only from 0.8715 to 0.8718 (\cref{fig:ftt-heatmaps}), all
above GELU (0.8711) and below ReGLU (0.8720). The degree of \PBNz{} matters more:
$n=5$ reaches 0.8698, below ReLU's selected configuration (0.8704), and $n=9$
reaches 0.8707. With one random configuration, the expected AUC of \PBNk{}
is the highest of all activations except \PBNkb{} (\cref{fig:ftt-gridsize}). With two, the size
of the baselines' grids, ReGLU's is the highest of all activations except \PBNkb{}, because validation then always
finds its better learning rate. The expected AUC of \PBNk{} barely moves from one
to eight configurations (0.8715 to 0.8718), so its result does not depend on the
size of its grid. That of \PBNz{} rises from 0.8701 with one configuration to
0.8707 with four.


\FloatBarrier
\subsection{Learning curves, crossings and cost}
\begin{figure}[htp]
  \centering
  \includegraphics[width=0.9\textwidth]{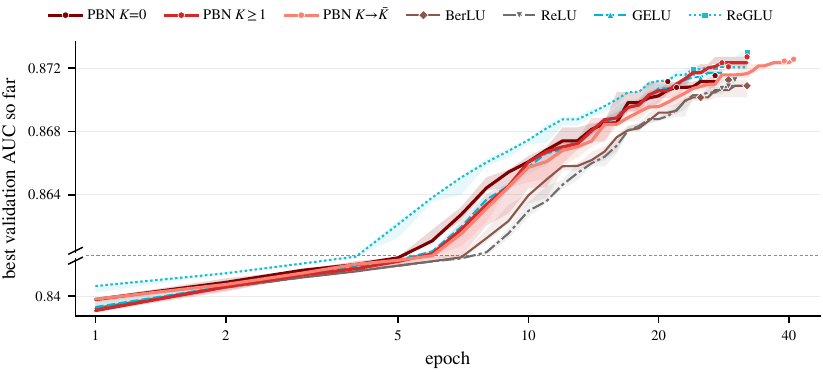}
  \caption{Learning curves in the FT-Transformer: the best validation AUC so far against the epoch, for each activation's selected configuration; the median over seeds, with a marker where each seed stops. The selected runs of the other activations stop between epochs 21 and 32. Those of \PBNkb{} stop between 33 and 47.}
  \label{fig:ftt-curves}
\end{figure}

With AdamW at a constant learning rate and early stopping, the 60 runs of the other activations stop
between epochs 20 and 34 and the 12 runs of \PBNkb{} between epochs 33 and 47. In \cref{fig:ftt-curves}, ReGLU leads the other activations until epoch 26.
ReLU and \BerLU{} are the two lowest curves from epoch 3 onwards. At epoch 10,
\PBNz{} and \PBNk{} are 0.003 AUC above ReLU, a larger gap than at the end of
training.

\begin{figure}[htp]
  \centering
  \includegraphics[width=\textwidth]{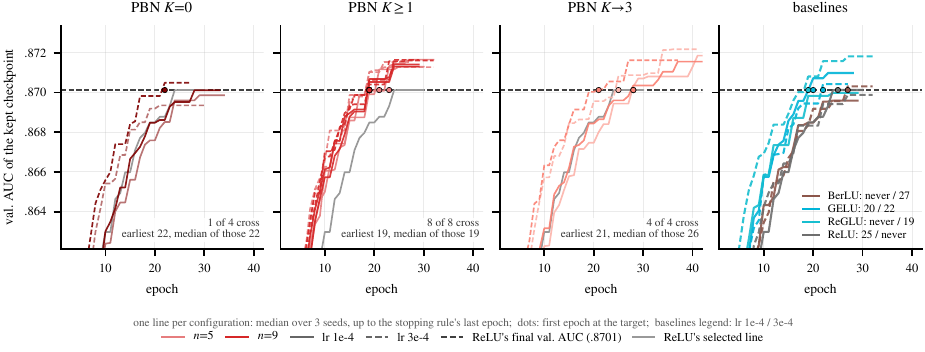}
  \caption{FT-Transformer: for every configuration, the median over seeds of the
  validation AUC of the checkpoint kept so far. \PBN{} lines are shaded by
  degree. Solid lines are learning rate $10^{-4}$ and dashed $3\times10^{-4}$.
  The dashed black line is ReLU's final value, the grey line its selected
  configuration, and the dots mark the crossings. All eight \PBNk{} configurations reach ReLU's final AUC, at a median of 19 epochs against 25. All four \PBNkb{} configurations also reach it, at a median of 26.5.}
  \label{fig:ftt-crossing-curves}
\end{figure}

\begin{figure}[htp]
  \centering
  \includegraphics[width=0.9\textwidth]{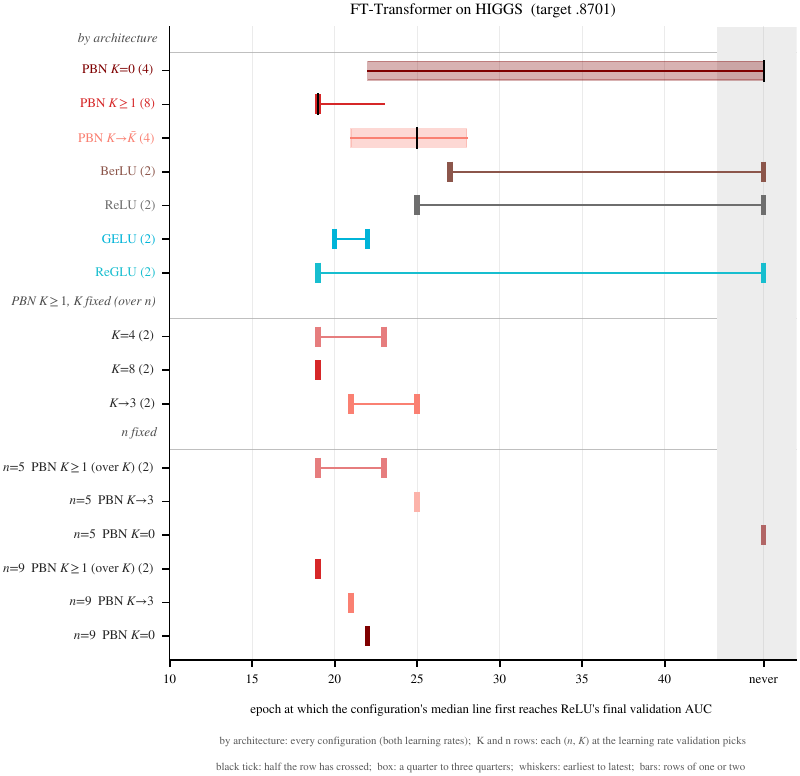}
  \caption{FT-Transformer: the epoch at which each configuration first reaches
  ReLU's final validation AUC. The first rows hold every configuration of an
  activation. The rows with $K$ or $n$ fixed take each shape at the learning
  rate that validation selects for it. Boxes as in \cref{fig:crossings}. Rows
  of one or two configurations are drawn as short bars. The rows with $K$ or $n$ fixed show no consistent effect of either.}
  \label{fig:ftt-crossing-box}
\end{figure}

All eight \PBNk{} configurations reach ReLU's final validation AUC, at a median
of 19 epochs against 25. So do all four \PBNkb{} configurations, at a median of 26.5 and a range of 21 to 28 (\cref{fig:ftt-crossing-curves,fig:ftt-crossing-box}).
Both GELU configurations also cross (21), as do one of the two ReGLU
configurations (19), the \PBNz{} configuration with $n=9$ (22) and one of the two
\BerLU{} configurations (27). Among the selected configurations, however,
ReGLU (19) and GELU (20) cross before \PBNz{} (22) and \PBNk{} (23). \PBNkb{} crosses at epoch 25, the same epoch as ReLU. For \PBNk{},
the learning rate matters more than the shape. At $3\times10^{-4}$, every
\PBNk{} shape crosses at epoch 19, and at $10^{-4}$ at epochs 19 to 23. The rows with $K$ or $n$
fixed therefore show no effect of their own.

\begin{figure}[htp]
  \centering
  \includegraphics[width=0.85\textwidth]{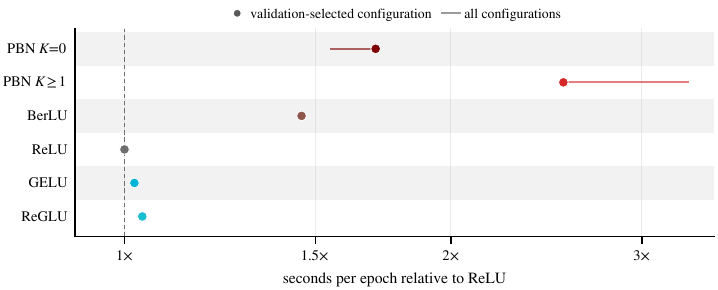}
  \caption{Training cost in the FT-Transformer: time per epoch relative to ReLU, for each activation's selected configuration (marker) and the range over its configurations, each run with one NVIDIA A30 to itself. An epoch costs 1.55 to 1.70 times ReLU's with \PBNz{} and 2.54 to 3.32 times with \PBNk{}, against 1.02 to 1.04 for GELU and ReGLU.}
  \label{fig:ftt-cost-rel}
\end{figure}

\begin{figure}[htp]
  \centering
  \includegraphics[width=0.75\textwidth]{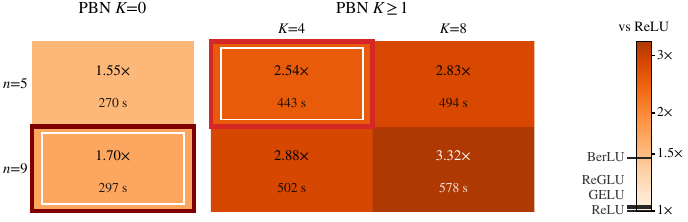}
  \caption{Time per epoch relative to ReLU for the cells of
  \cref{fig:ftt-heatmaps}, with the seconds per epoch below. The baselines are
  marked on the colour bar. The cost of \PBNk{} grows with both the degree and the number of knots, from 2.54 times ReLU at $n=5$, $K=4$ to 3.32 at $n=9$, $K=8$.}
  \label{fig:ftt-cost}
\end{figure}

On one A30, an epoch costs 1.55 to 1.70 times ReLU's with \PBNz{} and 2.54 to
3.32 times with \PBNk{} (\cref{fig:ftt-cost-rel}). \BerLU{} costs 1.46 times, and
GELU and ReGLU 1.02 to 1.04 times. The cost of \PBNk{} grows with both shape
parameters (\cref{fig:ftt-cost}). Going from four to eight knots adds 0.29 to
0.44 times ReLU's epoch time, and going from degree 5 to 9 adds 0.34 to 0.49.
The accuracy does not grow with them, and validation selects the cheapest shape.
\PBNk{} crosses at most six epochs before ReLU but costs at least 2.5 times as
much per epoch. It therefore reaches ReLU's final AUC later than ReLU in
training time.


\clearpage
\section{Vision transformer}
\label{app:full-vit}
Every accuracy in this appendix is the top-1 of ViT-T/4 on CIFAR-10 and
CIFAR-100, with seeds 42, 123 and 456. \Cref{tab:sweep-vit} lists the
configurations, and \cref{fig:vit-configs} gives the test top-1 of each. Each
\PBN{} unit learns one curve that all 768 hidden channels of its block share,
so \PBN{} adds at most 876 parameters to the network. With the configuration
that validation selects, the three \PBN{} forms have a higher test top-1 than every
other activation on both datasets. \PBNz{} is also the cheaper of the two.

\FloatBarrier
\subsection{Configurations and spread}
\begin{figure}[htp]
  \centering
  \includegraphics[width=\textwidth]{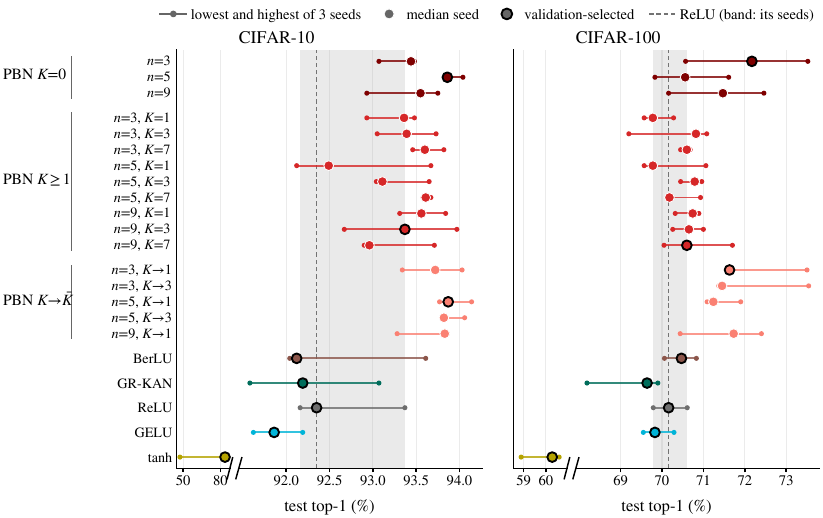}
  \caption{Every configuration of ViT-T/4 on CIFAR-10 and CIFAR-100, test
  top-1: the median of three seeds (circle), their range (line), the
  validation-selected configuration (ringed) and ReLU's (dashed, with its seed
  range in grey). tanh lies
  beyond a break in the axis. One of its CIFAR-10 seeds stopped learning. Every \PBNz{} and \PBNkb{} configuration and 16 of the 18 \PBNk{} configurations exceed ReLU's selected configuration.}
  \label{fig:vit-configs}
\end{figure}

\begin{figure}[htp]
  \centering
  \includegraphics[width=\textwidth]{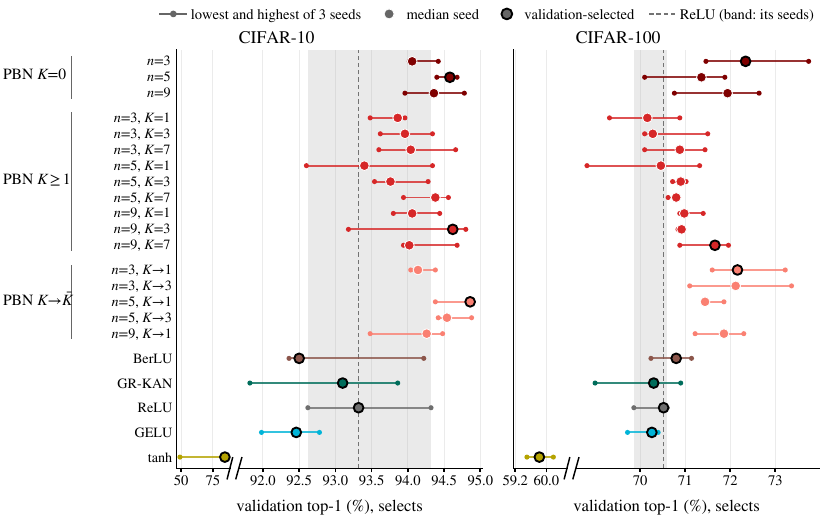}
  \caption{As \cref{fig:vit-configs}, on the validation top-1 that selects the
  configurations. Validation orders the configurations largely as test does (Spearman correlation 0.90 on CIFAR-10 and 0.75 on CIFAR-100).}
  \label{fig:vit-configs-val}
\end{figure}

On test (\cref{fig:vit-configs}), 7 of the 12 \PBN{} medians on CIFAR-10 lie
above the best ReLU seed (93.37), and three configurations have all three seeds
above it. On CIFAR-100 no configuration has all its seeds above the best ReLU
seed, and the selected \PBNz{} has the widest seed range (70.57 to 73.52).
Validation orders the configurations largely as test does
(\cref{fig:vit-configs-val}), with a Spearman correlation of 0.90 on CIFAR-10
and 0.75 on CIFAR-100. The agreement is exact for the degrees of \PBNz{} but
loose within \PBNk{} (0.70 and 0.34). As a result, the selected \PBNk{}
configurations are 0.24 and 0.22 points below the best \PBNk{} configuration on
test.

\begin{figure}[htp]
  \centering
  \includegraphics[width=\textwidth]{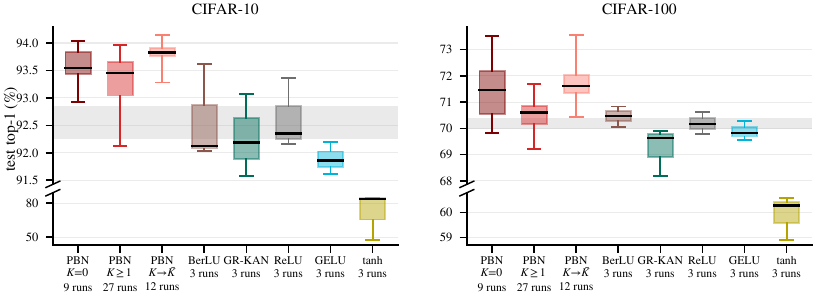}
  \caption{Test top-1 of every configuration and seed of ViT-T/4 on CIFAR-10
  (left) and CIFAR-100 (right): 9 runs for \PBNz{}, 27 for \PBNk{}, 12 for \PBNkb{} and 3 for
  each other activation. The box covers the middle half, the line is the median, the whiskers reach the
  best and the worst run and the grey band spans ReLU's box. tanh lies below a break in
  the axis. \PBNkb{} has the highest median on both datasets (93.83 and 71.61, against 93.55 and 71.47 for \PBNz{}), and the medians of \PBNk{} lie above ReLU's.}
  \label{fig:vit-box}
\end{figure}

Over every configuration and seed (\cref{fig:vit-box}), \PBNkb{} has the highest
median on both datasets (93.83 and 71.61, against 93.55 and 71.47 for \PBNz{}). The medians of \PBNk{} also lie above
ReLU's. Each \PBN{} box pools a whole grid of shapes, yet on CIFAR-10 both boxes
lie above ReLU's box. On CIFAR-100 the box of \PBNz{} lies above it too, while
the box of \PBNk{} overlaps it.

\begin{figure}[htp]
  \centering
  \includegraphics[width=0.9\textwidth]{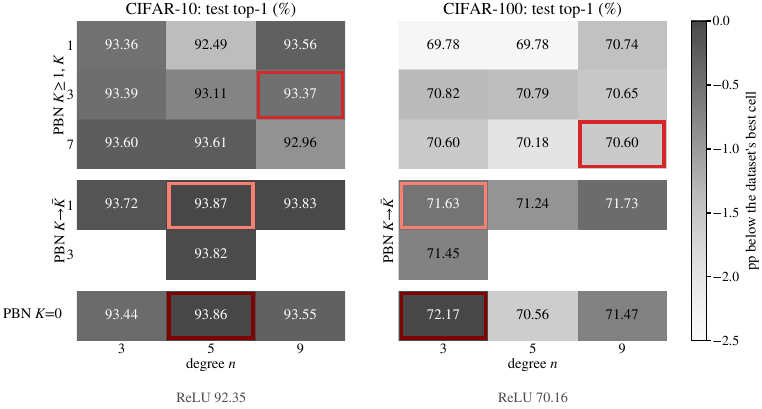}
  \caption{Test top-1 for each number of knots $K$ and degree $n$ of \PBNk{}, and
  each degree of \PBNz{}. The panel of \PBNkb{} has $\bar{K}$ on the axis of knots. The outlined cell is the validation-selected
  configuration. Within \PBNk{}, the number of knots and the degree change the accuracy by about one point.}
  \label{fig:vit-heatmaps}
\end{figure}

\begin{figure}[htp]
  \centering
  \includegraphics[width=0.9\textwidth]{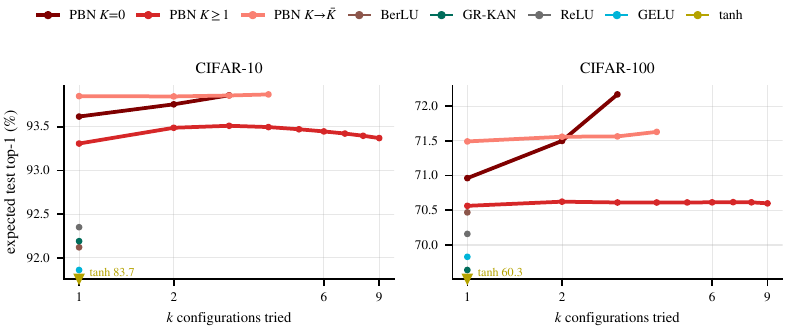}
  \caption{Equal grid sizes in ViT-T/4: the expected test top-1 of the
  configuration that validation would select from $k$ random configurations. The
  baselines have one configuration each. Even with a single random configuration, \PBNz{} and \PBNk{} are expected to exceed every baseline on both datasets.}
  \label{fig:vit-gridsize}
\end{figure}

Within \PBNk{}, the number of knots and the degree change the accuracy by about
one point (\cref{fig:vit-heatmaps}). The best cell differs between the datasets:
$n=5$, $K=7$ on CIFAR-10 and $n=3$, $K=3$ on CIFAR-100. The best degree of
\PBNz{} differs too ($n=5$ and $n=3$), so the shape has to be selected for each
dataset. On CIFAR-100,
one knot with $n=3$ or $n=5$ gives the only two \PBNk{} configurations below
ReLU. \Cref{fig:vit-gridsize} shows that even one random configuration of either
\PBN{} form is expected to beat every baseline on both datasets. The margin is
narrow only for \PBNk{} on CIFAR-100 (70.56 against 70.47 for \BerLU{}). A larger
grid raises the expected accuracy of \PBNz{} steadily, up to 93.86 and 72.17.
For \PBNk{} it gains little beyond three configurations.


\FloatBarrier
\subsection{Learning curves, crossings and cost}
\begin{figure}[htp]
  \centering
  \includegraphics[width=0.95\textwidth]{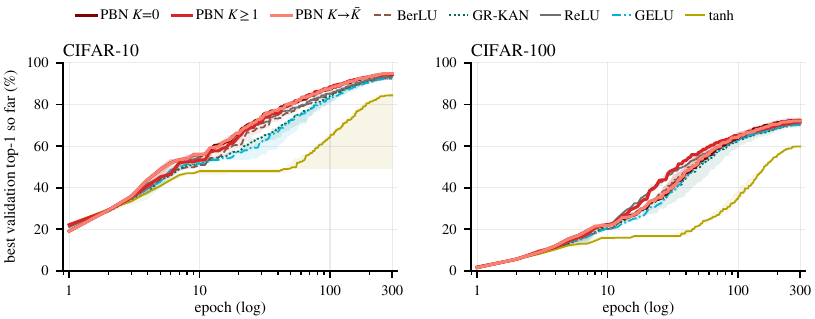}
  \caption{Learning curves of ViT-T/4: the best validation top-1 reached so far
  against the epoch, for each activation's selected configuration; the median
  over seeds and their range. \PBNz{} and \PBNk{} end above every baseline on both datasets.}
  \label{fig:vit-curves}
\end{figure}

\Cref{fig:vit-curves} shows that the selected \PBN{} configurations lead for most
of training. The curve of \PBNk{} stays above every baseline from epoch 27 on
CIFAR-10 and from epoch 29 on CIFAR-100. The curve of \PBNz{} does so from epoch
18 on CIFAR-10 and from epoch 80 on CIFAR-100. The two forms end almost level on
CIFAR-10 (94.58 and 94.62), and \PBNz{} ends highest on CIFAR-100 (72.34).

\begin{figure}[htp]
  \centering
  \includegraphics[width=\textwidth]{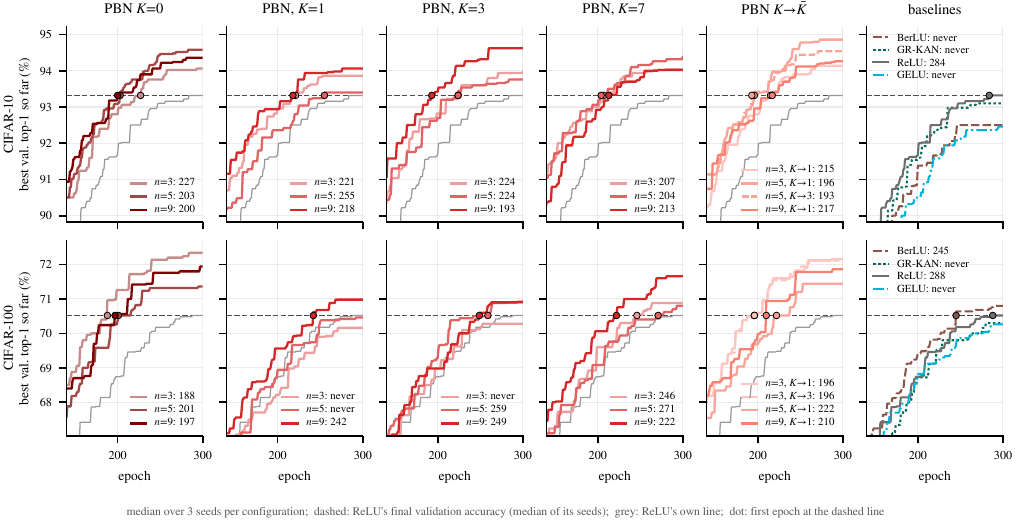}
  \caption{ViT-T/4: for every configuration, the median over seeds of the best
  validation top-1 so far, one row per dataset; \PBNz{} by degree, \PBNk{} by
  number of knots with one line per degree, and the baselines. The dashed line
  is ReLU's final value and the dots mark the crossings. tanh stays far below and
  is omitted. The selected \PBN{} configurations reach ReLU's final accuracy between epochs 188 and 222, against 284 and 288 for ReLU.}
  \label{fig:vit-crossing-curves}
\end{figure}

\begin{figure}[htp]
  \centering
  \includegraphics[width=\textwidth]{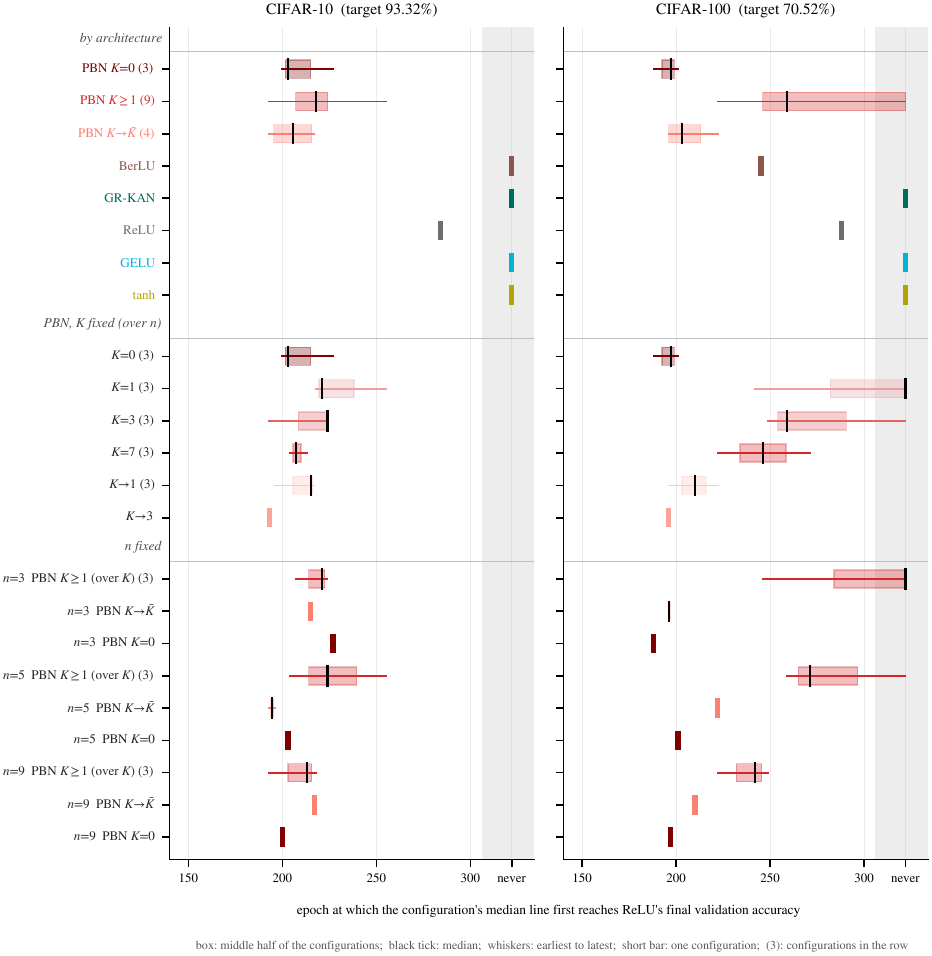}
  \caption{ViT-T/4: the epoch at which each configuration first reaches ReLU's
  final validation accuracy. The first rows hold every configuration of an
  activation. The other rows fix the number of knots $K$, from $K=0$ to 7 (over
  the degrees), or the degree $n$ (over the numbers of knots, and \PBNz{}). Boxes as in
  \cref{fig:crossings}. \PBNz{} crosses earliest on CIFAR-10 (median 203 epochs), and on CIFAR-100 only $K=0$ and $K=7$ reach the target at every degree.}
  \label{fig:vit-crossing-box}
\end{figure}

On CIFAR-10, all 12 \PBNz{} and \PBNk{} configurations and all four \PBNkb{} configurations reach ReLU's final accuracy, 29 to 91
epochs before ReLU does (\cref{fig:vit-crossing-curves}). \BerLU{}, \GRKAN{} and
GELU end below it. On CIFAR-100, three \PBNk{} configurations end below it: $n=3$
with $K=1$ or $K=3$, and $n=5$ with $K=1$. All four \PBNkb{} configurations also cross on CIFAR-100. The medians for \PBNkb{} are 205.5 and 203 epochs on the two datasets, with ranges of 193 to 217 and 196 to 222 epochs. \Cref{fig:vit-crossing-box} groups the
configurations by the number of knots. \PBNz{} crosses earliest on CIFAR-10
(median 203 epochs), followed by seven knots (207), one knot (221) and three
knots (224). On CIFAR-100, $K=0$ and $K=7$ are the only numbers of knots with
which every degree reaches the target. With the degree fixed, $n=9$ gives the
earliest \PBNk{} crossings on both datasets (medians 213 and 242).

\begin{figure}[htp]
  \centering
  \includegraphics[width=0.5\textwidth]{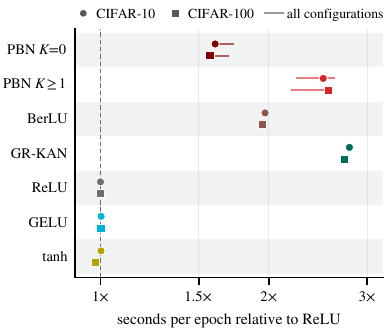}
  \caption{Training cost in ViT-T/4: time per epoch relative to ReLU for each
  activation's selected configuration (marker) and the range over its
  configurations, each run with one NVIDIA A30 to itself. An epoch costs 1.6 to 1.7 times ReLU's with \PBNz{}, 2.2 to 2.6 times with \PBNk{} and 2.7 to 2.8 times with \GRKAN{}.}
  \label{fig:vit-cost}
\end{figure}

\begin{figure}[htp]
  \centering
  \includegraphics[width=0.9\textwidth]{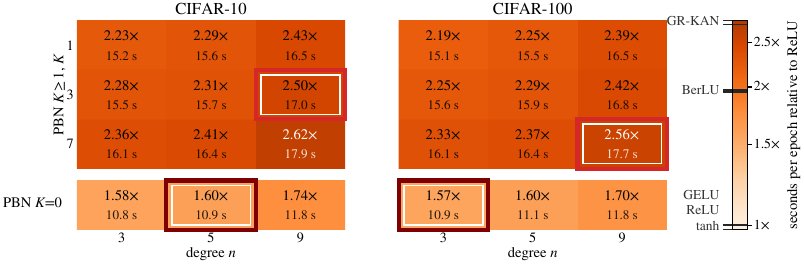}
  \caption{Time per epoch relative to ReLU for every \PBN{} configuration of
  ViT-T/4, with the seconds per epoch below. The baselines are marked on the
  colour bar and the outlined cells are the selected configurations. The cost grows with both the degree and the number of knots, from 2.2 times ReLU at $n=3$, $K=1$ to 2.6 at $n=9$, $K=7$.}
  \label{fig:vit-cost-heatmap}
\end{figure}

An epoch costs 1.6 to 1.7 times ReLU's with \PBNz{}, 2.2 to 2.6 times with
\PBNk{}, about 2.0 times with \BerLU{} and 2.7 to 2.8 times with \GRKAN{}
(\cref{fig:vit-cost}). Every \PBN{} configuration costs less than \GRKAN{}, and
every \PBNz{} configuration less than \BerLU{}. \Cref{fig:vit-cost-heatmap} shows
that most of the gap between the two \PBN{} forms is already present with one
knot. At a fixed degree, $K=1$ costs 0.6 to 0.7 times ReLU's epoch time more than
\PBNz{}, and going from one to seven knots adds only 0.1 to 0.2. The earlier
crossings do not make up for this cost. The selected \PBNz{} needs 1.02 to 1.15
times ReLU's time to reach ReLU's final accuracy, and the selected \PBNk{} 1.7
to 2.0 times. In this setting, \PBN{} improves accuracy rather than training
time.

 
\end{document}